\documentclass{article}
\usepackage[T1]{fontenc}
\usepackage[english]{babel}

\usepackage[letterpaper, textwidth=5.5in, textheight=9in, centering]{geometry}
\usepackage{times}
\usepackage{microtype}
\usepackage{url}
\usepackage{authblk}

\usepackage{amsmath}
\usepackage{graphicx}
\usepackage[colorlinks=true, allcolors=blue]{hyperref}
\usepackage{natbib}
\usepackage{booktabs}
\usepackage{pifont}
\usepackage{xcolor}
\usepackage{amssymb}
\usepackage{comment}
\usepackage{adjustbox}
\usepackage{capt-of}
\usepackage{caption}
\usepackage{cuted}
\usepackage{float}
\usepackage{placeins}
\usepackage{algorithm}       
\usepackage{algpseudocode}   
\usepackage{minitoc}
\addto\captionsenglish{%

}

\newcommand{\cmark}{\textcolor{green!60!black}{\ding{51}}} 
\newcommand{\xmark}{\textcolor{red}{\ding{55}}}            

\title{Pot of Gold: Efficient and Performant Evolutionary Policy Mixtures for Deep Reinforcement Learning}

\author[1]{Tyler Clark}
\author[2]{Behrad Koohy}
\author[3]{Mark Towers}
\author[1]{Christine Evers}
\author[1]{Jonathon Hare}
\affil[1]{University of Southampton}
\affil[2]{Luffy AI}
\affil[3]{Anyscale}
\date{\vspace{-1.5ex}\small
  \texttt{\{tjc2g19, c.evers, jsh2\}@soton.ac.uk}\\
  \texttt{behrad.koohy@luffy.ai}, \quad \texttt{mark.m.towers@gmail.com}}

\doparttoc

\begin{document}
\maketitle
\faketableofcontents

\begin{abstract}

Multi-policy deep reinforcement learning has achieved the highest scores on the long-standing Atari-57 benchmark, yet these methods remain rarely adopted due to their distributed training infrastructure requirement and closed source code. We introduce Pot of Gold (PoG), a multi-policy algorithm that achieves a human-normalized interquartile mean (IQM) of 11.7 on the Atari-200M benchmark, compared to 9.5 for MEME and 8.9 for Dreamer-v3, while training in 11 hours on a single GPU with open-source code available. PoG combines two technical contributions: (i) an evolutionary meta-controller that selects which policy (or combination of policies) to use during data collection, and (ii) a novel reward rescaling method based on the second-order standard deviation of returns, which balances learning across policies with different scales. We further provide analysis of multi-policy RL, finding that both selecting the policy most suitable to the task and producing data with diverse policies are critical to improving performance. Our code is available at \url{https://github.com/VIPTankz/PoG-Arxiv}.
\end{abstract}

\section{Introduction}
\label{sec:intro}

Multi-policy deep reinforcement learning is a family of algorithms that jointly train multiple policies, commonly under different horizons or hyperparameters \citep{schaul2015universal}, such as varying discount rates. These algorithms \citep{fan2022generalized, kapturowski2022human} have achieved the highest performance on the long-standing Atari-57 200M benchmark \citep{bellemare2013arcade, towers2024gymnasium}. Despite this success, multi-policy methods remain rarely adopted and poorly understood. Analysis of these methods has been limited, leaving practitioners without a clear understanding of where the gains arise or how to reproduce them. Additionally, none of the top-performing algorithms have released source code, forcing researchers to guess at critical implementation details.

We introduce Pot of Gold (PoG), a multi-policy algorithm that learns policies with three different discount rates, built atop the BTR-RISE algorithm \citep{clark2025recurrent}, and addresses two challenges specific to the multi-policy setting. First, current systems rely on meta-controllers to select which policy collects data, a problem with several intertwined difficulties: it is highly non-stationary as the underlying policies improve, evaluating policies reliably is hard due to the high variance of episodic returns, the search space becomes large when allowing for a mixture of policies, and the role of behavioral diversity in driving learning is poorly understood. We propose a novel evolutionary meta-controller that addresses these challenges through a structured combination of exploitation, mutation, and random sampling. Second, jointly training policies with different discount rates leads to widely different return scales; for example, in Atari \textit{Phoenix}, even with reward clipping, $\gamma = 0.99$ produces average Q-values around 5, while $\gamma = 0.9997$ produces averages around 170. This requires careful balancing of many components throughout RL systems, including hyperparameters such as the learning rate and intrinsic reward scales. While TD-error scale balancing has been addressed in prior work \citep{schaul2021return, kapturowski2022human}, we propose a novel reward rescaling method based on the second-order standard deviation of returns to safely balance learning across policies with vastly different effective horizons. Combining these components, PoG achieves SOTA performance on the Atari-200M benchmark (see Appendix \ref{app:more_algos} for full comparison with protocol caveats) while training in 11 hours on a single consumer GPU, with open-source code available.

Finally, we analyze the underlying mechanisms driving the benefits of multi-policy learning. Prior work has suggested a myriad of motivations, including discount rate selection \citep{badia2020agent57}, deep exploration \citep{osband2016deep, badia2020never}, ensemble learning \citep{lee2021sunrise}, and data diversity \citep{fan2022generalized}. We design experiments that isolate the contribution of each, finding that discount rate selection and sharing data between diverse policies drive performance.

\begin{itemize}

    \item \textbf{A New Meta-Controller} (Section \ref{subsec:mixture_selection}) --- We propose an evolutionary meta-controller for selecting policy mixtures during data collection, combining exploit, mutate, and random selection modes. We identify several practical challenges that meta-controllers in this setting must contend with; non-stationarity, high evaluation variance, large search spaces, and the role of behavioral diversity, and design our method accordingly.

    \item \textbf{Balanced Multi-Policy Learning} (Section \ref{subsec:balance}) — We introduce a novel second-order reward rescaling mechanism that enables stable, balanced learning across policies with drastically different discount rates and reward magnitudes. Unlike prior approaches, this method preserves the relative contribution of intrinsic rewards. 

    \item \textbf{Accessible SOTA Performance} (Section \ref{sec:eval}) — We combine these contributions into Pot of Gold (PoG), achieving SOTA performance (see Appendix \ref{app:more_algos} for protocol caveats) on Atari-200M with a human-normalized interquartile mean of 11.7, compared to 9.5 for MEME and 8.9 for Dreamer-v3. Unlike prior SOTA methods requiring distributed infrastructure, PoG runs on a single consumer GPU in 11 hours with open-source code available.

    \item \textbf{Understanding Multi-Policy Reinforcement Learning} (Section \ref{sec:analysis}) — We provide a thorough empirical investigation of why multi-policy methods have proven so effective. We find that both selecting the most suitable policy for the task and learning from a group of diverse policies are critical.
\end{itemize}

\begin{center}
\begin{table}[!htbp]
\centering
\caption{Accessibility and IQM performance (as recommended by \citep{agarwal2021deep}) at 200M frames of different algorithms. \xmark \space means that information was not released in the original paper. Atari-57 IQM includes algorithms following evaluation criteria from \citet{machado2018revisiting}.}
\begin{tabular}{c c c c c c c c}
    \toprule
    Algorithm & Walltime & GPU & Code & Atari-57\\
    & (Hours) & & Released? & IQM \\
    \midrule
    PoG & 11 & RTX5090 & \cmark & \textbf{11.7}\\
    MEME & \xmark & 5xTPU-v4 & \xmark & 9.5\\
    Dreamer-v3 & 185 & A100 & \cmark & 8.9\\
    BTR-RISE & 20 & RTX4090 & \cmark & 8.3\\
    BTR & 11 & RTX4090 & \cmark & 5.9\\
    Rainbow & 240 & \xmark & \xmark & 2.7\\
    DQN & 48 & \xmark & \xmark & 0.7\\
    PQN & 1 & A40 & \cmark & $\approx 0.3$\\
    \bottomrule
\end{tabular}
\label{tab:access}
\end{table}
\end{center}

\section{Background and Related Work}

\textbf{RL and Problem Definition.} We consider the typical Markov Decision Process (MDP) \citep{puterman2014markov} defined by the tuple $\mathcal{(S, A, P, R)}$, where $\mathcal{S}$ is the set of states, $\mathcal{A}$ is the set of actions, $\mathcal{P: S \times A \rightarrow} \Delta \mathcal{(S)}$ is the stochastic transition function, and $\mathcal{R:S \times A \rightarrow} \mathbb{R}$ is the reward function. The goal is to obtain a policy $\pi : S \rightarrow \Delta \mathcal{(A)}$ that maximizes the expected sum of discounted rewards $\mathbb{E}_\pi[\sum^\infty_{t=0} \gamma^t r(s_t, a_t)]$, where $\gamma \in [0,1)$ is the discount rate. We extend Q-Learning \citep{watkins1992q}, in which $Q^{\pi}(s, a) = \mathbb{E}_\pi [\sum_{t\geq0}\gamma^{t}r_{t}|s_t=s, a_t=a]$ represents the expected return from taking action $a_t$ in state $s_t$ and following policy $\pi$. DQN \citep{mnih2015human} combined Q-learning with deep neural networks, and our base algorithm, Beyond The Rainbow \citep{clarkbeyond} augmented with RISE \citep{clark2025recurrent}, extends this line of work with architectural and algorithmic improvements \citep{hessel2018rainbow, dabney2018implicit, vieillard2020munchausen}.

\textbf{Multi-Policy Reinforcement Learning.} Multi-policy methods train a family of policies jointly under different hyperparameters. Universal Value Function Approximators \citep{schaul2015universal} introduced the idea of conditioning value functions on goals or hyperparameters, and Never Give Up (NGU) \citep{badia2020never} applied this to a spectrum of discount factors and intrinsic reward weights $(\gamma, \beta)$, later extended in Agent57 \citep{badia2020agent57} and MEME \citep{kapturowski2022human}. GDI \citep{fan2022generalized} and its successor LBC \citep{fan2023learnable} introduced policy mixtures, diversifying the data distribution during collection. OMNet \citep{tan2023one} tested using binary masks on a network to produce multiple policies. \citet{eysenbach2018diversity} treats behavioral diversity itself as a training objective, rather than emerging from differing discount rates.

\textbf{Meta-Controllers.} Multi-policy methods benefit from a meta-controller to select which policy acts at each episode. Agent57 \citep{badia2020agent57} extended NGU by introducing an Upper Confidence Bound (UCB) \citep{garivier2008upper} multi-arm bandit-based meta-controller over discrete $(\gamma, \beta)$ pairs, and LBC \citep{fan2023learnable} extended this to learnable bandits over mixture spaces. Practical mixture selection presents several intertwined challenges: episodic returns are highly variable, the underlying policies are non-stationary, search spaces grow rapidly when allowing for mixtures and per-policy stochasticity, and the role of behavioral diversity in driving learning is difficult to specify in a single objective.

\textbf{Value and Reward Rescaling.} Learning value functions across reward scales is a long-standing problem in value-based RL. \citet{pohlen2018observe} proposed a fixed value transform (used in Agent57, MEME and adapted in Dreamer-v3 \citep{hafner2025mastering}), and \citet{van2016learning} proposed POPART, adaptively normalizing through a transformation layer. Both methods transform the learned target rather than the reward, and so do not preserve the relative contributions of bonus terms such as entropy rewards
 \citep{haarnoja2018soft}. Return-based scaling \citep{schaul2021return} and MEME's variant instead rescale TD-errors directly using running statistics; we build on this TD-error scaling approach, but introduce a novel reward rescaling mechanism governed by second-order averaging. As we will show, this complementary mechanism is essential for preserving bonus scale integrity while maintaining optimization stability.

\section{The Pot Of Gold Algorithm (PoG)}
\label{sec:method}

Taking Beyond The Rainbow with Recurrent Integration via Simplified Encodings (BTR-RISE) \cite{clarkbeyond, clark2025recurrent} as our base agent (Appendix \ref{app:rise_edits}), we look to augment the algorithm through multi-policy learning. We describe the final PoG algorithm here.

\subsection{Multi-Policy Network Architecture}

\textbf{Network Architecture} - Our network architecture (Appendix \ref{app:pog_arch}) uses a shared convolutional torso and LSTM layer, $\phi(s)$, but with each policy retaining its own set of linear layers and output head \citep{kapturowski2022human}. This allows policies to develop distinct representations while benefiting from shared features. Concretely, for $K$ policies, we instantiate $K$ independent dueling networks \citep{wang2016dueling}, comprised of independent advantage networks $A_k: \mathbb{R}^d \rightarrow \mathbb{R}^{|\mathcal{A}|}$ and value networks $V_k: \mathbb{R}^d \rightarrow \mathbb{R}$, where $d$ is the dimensionality of the shared representation. The Q-value for policy $k$ is then $Q_k(s, a) = V_k(\phi(s)) + A_k(\phi(s), a) - \frac{1}{|\mathcal{A}|}\sum_{a'} A_k(\phi(s), a').$

\subsection{Policy Mixtures}
\label{subsec:mixture}
Rather than selecting a single policy for action selection, we derive behaviors by mixing different policies together \citep{fan2022generalized}. Given a set of active policies $\{k_0, \ldots, k_{m-1}\}$ with corresponding weights $\{w_0, \ldots, w_{m-1}\}$ summing to one and per-policy temperature parameters $\{\tau_0, \ldots, \tau_{m-1}\}$, we compute a mixed action distribution:
\begin{equation}
\pi_{\text{mix}}(a \mid s) = \sum_{i=0}^{m-1} w_i \cdot \text{softmax}\!\left(\frac{A^{\text{norm}}_{k_i}(s, a)}{\tau_i}\right),
\label{eq:mixture}
\end{equation}
from which actions are sampled stochastically. Each temperature $\tau_i$ controls the sharpness of policy $i$'s contribution: small values ($\tau \approx 0.01$) yield near-deterministic action selection, while larger values ($\tau \geq 1.0$) produce softer distributions that spread probability across actions. For this sharpness interpretation to hold consistently across policies, the inputs to each softmax must be on comparable scales. We therefore use a normalized advantage function $A^{\text{norm}}_k$ for each policy $k$, defined as
\begin{equation}
A^{\text{norm}}_k(s, a) = \frac{A_k(s, a) - \mu_{A_k}}{\max(\sigma_{A_k}, \epsilon)},
\label{eq:adv_norm}
\end{equation}
where $\mu_{A_k}$ and $\sigma_{A_k}$ are the running mean and standard deviation of $A_k$ computed over the last $10^6$ action selections, and $\epsilon = 10^{-2}$ prevents division by zero. Without this normalization, policies with larger variance (potentially through scale of returns) would dominate the mixture regardless of their assigned weights $w_i$. We learn three policies with discount rates $[0.99, 0.997, 0.9997]$.

\subsection{Meta-Controller Policy Mixture Selection}
\label{subsec:mixture_selection}

The policy mixture defined in Section~\ref{subsec:mixture} is parameterized by a tuple $\psi = (w_0, w_1, w_2, \tau_0, \tau_1, \tau_2) \in \Psi$, where $w_k \in [0,1]$ are mixture weights satisfying $\sum_k w_k = 1$ and $\tau_k > 0$ are per-policy temperatures. Each episode $e$ is collected under a single $\psi_e$, which is selected by the meta-controller at the episode start. Let $G_e(\psi_e)$ denote the undiscounted episodic return obtained at episode $e$ under $\psi_e$.

\paragraph{Objective.} Prior meta-controllers \citep{badia2020agent57} frame mixture selection at episode $e$ as a stationary optimization problem: find $\psi^\star_e = \arg\max_{\psi \in \Psi} \mathbb{E}[G_e(\psi)]$. This objective is appropriate at the end of training, where we want only to identify the best-performing mixture. During training, however, it neglects a second effect: the choice of $\psi_e$ also determines the distribution of data used to update all policies. Concentrating data collection on the currently best mixture reduces the diversity of data in the replay buffer, and starves other policies of on-policy experience, reducing their rate of improvement and, ultimately, the quality of the final mixture. The objective we actually care about is the expected return of the best available mixture \emph{at the end of training}, $\mathbb{E}[G_T(\psi^\star_T)]$, where $T$ is the training budget and $\psi^\star_T$ is selected after training concludes.

However, even optimizing the simpler per-episode objective, $\psi^\star_e$, is difficult. First, it is non-stationary: the value of $\mathbb{E}[G_e(\psi)]$ drifts as the underlying policies improve, so only recent episodes provide reliable evaluations of a given $\psi$. Second, it is high-variance: episodic returns can vary widely even for a fixed $\psi$ (especially in more stochastic environments), so many samples are needed to distinguish between candidate mixtures.

\paragraph{Method.} We address these challenges with an evolutionary meta-controller (inspired by \citet{jaderberg2017population}) that maintains a sliding window $\mathcal{W}$ of the $N$ most recently completed episodes, each labelled with its $\psi_e$ and return $G_e(\psi_e)$. At the start of each new episode $e$, the meta-controller selects $\psi_e$ according to one of three modes:
\begin{enumerate}
    \item \textbf{Exploit} (probability $p_E = 0.5$): $\psi_e = \hat{\psi}^\star_e$, where $\hat{\psi}^\star_e$ is the mixture in $\mathcal{W}$ with the highest mean return, restricted to mixtures evaluated on at least $n_{\min}$ episodes to avoid outliers.
    \item \textbf{Mutate} (probability $p_M = 0.3$): $\psi_e$ is obtained by applying a random mutation to $\hat{\psi}^\star_e$, such as perturbing a weight or shifting a temperature.
    \item \textbf{Random} (probability $p_R = 0.2$): $\psi_e$ is sampled uniformly from $\Psi$. 
\end{enumerate}

Once a mixture is proposed by any mode, it is used for $n_{\text{spawn}}$ consecutive episodes before the meta-controller returns to normal mode selection. This ensures that mixtures accumulate enough evaluations to cross the $n_{\min}$ threshold and become eligible for exploitation.

The sliding window addresses non-stationarity; the minimum-episode requirement $n_{\min}$ addresses variance; the $n_{\text{spawn}}$ rule ensures new candidates receive sufficient evaluation to be meaningfully compared against $\hat{\psi}^\star_e$. Mutation provides directed local search around $\hat{\psi}^\star_e$ while generating diverse behavior for exploration; random sampling ensures all policies continue to receive on-policy data and prevents convergence to local optima. While we considered alternatives, including bandit algorithms and genetic algorithms, the benefits of such optimizers are diminished by the lack of a properly specified objective function. We hope our work motivates future research into principled objectives for meta-control in multi-policy RL.

\subsection{Balanced Learning Across Policies}
\label{subsec:balance}

Learning multiple policies jointly introduces a balancing problem: policies with different discount factors produce Q-values and TD-errors at different scales, so without intervention may be learned unequally. We address this through two complementary mechanisms: TD-error rescaling, which balances per-policy loss magnitudes after TD-errors are computed, and reward rescaling, which controls the scale of the learning target before TD-errors are formed.

\paragraph{TD-error rescaling.} Policies with larger standard deviations of Q-values naturally produce larger TD-errors and, hence, larger losses. Prior work has addressed this with running-statistics rescaling: \citet{schaul2021return} proposed return-based scaling, later adapted in MEME \citep{kapturowski2022human} to use loss directly. We follow this line of work, dividing all TD-errors by the median of per-batch TD-error standard deviations over the last 1000 batches. We use the median rather than the mean because RL losses tend to be long-tailed \citep{garg2021proximal}, which distorts mean-based estimates. MEME additionally divides by the maximum of the running and per-batch standard deviation to prevent disruptive gradients; we found this harmed learning on environments with large rewards, whose TD-errors would be disproportionately shrunk. We find this safeguard unnecessary once reward scales themselves are controlled, as discussed below.

\paragraph{Reward rescaling.} Learning value functions across a wide range of reward magnitudes has a long history. \citet{pohlen2018observe} proposed a value transform applied to the target (used in MEME and LBC), and \citet{van2016learning} proposed POPART, which adaptively normalizes targets through a transformation layer. Both methods transform the learned target rather than the reward itself, and consequently do not account for additive bonus terms such as intrinsic rewards or entropy terms \citep{haarnoja2018soft}, whose relative contributions become inconsistent across discount rates and reward magnitudes. Since our base algorithm BTR-RISE uses Munchausen RL \citep{vieillard2020munchausen}, preserving these bonuses is important. BTR-RISE alternatively uses reward clipping, which mitigates scale issues but alters the optimal policy.

We adopt per-policy clipped reward rescaling \citep{stable-baselines3}, which divides rewards by a running estimate of the standard deviation of the rolling sum of discounted rewards, $\sigma$, keeping bonus contributions consistent across policies. The method has one significant drawback: the optimization target becomes non-stationary, since $\sigma$ changes as the agent's policy changes. We introduce two modifications to address this. First, we replace the rolling sum of discounted rewards with $\epsilon$-truncated returns, which more accurately reflect the returns experienced by the agent (Appendix \ref{app:computing_returns}). Second, we replace the running standard deviation with a second-order average: in addition to maintaining a running standard deviation over all returns, we maintain a running mean of that estimate over training. This dampens the effect of recent returns on $\sigma$ and slows its drift as the agent's policy changes (Appendix \ref{app:second_order}). The reward rescaling appears within the standard DQN target as:
\begin{equation}
    Q_{\text{target}} = \mathrm{clip}\!\left(\frac{r_t}{\alpha \sigma}, -V_{\text{clip}}, V_{\text{clip}}\right) + \gamma \max_{a \in \mathcal{A}} Q_{\theta'}(s_{t+1}, a),
    \label{eq:target}
\end{equation}
where $\sigma$ is the second-order average of the standard deviation of $\epsilon$-truncated returns, $V_{\text{clip}}$ is the clipping range, $\alpha$ is a hyperparameter controlling the number of standard deviations to divide by, and $\theta'$ are the target network parameters. We present the rescaling for the DQN target for clarity; the full PoG target additionally includes the Munchausen entropy bonus \citep{vieillard2020munchausen} and the IQN distributional formulation \citep{dabney2018implicit}. We show in Section~\ref{sec:analysis} that the value of $\alpha$ has a substantial effect on stability.

\section{Evaluation}
\label{sec:eval}
\begin{figure}[!htbp]
    \centering
    \includegraphics[width=\linewidth]{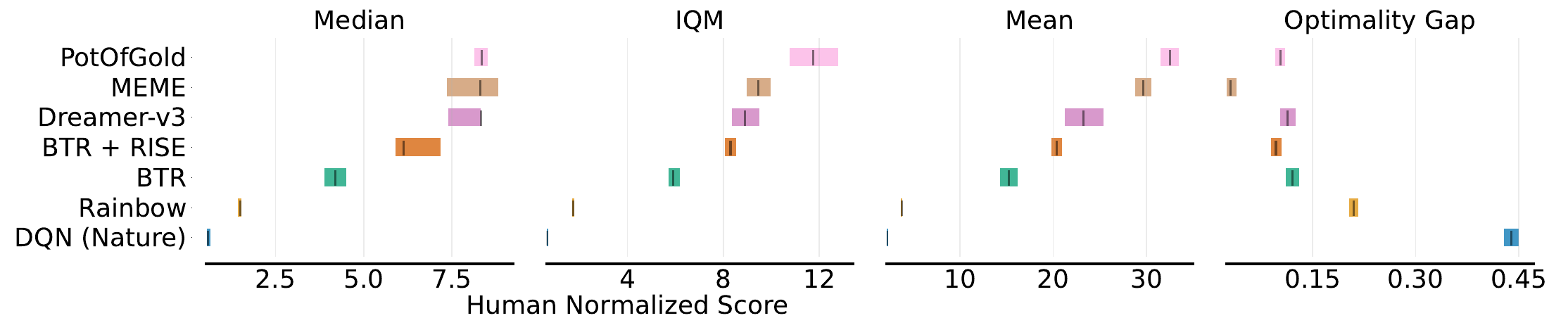}
    \caption{Final performance on Atari-57 at 200M frames, following \citet{machado2018revisiting}. All sub-plots show aggregations of human-normalized scores (1.0 = human-level) using \citet{agarwal2021deep}'s methods; Optimality Gap measures average shortfall below human performance, where lower is better. PoG achieves the highest Median, IQM, and Mean of all compared methods.}
    \label{fig:perform}
\end{figure}

We evaluate Pot of Gold (PoG) on the Atari-57 benchmark at the standard 200M-frame budget, following the evaluation protocol of \citet{machado2018revisiting} with sticky actions (each action has a 25\% chance of being repeated regardless of the agent's choice), no life information, and 30 no-op starts. Figure~\ref{fig:perform} shows the final performance using \citet{agarwal2021deep}'s recommended box plot.

\textbf{PoG achieves the highest recorded IQM and mean performance on Atari-57 (200M) under the standard protocol to our knowledge}. Furthermore, PoG runs on a single consumer GPU and is the first algorithm at this performance level to release open-source code, in contrast to the distributed infrastructure required by prior state-of-the-art methods such as MEME (Appendix~\ref{app:compute_breakdown}).

Our comparison is restricted to algorithms evaluated under the same protocol \citep{machado2018revisiting}. Some prior algorithms have published results only under different protocols (e.g., without sticky actions) and are therefore omitted from Figure~\ref{fig:perform}; see Appendix~\ref{app:more_algos} for these comparisons. Full results tables, per-game performance curves, performance profiles, hyperparameters, and an algorithm breakdown are given in Appendices~\ref{app:full_results_table}, \ref{app:indiv_graph}, \ref{app:hyperparams}, and \ref{app:total_pog}.

\section{Analysis}
\label{sec:analysis}

We now analyze multi-policy learning and reward rescaling using the Pot of Gold algorithm. We perform experiments using a subset of five games (Appendix \ref{app:env_choice}) inspired by \citet{aitchison2023atari}, with plots averaged over 3 seeds and showing 95\% confidence intervals.

\subsection{What is Pot of Gold Learning?}
\label{subsec:what_pog}

\begin{figure}[!tb]
    \centering
    \includegraphics[width=0.9\linewidth]{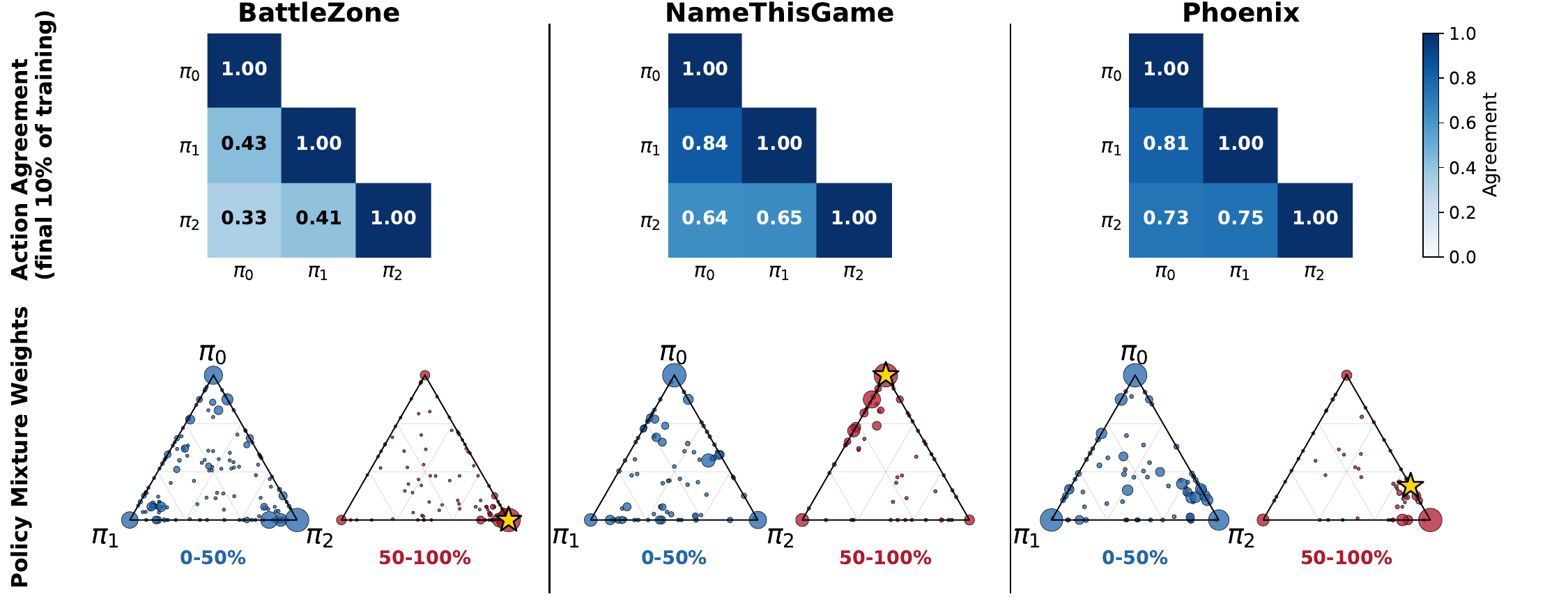}
    \caption{Analysis of what the main PoG algorithm learned, with each column showing different environments from Atari-3. \textbf{Top:} Matrix showing how often the different policies agreed on the best action. \textbf{Bottom:} Triangles showing which policy mixtures were used by PoG during the first and last 50\% of training. $\pi_0,\pi_1,\pi_2$ correspond to the discount rates $\gamma=0.99,0.997,0.9997$ respectively. Stars show the best policy selected for final evaluation.}
    \label{fig:what_policies}
\end{figure}

We start our analysis by first characterizing what PoG itself learns. Figure~\ref{fig:what_policies} shows how often policies agreed on the best action and which policy mixtures were used. We find that action agreement among heads fluctuated wildly across environments, ranging from just 33\% agreement in BattleZone, to 84\% in NameThisGame. We also find that a wide range of policy mixtures are used early in training, but later converge. Interestingly, Phoenix performed best with a mixture, rather than a single policy. Many more figures can be found in Appendices \ref{app:action_agree}, \ref{app:meta_controller}, \ref{app:meta_controller_ablate} and \ref{app:stoch}. 

\subsection{Why is Multi-Policy Learning Effective?}
\label{subsec:why_mpl}

We examine three common explanations for the benefits of multi-policy learning over single-policy baselines. For each theory, we design a targeted experiment that isolates the mechanism in question.

\begin{figure}[!htbp]
    \centering
    \includegraphics[width=0.9\linewidth]{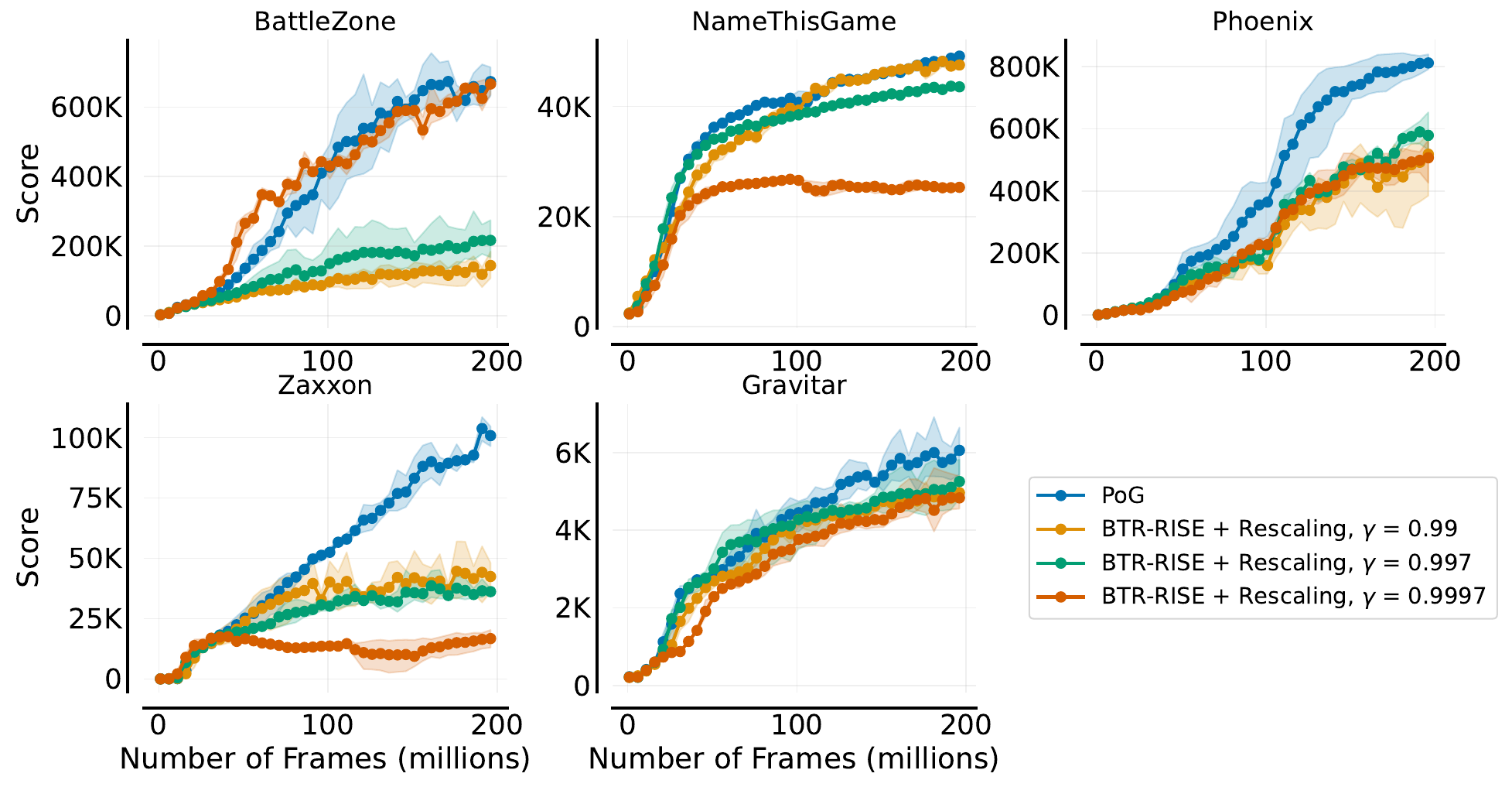}
    \caption{Testing \textbf{T1}: performance of multi-policy PoG compared to single-policy variants trained with fixed discount rates. BattleZone and NameThisGame simply select the most suitable policy for the task; however, our results on Phoenix and Zaxxon suggest that the benefits of multi-policy RL extend beyond this, yielding better performance than any policy trained in isolation. Furthermore, for Zaxxon, PoG's final policy mixture converged to $\gamma=0.9997$ (as shown in Appendix \ref{app:meta_controller}), yet this discount rate performed the worst in isolation of all three. }
    \label{fig:discount_rates}
\end{figure}

\textbf{T1 --- Discount rate selection (Figure \ref{fig:discount_rates})} If the primary benefit of multi-policy learning comes from the agent identifying a good discount rate, then a single-policy agent trained with that discount rate should match multi-policy performance. We test this by running single-policy baselines with all three different discount rates used by PoG.

\begin{figure}[!htbp]
    \centering
    \includegraphics[width=0.85\linewidth]{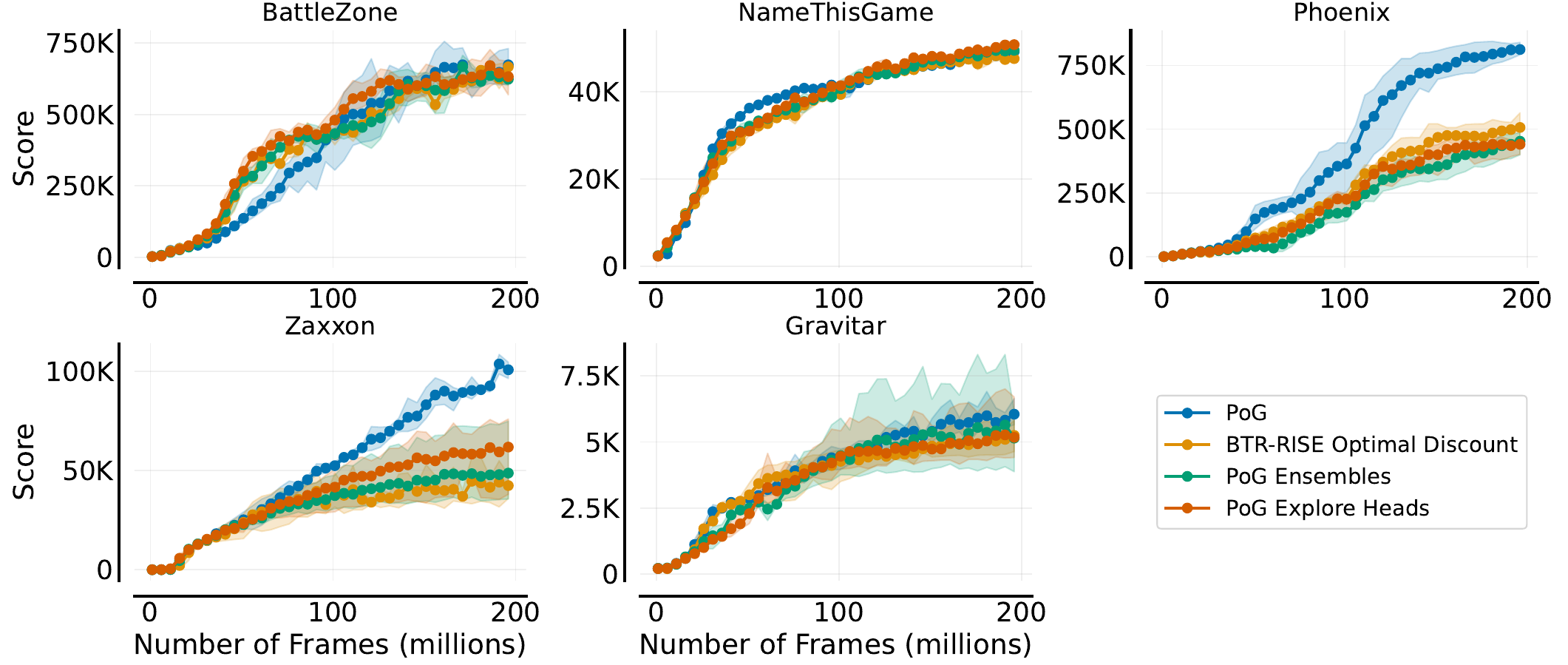}
    \caption{Testing \textbf{T2} and \textbf{T3}: the \textit{ensemble} variant averages three policies trained with the optimal discount rate; the \textit{explore} variant acts according to a single randomly-selected policy at each episode. Both use the per-environment optimal discount rate from Figure~\ref{fig:what_policies}. We find that both ensembles and unique value heads provided a negligible benefit, and thus are not the drivers behind multi-policy RL. Instead, this indicates that RL algorithms benefit from learning from data generated by diverse policies (proposed by \citet{fan2022generalized}), such as those with different objectives.}
    \label{fig:ensemble_explore}
\end{figure}

\textbf{T2 --- Ensembling (Figure \ref{fig:ensemble_explore})} If the benefit partly comes from averaging over multiple value estimates, we can test this by acting according to the mean of three independently-trained policies, all using the optimal discount rate. This preserves ensemble averaging but removes exploration diversity since only the mean is ever used.

\textbf{T3 --- Exploration from randomized heads (Figure \ref{fig:ensemble_explore})} Bootstrapped DQN \citep{osband2016deep, osband2018randomized} argues that using multiple randomized value heads aids exploration. To test this, we train three policies with the optimal discount rate and, at each episode, act according to a single policy.

\subsection{What Data Should We Learn From?} \label{subsec:whatdata}
\begin{figure}[!htbp]
    \centering
    \includegraphics[width=0.9\linewidth]{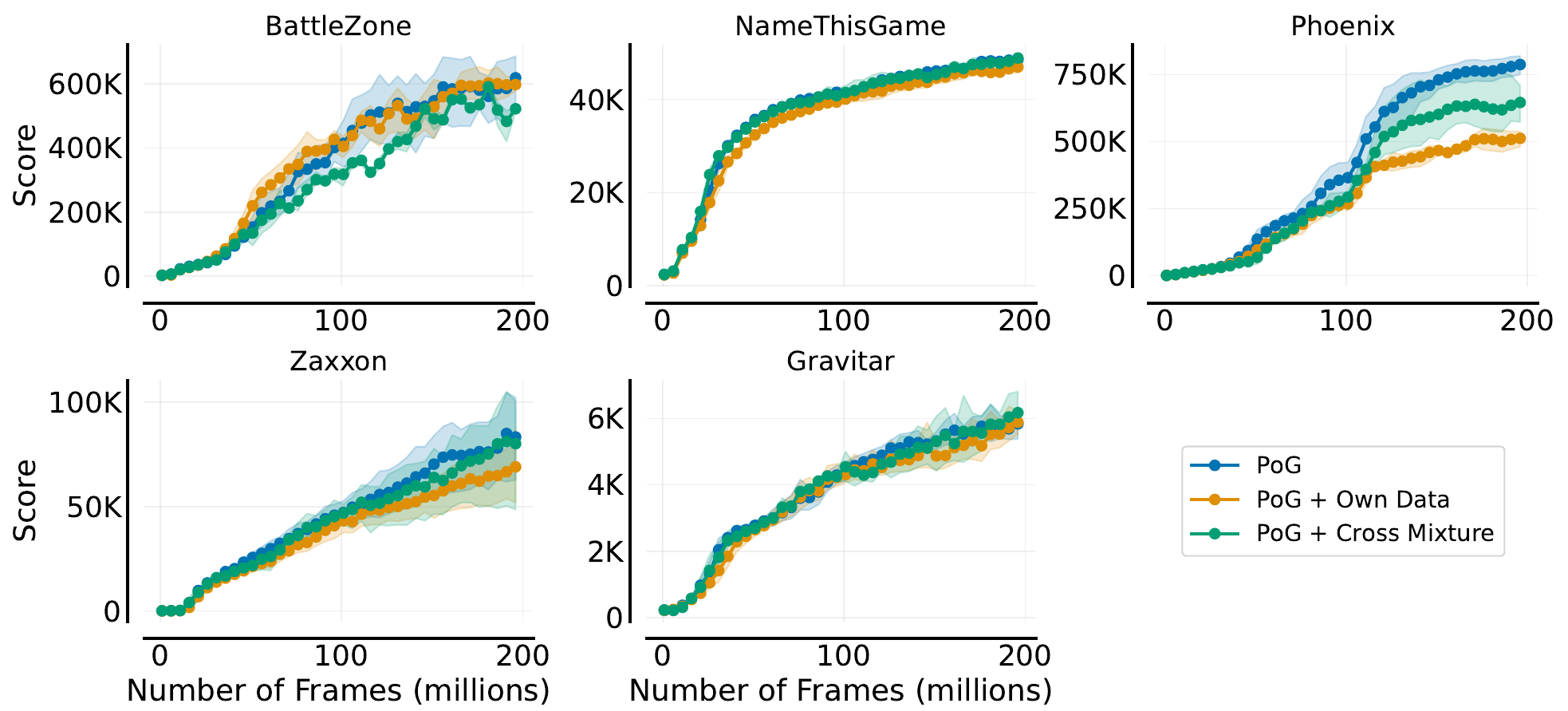}
    \caption{Performance of PoG variants where policies learn only from their own data or via cross-mixture training versus the default where all policies learn from all data. We find that all approaches performed similarly, with the exception of Phoenix where learning from all data indiscriminately performs best, despite this resulting in uncorrected off-policy updates (via n-step). }
    \label{fig:which_data}
\end{figure}

Unlike Agent57, PoG trains every policy on all collected data regardless of which policy acted. MEME proposed an intermediate approach called cross-mixture training, where each policy's loss is weighted toward data it collected. We test two variants of PoG in Figure \ref{fig:which_data}: one where policies learn only from data they collected (weighted by their mixture contribution), and one using MEME's cross-mixture training with $\eta = 0.5$. We find consistent results when applying multi-policy learning to PPO (Appendix \ref{sec: ppo-data-sharing}), where restricting each head to its own data reduces performance compared to the data-sharing variant.

\subsection{Balancing the Learning of Multiple Policies}

Section~\ref{subsec:balance} introduced reward rescaling using a second-order average of the standard deviation of $\epsilon$-truncated returns. We ablate the two key design choices in this method: the use of second-order averaging and the value of the scaling coefficient $\alpha$.

\begin{figure}[!htbp]
    \centering
    \includegraphics[width=0.95\linewidth]{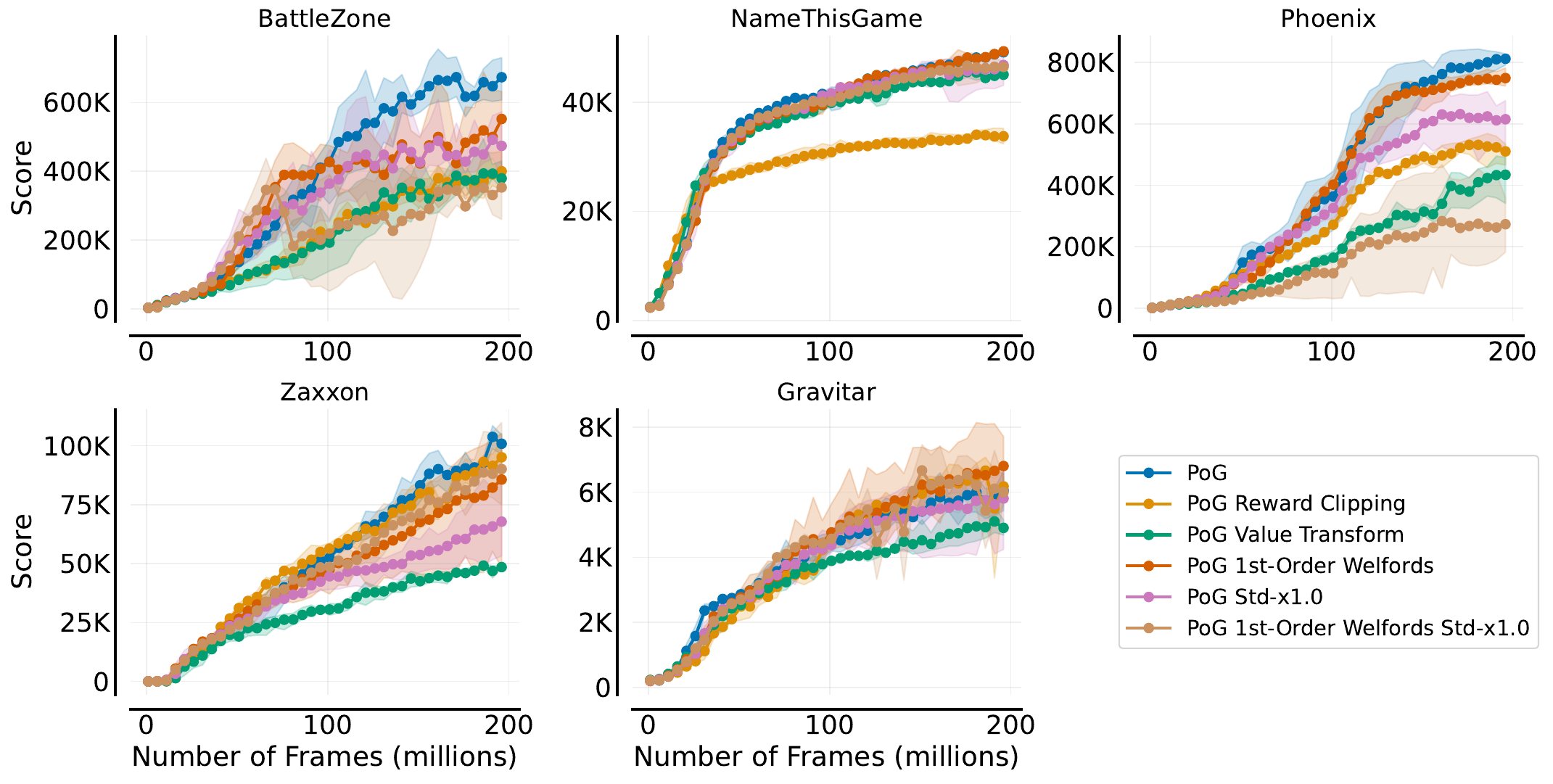}
    \caption{Ablation of PoG's reward rescaling design choices. ``no second-order'' refers to using standard Welford's method. $\alpha$ denotes the number of standard deviations of returns by which rewards are divided. We find that PoG's rescaling method outperforms prior approaches such as clipping and value transforms reliably. Furthermore, we find that without both 2nd order Welford's method and $\alpha=0.5$, this leads to instability. Without these mechanisms, on BattleZone and Phoenix we observe performance collapse across multiple seeds.}
    \label{fig:balance}
\end{figure}

Figure~\ref{fig:balance} shows that both choices are important for stable training. Interestingly, $\alpha$ has a large effect: $\alpha = 1$ produces unstable learning with frequent collapses, while $\alpha = 0.5$ (as used in PoG) trains far more reliably. Furthermore, we also test PoG with other approaches for balancing scale, including reward clipping and value transform used in MEME.

\subsection{PoG's Improvements Applied to PPO}

Given the performance demonstrated by PoG, we look to replicate our results on an unrelated algorithm, namely the popular PPO \citep{schulman2017proximal}. Table \ref{tab:ppo} shows that PoG's improvements also provide significant advantages even on an unrelated algorithm.

\begin{center}
\begin{table}[H]
\centering
\caption{Performance of PPO (based on the CleanRL implementation \citep{huang2022cleanrl}) with PoG's different improvements on Atari-3 at 200M frames. Details can be found in Appendix \ref{app:ppo}.}
\begin{tabular}{c c c c c c c c}
    \toprule
    Algorithm & BattleZone & NameThisGame & Phoenix\\
    \hline
    Baseline PPO & 37.4K $\pm$ 9.7K & 16.7K $\pm$ 3.1K & 95.1K $\pm$ 50.1K \\
    + Rescaling & 61.0K $\pm$ 22.8K & 23.4K $\pm$ 3.4K & 94.1K $\pm$ 58.5K\\
    + Multi-Policy + Rescaling & \textbf{101.4K} $\pm$ 38.2K & \textbf{24.0K} $\pm$ 1.5K & \textbf{204.6K} $\pm$ 74.6K \\
    \bottomrule
\end{tabular}
\label{tab:ppo}
\end{table}
\end{center}

\section{Conclusion, Discussion and Limitations}
\label{sec:dis}

Throughout this paper, we proposed a novel algorithm, Pot of Gold (PoG), which achieves near-level performance on the Atari-57 benchmark with resources that are far more accessible than those used in many prior works, using just 11 hours on a desktop PC. Furthermore, through our analyses, we provided empirical insight into multi-policy methods and balancing the learning of different policies. We find that multi-policy RL provides performance improvements both through choosing suitable policies for a task, but also through learning from a diverse group of policies, supporting the work of \citet{fan2022generalized}. We also demonstrated that second-order averaging for return tracking can help mitigate non-stationarity, and that the number of standard deviations to divide rewards by, $\alpha$, plays an important role.

Key limitations of the work include the sole use of the Atari benchmark. Furthermore, applying the improvements from PoG to other base algorithms would provide stronger evidence for our claims. Additionally, our contributions are largely practical and empirical; we hope future work can strengthen our findings with the necessary theory. While PoG achieves SOTA performance in terms of IQM (see Appendix \ref{app:more_algos} for caveats), it still fails to learn on hard exploration games, such as Pitfall. Agents such as MEME use intrinsic rewards \citep{burda2018exploration} to make progress in these environments, which could later be added to PoG. Lastly, while PoG improved the final performance over 200M frames, it often did not see improvement until later in training. Work on increasing the replay ratio \citep{d2022sample} may increase sample efficiency.

\newpage
\bibliographystyle{plainnat}
{\small
\bibliography{sample}
}

\newpage
\appendix
\addcontentsline{toc}{section}{Appendix}
\part{Appendices}
\parttoc
\newpage

\begin{table}[!htbp]
\section{Full Results Table}
\label{app:full_results_table}
\centering
{\fontsize{9.5}{9.5}\selectfont
\captionof{table}{Scores at 200M Frames on the Atari-57 benchmark. These use the final score, not the best score as done in some previous work. All scores here use sticky actions.}
    \begin{adjustbox}{max width=\textwidth,center}
    \begin{tabular}{c c c c c c c c c c}
    \toprule

Game & Random & Human & DQN (Nature) & Rainbow & BTR & BTR + RISE & Dreamer-v3 & MEME & PotOfGold \\
\midrule
Alien & 228 & 7128 & 2355 & 3610 & 16657 & 23763 & 10977 & 48076 & \textbf{88192} \\
Amidar & 6 & 1720 & 1269 & 2390 & 7201 & \textbf{14387} & 3612 & 7280 & 14306 \\
Assault & 222 & 742 & 1526 & 3491 & 12923 & 19942 & 26010 & 27839 & \textbf{66060} \\
Asterix & 210 & 8503 & 2803 & 16547 & 221819 & 332399 & 441763 & 843494 & \textbf{931169} \\
Asteroids & 719 & 47389 & 847 & 1494 & 101441 & 65735 & \textbf{348684} & 212461 & 233903 \\
Atlantis & 12850 & 29028 & 843372 & 791394 & 803739 & 889978 & \textbf{1553222} & 1462276 & 920217 \\
BankHeist & 14 & 753 & 560 & 1070 & 1465 & 1627 & 1083 & \textbf{6448} & 1457 \\
BattleZone & 2360 & 37188 & 18426 & 40317 & 135600 & 338143 & 419653 & \textbf{756298} & 656390 \\
BeamRider & 364 & 16926 & 5203 & 6084 & 75190 & \textbf{110521} & 37073 & 54395 & 100345 \\
Berzerk & 124 & 2630 & 467 & 832 & 9067 & 4664 & 10557 & \textbf{16266} & 729 \\
Bowling & 23 & 161 & 30 & 43 & 47 & 31 & 250 & \textbf{265} & 86 \\
Boxing & 0 & 12 & 79 & 98 & \textbf{100} & \textbf{100} & \textbf{100} & \textbf{100} & 99 \\
Breakout & 2 & 30 & 92 & 109 & 613 & 509 & 384 & 521 & \textbf{680} \\
Centipede & 2091 & 12017 & 2378 & 6595 & 43371 & 60648 & 554553 & 55068 & \textbf{605182} \\
ChopperCommand & 811 & 7388 & 2722 & 13030 & 682840 & 794513 & 802698 & 170450 & \textbf{910589} \\
CrazyClimber & 10780 & 35829 & 103550 & 146263 & 133767 & 164439 & 193204 & \textbf{272227} & 192520 \\
Defender & 2874 & 18689 & 6386 & 59845 & 338854 & 486877 & \textbf{579875} & 521330 & 413793 \\
DemonAttack & 152 & 1971 & 5437 & 17411 & 134375 & 135597 & \textbf{142109} & 130545 & 141823 \\
DoubleDunk & -19 & -16 & -5 & 22 & 23 & 23 & \textbf{24} & 23 & 21 \\
Enduro & 0 & 860 & 642 & 2165 & 1766 & \textbf{2361} & 2166 & 2339 & 2347 \\
FishingDerby & -92 & -39 & -2 & 42 & 57 & 56 & \textbf{82} & 68 & 59 \\
Freeway & 0 & 30 & 26 & \textbf{34} & \textbf{34} & \textbf{34} & \textbf{34} & \textbf{34} & \textbf{34} \\
Frostbite & 65 & 4335 & 483 & 8310 & 13768 & 40341 & 41888 & 137638 & \textbf{171279} \\
Gopher & 258 & 2412 & 5441 & 9988 & 48082 & 68707 & 87600 & \textbf{105836} & 102228 \\
Gravitar & 173 & 3351 & 209 & 1249 & 3618 & 3898 & 12570 & \textbf{12864} & 6002 \\
Hero & 1027 & 30826 & 15767 & \textbf{46290} & 25132 & 23702 & 40677 & 27999 & 31631 \\
IceHockey & -11 & 1 & -7 & 0 & 42 & 49 & \textbf{57} & 38 & 38 \\
Jamesbond & 29 & 303 & 671 & 996 & 28256 & 52444 & 24010 & \textbf{144865} & 111216 \\
Kangaroo & 52 & 3035 & 10745 & 13006 & 13155 & 13690 & 12229 & \textbf{15559} & 14236 \\
Krull & 1598 & 2666 & 6030 & 4369 & 11083 & 43602 & 69858 & \textbf{127340} & 127159 \\
KungFuMaster & 258 & 22736 & 22397 & 27066 & 46383 & 125305 & 154893 & \textbf{182036} & 136575 \\
MontezumaRevenge & 0 & 4753 & 0 & 500 & 0 & 0 & 1852 & \textbf{2890} & 3 \\
MsPacman & 307 & 6952 & 3432 & 3989 & 10081 & 12923 & 24079 & \textbf{25159} & 7839 \\
NameThisGame & 2292 & 8049 & 7549 & 8901 & 27358 & 31932 & \textbf{77809} & 29029 & 48998 \\
Phoenix & 761 & 7243 & 4993 & 8800 & 235679 & 507672 & 316606 & 440354 & \textbf{816563} \\
Pitfall & -229 & 6464 & -45 & -27 & 0 & 0 & 0 & \textbf{236} & -2 \\
Pong & -21 & 15 & 16 & 20 & \textbf{21} & \textbf{21} & 20 & 19 & \textbf{21} \\
PrivateEye & 25 & 69571 & 1113 & 21353 & 100 & 154 & 26432 & \textbf{90596} & 405 \\
Qbert & 164 & 13455 & 9801 & 18332 & 39462 & 120112 & \textbf{201084} & 137998 & 111913 \\
Riverraid & 1338 & 17118 & 9726 & 20676 & 23704 & 23267 & 48080 & 36680 & \textbf{121055} \\
RoadRunner & 12 & 7845 & 38431 & 55104 & 258356 & 465631 & 150402 & 515838 & \textbf{567403} \\
Robotank & 2 & 12 & 59 & 67 & 78 & 87 & \textbf{132} & 93 & 84 \\
Seaquest & 68 & 42055 & 2416 & 9591 & 428263 & 256634 & 356584 & 474165 & \textbf{594684} \\
Skiing & -17098 & -4337 & -16282 & -29269 & -8286 & -9682 & -29965 & -3339 & \textbf{-3337} \\
Solaris & 1236 & 12327 & 1478 & 1687 & 853 & 5822 & 5851 & \textbf{13124} & 5783 \\
SpaceInvaders & 148 & 1669 & 1798 & 4455 & 40195 & \textbf{46231} & 15005 & 26243 & 37952 \\
StarGunner & 664 & 10250 & 48498 & 57256 & 535798 & \textbf{686531} & 408961 & 173678 & 523830 \\
Surround & -10 & 6 & -7 & \textbf{10} & \textbf{10} & \textbf{10} & 9 & \textbf{10} & \textbf{10} \\
Tennis & -24 & -8 & -3 & 0 & \textbf{24} & \textbf{24} & -3 & 23 & 8 \\
TimePilot & 3568 & 5229 & 3704 & 11959 & 104209 & 63849 & \textbf{314947} & 159728 & 80332 \\
Tutankham & 11 & 168 & 103 & 245 & 297 & 255 & \textbf{395} & 384 & 247 \\
UpNDown & 533 & 11693 & 8798 & 37936 & 391439 & 454175 & \textbf{614065} & 478536 & 461350 \\
Venture & 0 & 1188 & 13 & 1537 & 1 & 1818 & 0 & \textbf{2318} & 1 \\
VideoPinball & 0 & 17668 & 38721 & 460245 & 573774 & 519836 & \textbf{940631} & 750859 & 890680 \\
WizardOfWor & 564 & 4756 & 1474 & 7952 & 42236 & 50805 & \textbf{99136} & 65006 & 68602 \\
YarsRevenge & 3093 & 54577 & 23964 & 46456 & 209499 & 479235 & \textbf{675774} & 654252 & 537586 \\
Zaxxon & 32 & 9173 & 4471 & 14983 & 47078 & 66978 & 78443 & 85322 & \textbf{105078} \\
\midrule
Median ($\uparrow$) & 0.000 & 1.000 & 0.588 & 1.493 & 4.199 & 6.134 & 8.325 & 8.306 & \textbf{8.345} \\
IQM ($\uparrow$) & 0.000 & 1.000 & 0.657 & 1.736 & 5.918 & 8.299 & 8.912 & 9.467 & \textbf{11.747} \\
Mean ($\uparrow$) & 0.000 & 1.000 & 2.195 & 3.737 & 15.264 & 20.359 & 23.258 & 29.675 & \textbf{32.515} \\
Optimality Gap ($\downarrow$) & 0.000 & 1.000 & 0.439 & 0.21 & 0.121 & 0.097 & 0.113 & \textbf{0.031} & 0.103 \\
\textgreater Human & - & - & 19 & 41 & 49 & 50 & 51 & \textbf{54} & 50 \\
\bottomrule

    \end{tabular}
    \end{adjustbox}
}
\end{table}

\newpage
\FloatBarrier

\section{Full Results Graphs}
\label{app:indiv_graph}

\subsection{Atari-57 Performance Profiles}

\begin{figure}[H]
    \centering
    \includegraphics[width=1.0\linewidth]{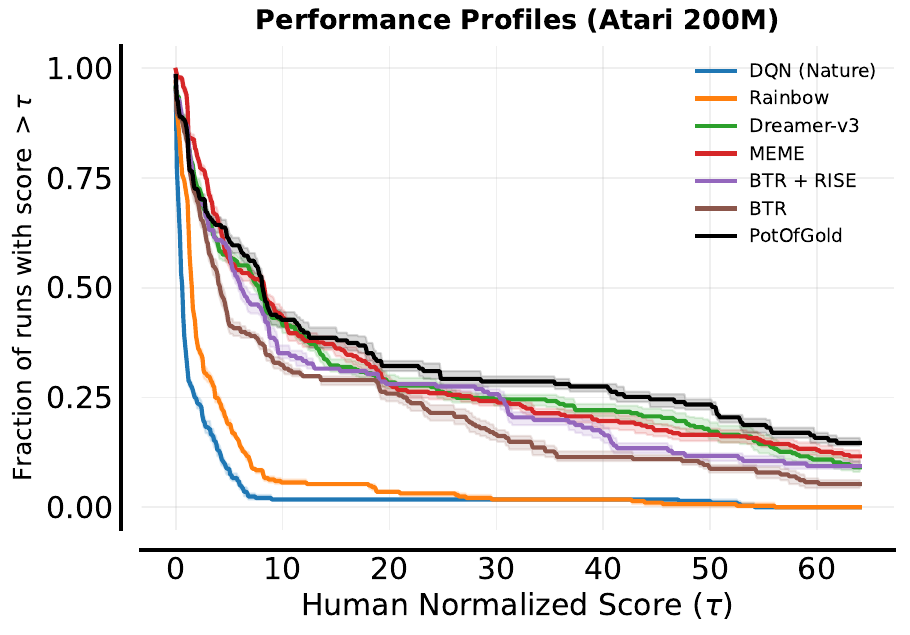}
    \caption{Performance profiles recommended by \citet{agarwal2021deep}, showing which fraction of games exceed a given Human-Normalized Score (HNS).}
    \label{fig:perf_prof}
\end{figure}

As recommended by \citet{agarwal2021deep}, Figure \ref{fig:perf_prof} displays performance profiles, indicating what fraction of games exceed a given Human-Normalized Score (HNS).

\subsection{Sample Efficiency Curves}

To show the averaged performance of PoG across 55 games (we were unable to find curve data for other algorithms for \textit{Defender} and \textit{Surround}), we show the IQM performance across training. Interestingly, PoG never reaches a plateau like all other shown algorithms, indicating its performance could continue to increase with more samples.

\begin{figure}[H]
    \centering
    \includegraphics[width=1.0\linewidth]{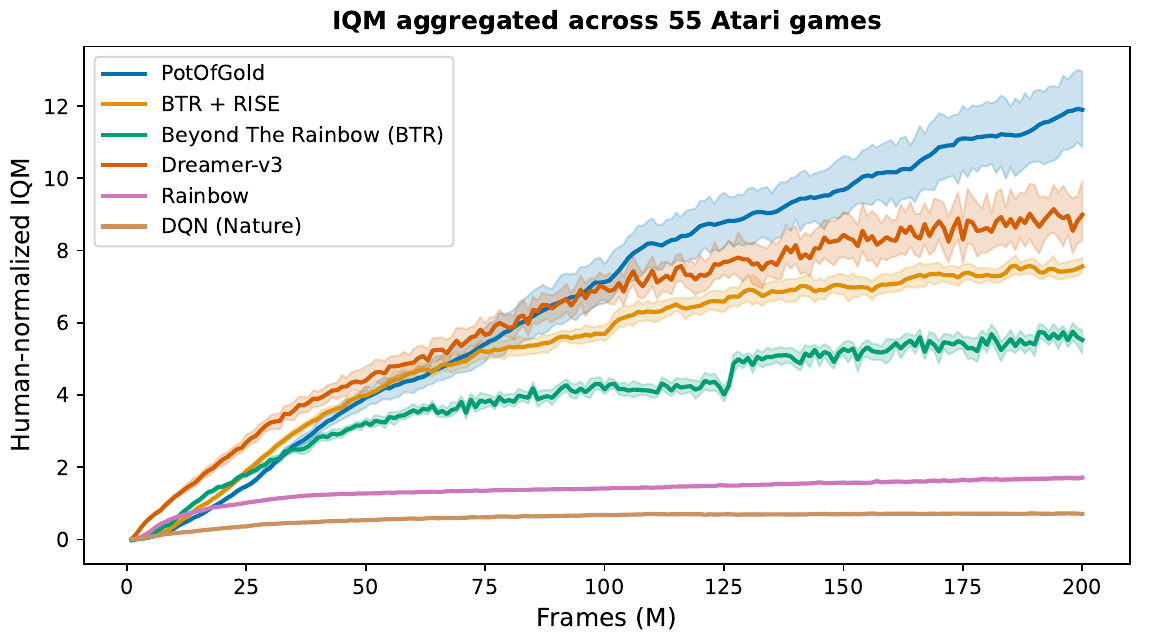}
    \caption{Interquartile Mean performance on 55 Atari games throughout training.}
    \label{fig:sample}
\end{figure}

\subsection{Atari-57 Walltime Efficiency Graph}

\begin{figure}[H]
    \centering
    \includegraphics[width=1.0\linewidth]{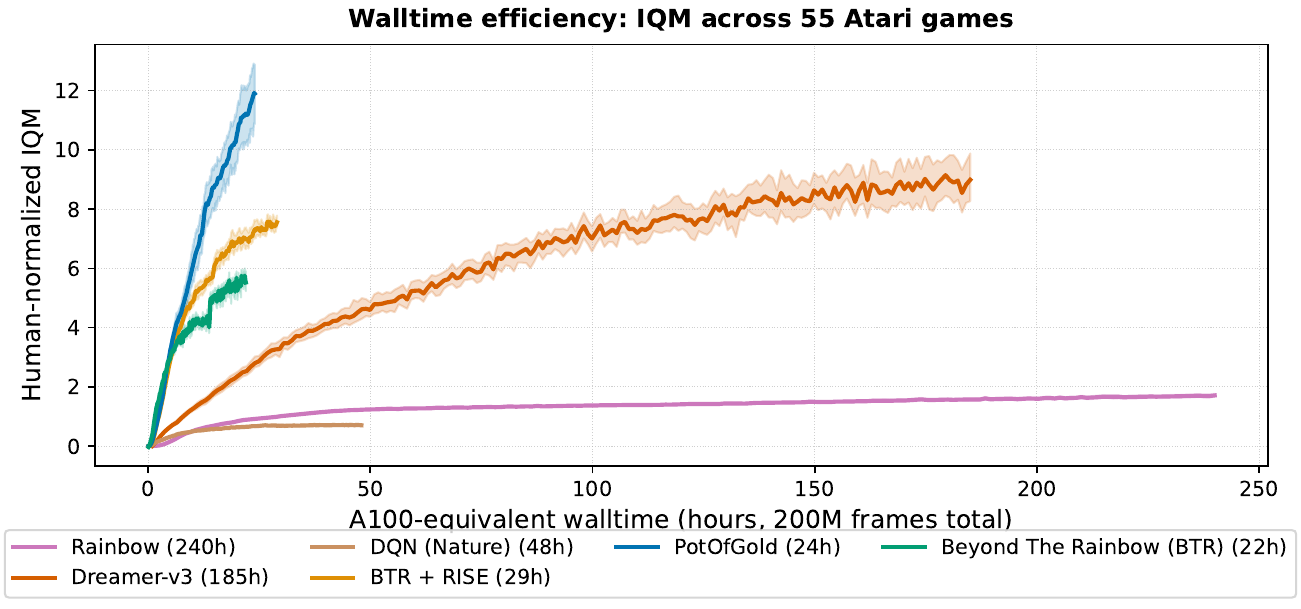}
    \caption{Interquartile Mean performance on 55 Atari games throughout training, using A100 walltime hours as the X-axis. All results stop at 200M frames. DQN and Rainbow DQN did not state which GPU they used, so results may be inaccurate.}
    \label{fig:walltime}
\end{figure}

To demonstrate the compute accessibility and efficiency of PoG, Figure \ref{fig:walltime} plots IQM performance against walltime.

\subsection{Atari-57 Improvement over Base Algorithm}

\begin{figure}[H]
    \centering
    \includegraphics[width=1.0\linewidth]{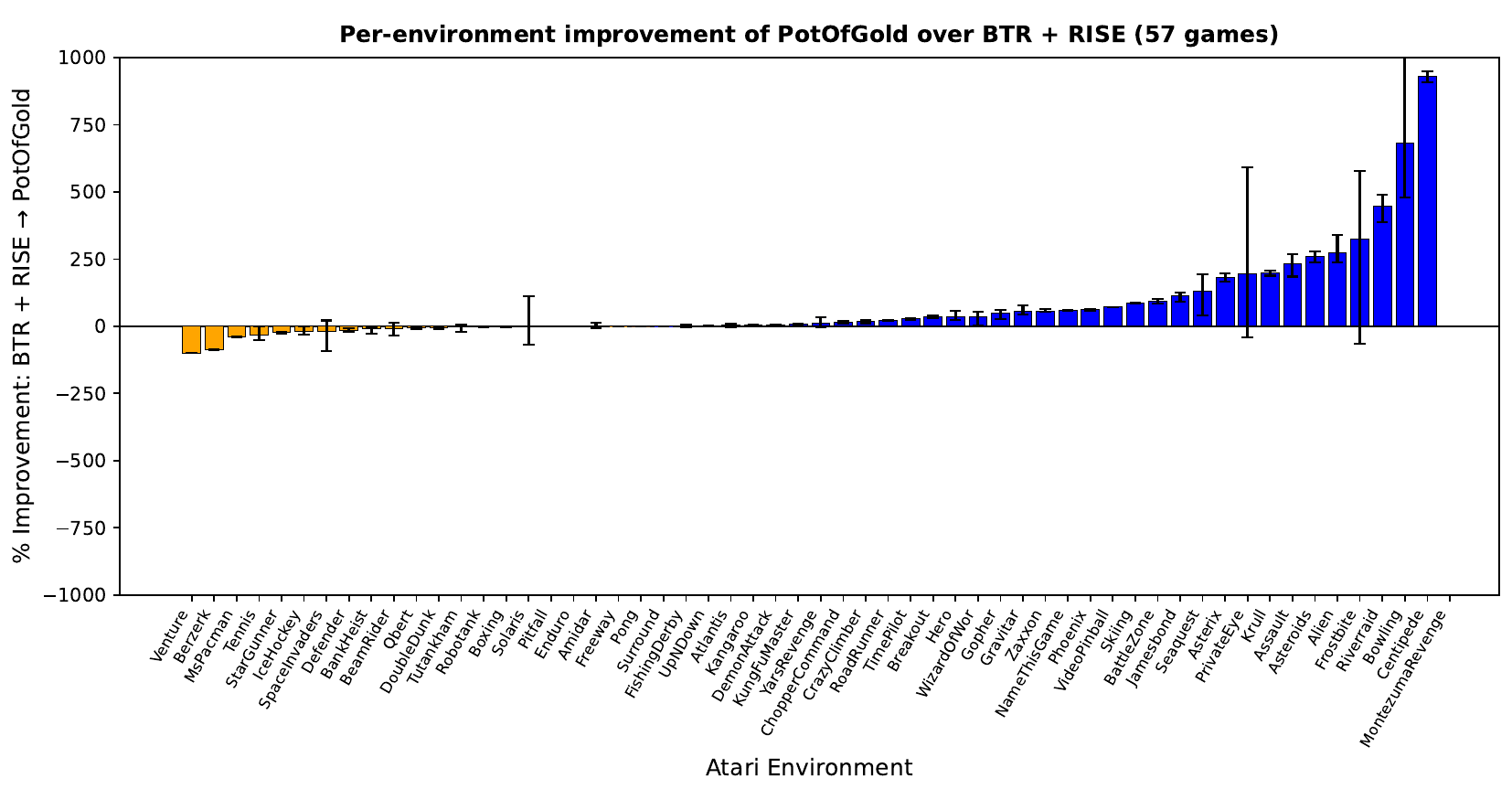}
    \caption{Improvement from our base algorithm, BTR-RISE, to PoG.}
    \label{fig:improve}
\end{figure}

\begin{figure}[H]
    \centering
    \includegraphics[width=1.0\linewidth]{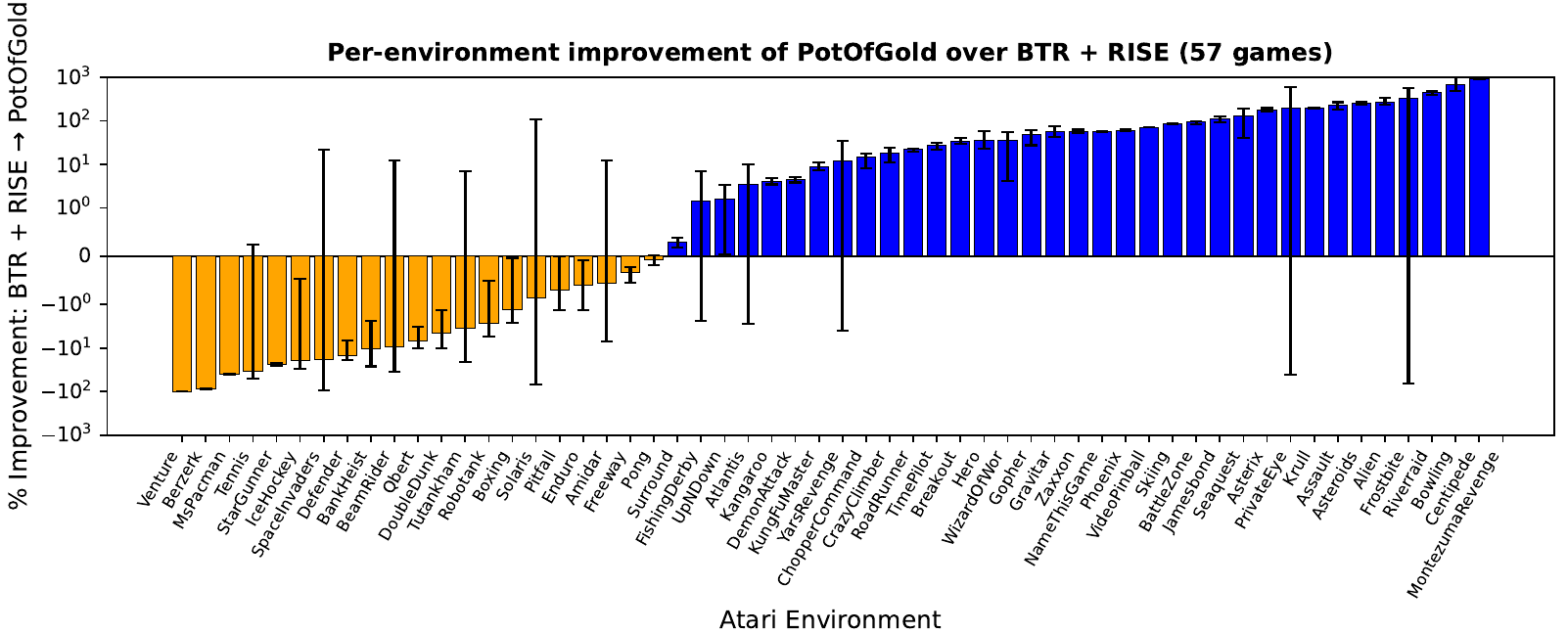}
    \caption{Improvement from our base algorithm, BTR-RISE, to PoG, using a log scale.}
    \label{fig:improve_log}
\end{figure}

To provide a demonstration of what environments PoG improves, Figures \ref{fig:improve} and \ref{fig:improve_log} show relative performance improvement from our base algorithm, BTR-RISE. We provide both regular axes and log axes, as log axes often make minor differences look significant, but regular axes can be distorted by outliers.

\subsection{Individual Results Graphs}

\begin{figure}[!htbp]
    \centering
    \includegraphics[width=1.0\linewidth]{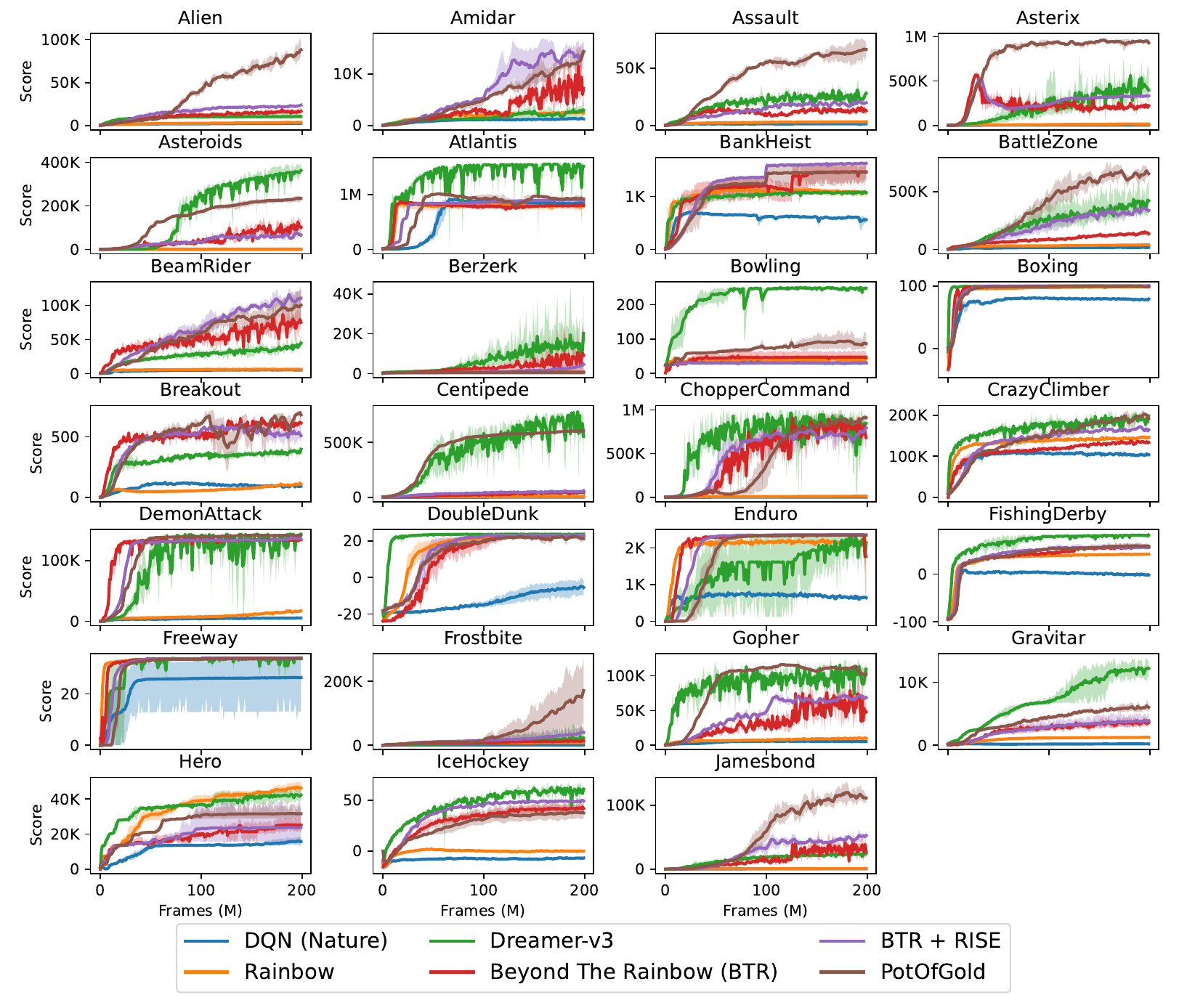}
    \caption{Individual performance graphs on the first half of the Atari-57 benchmark. The game \textit{Defender} is missing due to a lack of data on many environments.}
    \label{fig:indiv1}
\end{figure}

\begin{figure}[!htbp]
    \centering
    \includegraphics[width=1.0\linewidth]{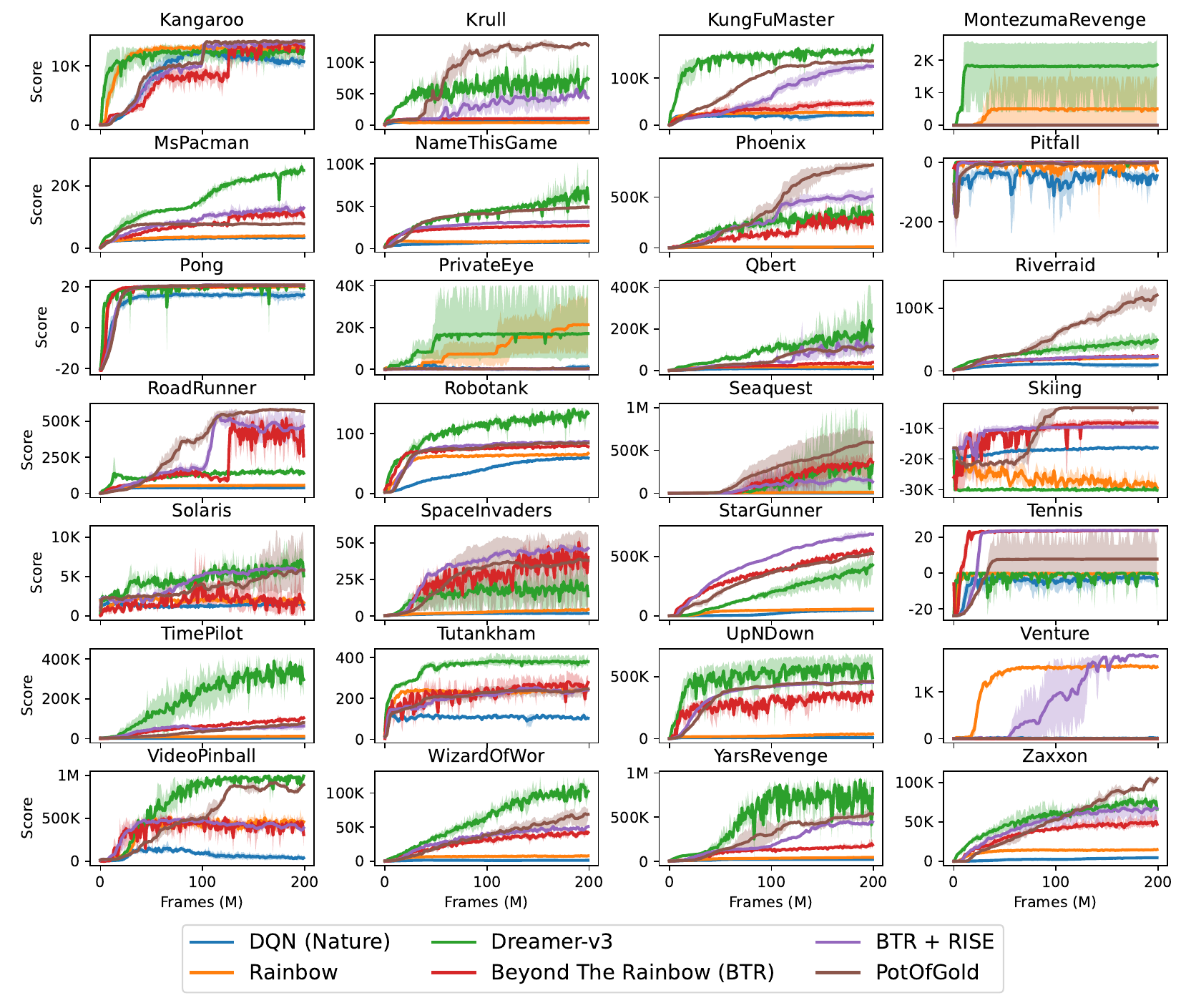}
    \caption{Individual performance graphs on the second half of the Atari-57 benchmark. The game \textit{Surround} is missing due to a lack of data on many environments.}
    \label{fig:indiv2}
\end{figure}

Figures \ref{fig:indiv1} and \ref{fig:indiv2} show performance from games on Atari benchmark. Some interesting results include: \textbf{Asterix:} both BTR and BTR-RISE initially start learning, but hit a score reset (reaching a score of over 999\_999 causes the score to return to 0). Since they use reward clipping, they simply continue playing. Conversely, PoG intentionally ends the game before hitting the reset, achieving a near optimal score. A similar effect occurs in \textit{BattleZone}. \textbf{Tennis:} In Tennis, to start the game, the player must press the fire key to serve the ball. However, in some of PoG's seeds, the agent simply learns to avoid serving the ball (achieving a score of 0), since if the agent loses the game, the score will be negative. Other algorithms suffer from this effect, including Dreamer-v3. \textbf{Skiing:} Skiing is a very unique game, in that a single negative reward is given on the final step of the environment. This means that to act optimally, the agent needs to care about the magnitude of rewards (i.e. not using reward clipping), and have a very large discount rate. PoG is able to achieve a near-optimal score through its use of reward rescaling and learning at different discount rates, including $\gamma=0.9997$.

\newpage
\FloatBarrier

\section{Hyperparameters}
\label{app:hyperparams}

\subsection{Environment Hyperparameters}

\begin{center}
\begin{table}[H]
\centering
\caption{Environment Details for Atari Experiments.}
\begin{tabular}{c c c c c c c c}
    \toprule
    Hyperparameter & Value\\
    \midrule
    Grey-Scaling & True \\
    Observation down-sampling & 84x84 \\
    Frames Stacked & 4 \\
    Terminal on loss of life & False \\
    Life Information & False \\
    Max frames per episode & 108K \\
    Sticky Actions & True \\
    Version & ALE Version 5 \\
    \bottomrule
\end{tabular}
\label{tab:env_details}
\end{table}
\end{center}

\begin{table*} 
    \subsection{Pot of Gold Meta-Controller Hyperparameters}
    \centering
    \caption{Table showing the hyperparameters used in PoG's Meta-Controller. No hyperparameter tuning was done other than that shown in the paper.}
    \label{tab:hyperparams_meta}
    \begin{tabular}{c c} 
    \toprule
    Hyperparameter & Value\\
    \midrule
    Min episodes to become best policy $n_{min}$ & 5 \\
    Min episodes for new seeds $n_{spawn}$ & 8 \\
    Sliding Window Size $N$ & 160 \\
    \midrule
    Exploit Prob $p_E$ & 0.5 \\
    Mutate Prob $p_m$ & 0.3 \\
    Random Prob $p_R$ & 0.2 \\
    \midrule
    Mutate Nudge Weight Prob & 0.25 \\
    Mutate Nudge Tau Prob & 0.15 \\
    Mutate Add Policy Prob & 0.2 \\
    Mutate Remove Policy Prob & 0.2 \\
    Mutate Swap Policy Prob & 0.2 \\
    \midrule
    Discrete Tau Set & [0.001, 0.01, 0.1, 0.3, 1.0, 3.0] \\
    \bottomrule
    \end{tabular}
\end{table*}

\FloatBarrier

\begin{table*} 
    \subsection{Pot of Gold Hyperparameters}
    \label{app:pog_hyperparams}
    \centering
    \caption{Table showing the hyperparameters used in the PoG algorithm.}
    \label{tab:hyperparams}
    \begin{tabular}{c c} 
    \toprule
    Hyperparameter & Value\\
    \midrule
    \midrule
    Learning Rate & 1e-4\\
    Discount Rates & [0.99, 0.997, 0.9997] \\
    N-Step & 3 \\
    \midrule
    IQN Taus & 8\\
    IQN Number Cos' & 64\\
    Huber Loss $\kappa$ & 1.0 \\
    Gradient Clipping Max Norm & 10 \\
    \midrule
    Parallel Environments & 64 \\
    Gradient Step Every & 64 Environment Steps (1 Vectorized Environment Step) \\
    Replace Target Network Frequency (C) & 500 Gradient Steps (32K Environment Steps) \\
    Batch Size & 256 \\
    \midrule
    Impala Width Scale & 2 \\
    Spectral Normalization & All Convolutional Residual Layers \\
    Layer Normalization & All Except Final Layer \\
    Adaptive Maxpooling Size & 6x6\\
    Linear Size (Per Dueling Layer) & 512\\
    Noisy Networks $\sigma$ & 0.5 \\
    Activation Function & ReLu \\
    \midrule
    $\epsilon$-greedy Start & 1.0 \\
    $\epsilon$-greedy Decay & 8M Frames (2M Steps) \\
    $\epsilon$-greedy End & 0.01 \\
    $\epsilon$-greedy disabled & 100M Frames (25M Steps) \\
    \midrule
    Replay Buffer Size & 1,048,576 Transitions ($2^{20}$)\\
    Minimum Replay Size for Sampling & 200K Transitions \\
    PER Alpha & 0.2\\
    \midrule
    Optimizer & AdamW \\
    AdamW Weight Decay & 0.01 linearly decayed to 0 \\
    Adam Epsilon Parameter & 1.95e-5 (equal to $\frac{0.005}{batch size}$) \\
    Adam $\beta1$ & 0.9 \\ 
    Adam $\beta2$ & 0.999 \\
    \midrule
    Munchausen Temperature $\tau$ & 0.03 \\
    Munchausen Scaling Term $\alpha$ & 0.9 \\
    Munchausen Clipping Value ($l_0$) & -1.0 \\
    \midrule
    RISE Encoder & Pretrained ResNet18 (Penultimate Layer) \\
    RISE Embedding Size & 512 \\
    RISE Context Length & 80 \\
    RISE LSTM Size & 256 \\
    \midrule
    Return Tracking Averaging & Second-Order Welfords (All Data) \\
    Return Division $\alpha$ & 0.5 \\
    Reward Return Clipping & $\pm50$\\
    TD-error Rescaling Averaging & Median (Last 1000 Batches) \\
    \midrule
    Evaluation Style & 300 Episodes at the end of Training \\
    \bottomrule
    \end{tabular}
\end{table*}

\newpage
\FloatBarrier

\section{Computing Returns}
\label{app:computing_returns}

\subsection{Return Computation Methods}

Below, we discuss different approaches that can be used to compute returns, used for rescaling Q-values.

\begin{itemize}
    \item \textbf{Using model predictions --} One approach is to normalize using the network's predicted value targets. This suffers from two major problems. First, it requires pre-existing targets for accurate statistics, and even with a warmup period, early bootstrapped predictions are highly inaccurate. Second, when intrinsic rewards (e.g., exploration bonuses) are predicted by the same network head as extrinsic values, this method cannot properly normalize them. While separate output heads could address this \citep{badia2020agent57}, this increases complexity and has been argued against \citep{kapturowski2022human}.
    
    \item \textbf{Computing returns at end of episode (EOE) (Algorithm \ref{algo:backward_returns}) --} The theoretically correct way to compute the returns is to wait until the episode terminates, then iterate backwards over rewards to compute returns. While accurate, it cannot be used in non-episodic environments or when episodes truncate rather than terminate.
    
    \item \textbf{Computing returns after discounting becomes irrelevant (IRR) (Algorithm \ref{alg:returns}) -- } This method obtains EOE's advantages without requiring episode termination by waiting until the discount rate diminishes rewards to the point of insignificance. In practice, we can set a threshold to disregard rewards $\epsilon$ (e.g. 1e-4). For example, with $\gamma=0.997$, $log_{0.997}(\epsilon) \approx 3066$, eliminating the need to wait for episode end or store all rewards.
    
    \item \textbf{Summation of rolling discounted rewards (ROLL) (Algorithm \ref{algo:wrong}) -- } This is a simple, common method to approximate returns used by many PPO implementations. However, \textbf{this does not accurately compute returns}, as demonstrated in Table \ref{tab:returns}. Nonetheless, it remains popular due to its simplicity and not needing to wait until the end of episodes to compute.
\end{itemize}

\subsection{Pseudocode for Return Computation Methods}
\label{app:code}

The algorithms below present pseudocode for the various methods of computing returns.

\begin{algorithm}
\caption{Backward Computation of Discounted Returns (EOE)}
\begin{algorithmic}[1]
\State Initialize $\texttt{returns}$ as array of length $n$
\State $\texttt{returns}[n-1] \gets \texttt{reward[-1]}$
\For{$t = n-2$ \textbf{down to} $0$}
    \State $\texttt{returns}[t] \gets \texttt{rewards}[t] + \gamma \cdot \texttt{returns}[t+1]$
    \State $\mathrm{UpdateStatistics}(\texttt{returns}[t])$
\EndFor
\end{algorithmic}
\label{algo:backward_returns}
\end{algorithm}

\begin{algorithm}
\caption{Pruned Discounted Returns (IRR)}
\label{alg:returns}
\begin{algorithmic}[1]
\Require discount rate $\gamma$, tolerance $\epsilon$
\State $K \gets \lceil \log(\epsilon) / \log(\gamma) \rceil$ \Comment{maximum buffer length}
\State Precompute $\Gamma = [\gamma^1, \gamma^2, \ldots, \gamma^K]$
\State Initialize buffer $\mathcal{B} \gets \emptyset$

\For{each timestep $t$ with reward $r_t$}
  \State \textbf{vectorized update:} 
  $\mathcal{B}[0{:}|\mathcal{B}|] \gets \mathcal{B}[0{:}|\mathcal{B}|] + \Gamma[\,|\mathcal{B}|{-}1{:}{-}1{:}-1\,] \cdot r_t$
  \State Append $r_t$ to $\mathcal{B}$
  \If{$|\mathcal{B}| > K$}
    \State $\mathrm{UpdateStatistics}(\mathcal{B}[0])$ \Comment{oldest return pruned}
    \State Remove $\mathcal{B}[0]$
  \EndIf
  \If{episode terminates at $t$}
    \State $\mathrm{UpdateStatistics}(\mathcal{B}[0{:}|\mathcal{B}|])$
    \State Reset $\mathcal{B} \gets \emptyset$
  \ElsIf{episode truncates at $t$}
    \State $\mathrm{HandleTruncation()}$ \Comment{See Appendix \ref{app:trun}}
  \EndIf
\EndFor
\end{algorithmic}
\end{algorithm}

\begin{algorithm}
\caption{Rolling Discounted Sum of Rewards (ROLL) (\textbf{Not} an Estimate of Returns)}
\begin{algorithmic}[1]
\State $G \gets 0.0$
\For{each reward $r$ in $\texttt{rewards}$}
    \State $G \gets r + \gamma \cdot G$
    \State $\mathrm{UpdateStatistics}(G)$
\EndFor
\end{algorithmic}
\label{algo:wrong}
\end{algorithm}

\FloatBarrier
\subsection{Example why ROLL doesn't compute returns}
\label{app:ex_roll}

Table \ref{tab:returns} demonstrates that using the rolling sum of discounted rewards will compute significantly different means and standard deviations to using actual returns, particularly in sparse reward scenarios.

\begin{table}[H]
    \centering
    \small
    \caption{Table showing the difference between discounted returns and rolling discounted sum of rewards, given a sequence of rewards $[0,0,0,0,10]$, followed by termination, with $\gamma=0.99$. $G_t$ refers to the return that the statistics will be updated using at timestep $t$. Rows also show the provided mean $\mu$ and standard deviation $\sigma$ of these values.}
    \begin{tabular}{@{}l*{4}{cc}@{}}
        \toprule
        \textbf{Algorithm} & $G_0$ & $G_1$ & $G_2$ & $G_3$ & $G_4$ & $\mu$ & $\sigma$ \\
        \midrule
        Discounted Returns & 9.61 & 9.70 & 9.80 & 9.90 & 10.00 & 9.80 & 0.14 \\
        \midrule
        Rolling Discounted Sum of Rewards & 0 & 0 & 0 & 0 & 10 & 2 & 4 \\
        \bottomrule
    \end{tabular}
    \label{tab:returns}
\end{table}

\subsection{Handling Truncations}
\label{app:trun}

Our reward rescaling method faces some issues when used with truncations. Given that to compute the return of any given state, we must observe rewards until the end of the episode (or until the discount rate diminishes them sufficiently under the irrelevancy scheme), this raises an issue, as truncations mean that the episode may never finish. In the case of low discount rates, this may not be problematic as the discount rate diminishes quickly. This may result in us only needing to discard some returns from just before the truncation, as these returns will not have sufficient data (although this will still cause bias, as it means we will ignore these returns). However, in the case that the discount rate is large or bias is induced by avoiding these returns, this causes an issue.

To solve this, we considered a few approaches:

\begin{itemize}
  \item \textbf{Discarding data soon before truncation -- } One solution is to simply discard any returns we cannot access a reasonable estimation for (i.e., those soon before the truncation occurs). While this works well in many cases, as the discount rate increases, the number of rewards before truncation we require grows too much (as old rewards are diminished more slowly). If the discount rate becomes very high (such as $\gamma=0.9997$), this can void entire episodes. This can cause poor estimation of statistics - especially if all episodes truncate due to time limits while the policy is still improving - therefore, we believe this solution is infeasible in high discount rate situations.

  \item \textbf{Treating truncations as terminations -- } one simple solution (which was done before the introduction of truncations) is just to compute returns, as if truncations were terminations. This has the obvious disadvantage of biasing the statistics since terminations and truncations can result in very different returns (especially true for higher discount rates). 
  
  \item \textbf{Using the network to estimate the future returns -- } since the network can predict the sum of discounted future returns, one option is to simply use its prediction following the truncation. However, given that this may include bonus terms (such as max-entropy or intrinsic rewards), this would make for an inaccurate estimate. Additionally, this adds complexity since it requires computing both returns and the sum of discounted returns.
  
  \item \textbf{Don't use truncations -- } The easiest solution is simply not to use truncated episodes. While in most environments this is possible, it can cause issues if the majority of episodes end in truncation as this will leave little or no data to compute returns. Furthermore, if truncated episodes have different magnitudes of returns, voiding them may bias the statistics.

  \item \textbf{Combining Returns with the rolling sum of rewards -- } One more complex method is to combine both discounted returns and the rolling sum of rewards. Effectively, the rolling sum of rewards computes returns, but looking backwards rather than forwards. One heuristic we can use to estimate Q-values after a truncation is to assume the same distribution as recently observed and project this into the future. We therefore approximate the missing tail after a truncation at time $t$ by the \emph{last} backward-looking rolling discounted sum, $R_t$, and weight it with the relevant discount rate for each return we wish to estimate,

    \begin{align}
    \widehat{G}_i
    &= \underbrace{\sum_{k=0}^{t-i}\gamma^{k}\,r_{i+k}}_{\text{observed to truncation at }t}
    \;+\;
    \gamma^{\,t-i+1}\,R_t,
    \qquad i \le t,\\[4pt]
    R_t &\equiv \sum_{m=0}^{t}\gamma^{m}\,r_{t-m}.
    \end{align}
    
    This is not an ideal solution as it makes a strong assumption, namely that the future distribution of rewards after truncation will be the same as the prior observed ones.
\end{itemize}

When using the irrelevancy method described in Appendix \ref{app:computing_returns}, we found that discarding data soon before truncations to be the best method. While this will bias statistics in cases where the discount rate is very high and almost all episodes truncate, this scenario is rare, and remains a better alternative than other available options.

\newpage
\FloatBarrier

\section{Impact of Different Methods to Compute Running Statistics}
\label{app:second_order}

\subsection{Theory Supporting Second-Order Welford's Method}
\label{app:second_order_theory}

When rescaling Q-values by a running estimate of the return variance $\hat{\sigma}_t^2$, 
the effective rescaled value is $\tilde{Q}_t = \frac{Q_t}{\hat{\sigma}_t^2}$. The relative change in the normalized value is given by
\begin{equation}
    \frac{\Delta \tilde{Q}_t}{\tilde{Q}_{t-1}}=\frac{Q_t-Q_{t-1}}{Q_t}\frac{\hat{\sigma}_{t-1}^2}{\hat{\sigma}_t^2}-\frac{\Delta\hat{\sigma_t}^2}{\hat{\sigma_t}^2}.
\end{equation}
Thus, even when the iterates approximately correspond to the true stationary Q-values, $\tilde{Q}_t$ is subject to non-stationary fluctuations driven by the size of the changes in $\hat{\sigma}_t^2$. Specifically, if the changes in $Q_t$ are small it approximately holds
\begin{equation}
    \frac{\Delta \tilde{Q}_t}{\tilde{Q}_t} \approx -\frac{\Delta \hat{\sigma}_t^2}{\hat{\sigma}_t^2}.
\end{equation}
Given the volatile nature of the return variance and its behavior over time in order to stabilize our method we therefore seek an estimator who is
not overly sensitive to atypical samples and more stable with regards to parameter shifts while still converging to the true value over longer timescales. For simplicity, we will assume stationary data for the motivation of the use of Welford's method in the following. We will see that higher order methods incur higher order outlier robustness, while adding logarithmic terms to the recovery rates, the convergence order and the bias, and the expected value of the step-to-step changes. In practice this means balancing the additional amount of slack with the gain in outlier robustness is essential.

\paragraph{First-order Welford's method.}
Welford's algorithm for computing the sample mean and sample variance over all observed data updates as
\begin{equation}
    \hat{\mu}_t = \hat{\mu}_{t-1} + \frac{1}{t}\left(x_t - \hat{\mu}_{t-1}\right)
\end{equation}
and 
\begin{equation}
    \big(\hat{\sigma}_t^2\big)^{(1)} = \big(\hat{\sigma}_{t-1}^2\big)^{(1)} + \frac{1}{t}\Big(\big(x_t-\hat{\mu}_{t-1}\big)\big(x_t-\hat{\mu}_t\big)-\big(\hat{\sigma}_{t-1}^2\big)^{(1)}\Big),
\end{equation}
where $x_t$ is the observed data at step $t$ with mean $\mu$ and variance $\sigma^2$. The recursions resolve to yield
\begin{equation}
    \hat{\mu}_t=\frac{1}{t}\sum_{i=1}^tx_i\quad\text{, and}\quad\big(\hat{\sigma}_t^2\big)^{(1)}=\frac{1}{t}\sum_{i=1}^t\big(x_i-\hat{\mu}_t\big)^2.
\end{equation}
The step-to-step change in the estimator of the variance is:
\begin{equation}
    \Delta\big(\hat{\sigma}_t^2\big)^{(1)}=\frac{1}{t}\Big(\big(x_t-\hat{\mu}_{t-1}\big)\big(x_t-\hat{\mu}_t\big)-\big(\hat{\sigma}_{t-1}^2\big)^{(1)}\Big)=\frac{1}{t}\Big(\frac{t-1}{t}\big(x_t-\hat{\mu}_{t-1}\big)^2-\big(\hat{\sigma}_{t-1}^2\big)^{(1)}\Big).
\end{equation}
\paragraph{General $k$-th order Welford's method} Given the first order iterates of Welford's method, the $k$-th order Welford's algorithm for computing the sample variance over all observed data updates as
\begin{equation}
    \big(\hat{\sigma}_t^2\big)^{(k)}=\big(\hat{\sigma}_{t-1}^2\big)^{(k)}+\frac{1}{t}\Big(\big(\hat{\sigma}_t^2\big)^{(k-1)}-\big(\hat{\sigma}_{t-1}^2\big)^{(k)}\Big)
\end{equation}
for $k\geq 2$. The recursion resolves to yield
\begin{equation}
\label{k-th order welford}
    \big(\hat{\sigma}_t^2\big)^{(k)}=\frac{1}{t}S_{1:t}^k\Big(\big(x_t-\hat{\mu}_t\big)^2\Big),
\end{equation}
where 
\begin{equation}
    S_{t_0:t}^k\big(f(t)\big) := \sum_{i_1=t_0}^t\frac{1}{i_1}\cdots \sum_{i_k=t_0}^{i_{k-1}}f(i_{k}),\quad S_{t_0:t}^0:=1\text{, and}\quad S_{t_0:t}^{-1}:=0.
\end{equation}
Note that for $k=1$ Equation (\ref{k-th order welford}) holds true by extension. The step-to-step change in the estimators is:
\begin{equation}
    \Delta\big(\hat{\sigma}_t^2\big)^{(k)}=\frac{1}{t}\Big(\big(\hat{\sigma}_t^2\big)^{(k-1)}-\big(\hat{\sigma}_{t-1}^2\big)^{(k)}\Big).
\end{equation}
\paragraph{Convergence, bias, and step-to-step updates}
For all $k\geq 1$, the estimators $\big(\sigma_t^2\big)^{(k)}$ converge to the true variance $\sigma^2$ in probability and almost surely. By the central limit theorem it holds
\begin{equation}
    \sum_{j=1}^t\big(x_t-\hat{\mu}_t\big)-t\sigma^2=\mathcal{O}_p\big(\sqrt{t} \big),
\end{equation}
yielding
\begin{equation}
    \big(\hat{\sigma}_t^2\big)^{(k)}-\sigma^2=\frac{1}{t}S_{1:t}^k\Big(\big(x_t-\hat{\mu}_t\big)^2\Big)=\mathcal{O}_p\bigg(\frac{1}{\sqrt{t}}\bigg)S_{1:t}^{k-1}\bigg(\frac{1}{t}\bigg)=\Theta_p\bigg(\frac{\log^{k-1}t}{\sqrt{t}}\bigg).
\end{equation}
The bias of the estimators is given by direct computation as
\begin{equation}
    \text{Bias}\Big(\big(\hat{\sigma}_t^2\big)^{(k)}\Big)=-\sigma^2\frac{S_{1:t}^{k-1}\big(\frac{1}{t}\big)}{t}=\mathcal{O}\bigg(\frac{\sigma^2}{t}\bigg)S_{1:t}^{k-1}\bigg(\frac{1}{t}\bigg)=\Theta\bigg(\frac{\sigma^2\log^{k-1}t}{t}\bigg),
\end{equation}
revealing the expectation of the step-to-step updates to be given by
\begin{equation}
    \mathbb{E}\Big\lbrack\Delta \big(\hat{\sigma}_t^2\big)^{(k)}\Big\rbrack=\sigma^2\Bigg(\frac{S_{1:t-1}^{k-1}\big(\frac{1}{t}\big)}{t(t-1)}-\frac{S_{1:t}^{k-2}\big(\frac{1}{t}\big)}{t^2}\Bigg)=\Theta\bigg(\frac{\sigma^2\log^{k-1}t}{t^2}\bigg).
\end{equation}
We can see that for any $k\geq2$ the convergence order, bias, and expectation of step-to-step updates suffer from additional logarithmic terms stemming from the harmonic sum type averaging. This is the reason for the additional slack introduced by higher order estimators and means that overall the convergence order worsens only slightly when applying higher order methods.
\paragraph{Outlier robustness}
Assume a single outlier $x_t$ at time $t$ of magnitude $M$, i.\,e.\, $\lvert x_t-\mu\rvert=M$. For all $k\geq1$ and two estimators receiving $x_t$ instead of $\mu$ at time $t$ direct computation yields
\begin{equation}
    \Big\lvert\big(\hat{\sigma}_t^2\big)^{(k)}(x_t) - \big(\hat{\sigma}_t^2\big)^{(k)}(x_t) \Big\rvert = \frac{t-1}{t^{k+1}}\big\lvert x_t-\mu\rvert\lvert x_t+\mu-2\hat{\mu}_{t-1}\big\rvert \leq \mathcal{O}\bigg(\frac{M^2}{t^k}\bigg)+\mathcal{O}_p\bigg(\frac{M}{t^{k+\frac{1}{2}}}\bigg).
\end{equation}
If additionally $\hat{\mu}_{t-1}=\mu$, we thus have
\begin{equation}
    \Big\lvert\big(\hat{\sigma}_t^2\big)^{(k)}(x_t) - \big(\hat{\sigma}_t^2\big)^{(k)}(x_t) \Big\rvert = \frac{M^2(t-1)}{t^{k+1}}=\mathcal{O}\bigg(\frac{M^2}{t^k}\bigg).
\end{equation}
This increase in order of outlier robustness given the volatile nature of the return is the main motivation for using higher order estimators to stabilize learning.
\paragraph{Recovery rates}
If the true $\sigma^2$ undergoes a step change of size $\delta$ at time $t_0$, i.\,e.\, $\sigma_{\text{new}}^2=\sigma_{\text{old}}^2+\delta$ the recovery rate for all $k\geq1$ can be computed inductively as:
\begin{align}
    \big(\hat{\sigma}_t^2\big)^{(k)}-\sigma^2_{\text{new}} &=-\delta\frac{t_0}{t}\sum_{j=0}^{k-1} S_{t_0+1:t}^{j}(1)+\frac{t_0}{t}\sum_{j=1}^{k} S_{t_0+1:t}^{k-j}\Big(\big(\hat{\sigma}_t^2\big)^{(j)}-\sigma_{\text{old}}^2\Big)+\\
    & + \frac{1}{t}S_{t_0+1:t}^{k}\bigg(\frac{t-1}{t} \big(x_t- \hat{\mu}_{t-1}\big)-\sigma^2_{\text{new}}\bigg) \\
    &=-\delta\frac{t_0}{t} \sum_{j=0}^{k-1} S_{t_0+1:t}^{j}(1)+o_p\bigg(\frac{t_0}{t}\bigg)\sum_{j=0}^{k-1} S_{t_0+1:t}^{j}(1)+ \mathcal{O}_p\bigg(\frac{1}{\sqrt{t}}\bigg)S_{t_0+1:t}^{k-1}(1) \\
    &= \Bigg(-\delta\frac{t_0}{t}+o_p\bigg(\frac{t_0}{t}\bigg)\Bigg)\sum_{j=0}^{k-1} \Theta\Bigg(\log^j\bigg(\frac{t}{t_0}\bigg)\Bigg) + \Theta_p\Bigg(\frac{\log^{k-1}\big(\frac{t}{t_0}\big)}{\sqrt{t}}\Bigg).
\end{align}
This additional logarithmic slack can stabilize the method when the real variance changes too abruptly, but introduces additional slack. Together with the slightly worse convergence order, bias, and expectation of step-to-step updates this means that we need to carefully trade off stability and slack when utilizing higher order estimators.

\subsection{Empirical Data}

\begin{figure}[H]
    \includegraphics[width=\linewidth]{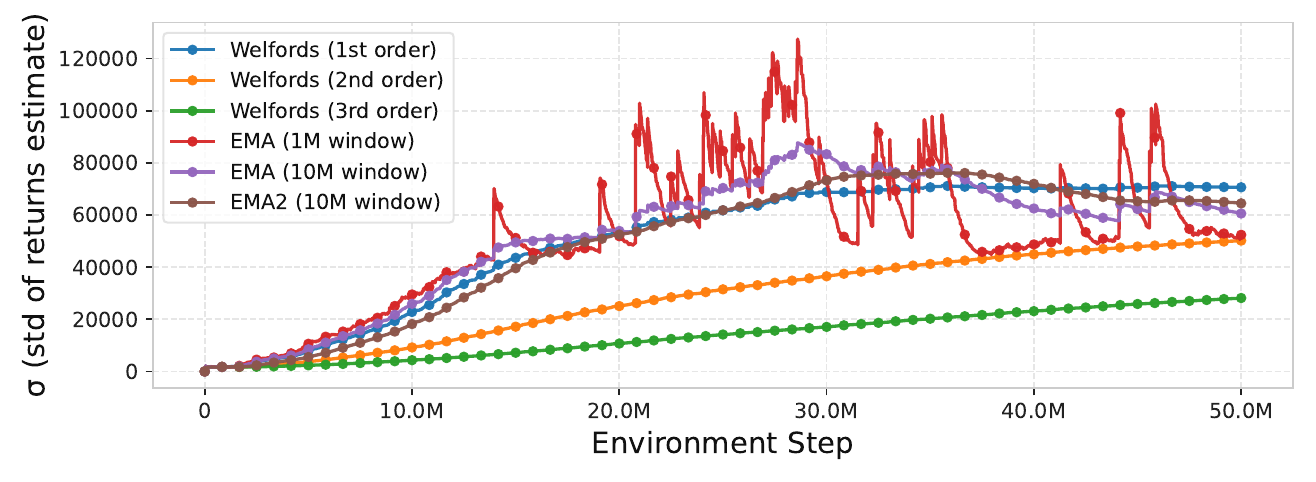}
    \caption{Graph tracking the standard deviation of returns during training using different averaging methods on BattleZone with discount rate $\gamma=0.9997$. Data was collected using our final recommended method, which itself uses second-order Welford's. We find that data is highly volatile, and high-order methods provide slower-moving yet more stable estimates with less jittering behavior. EMA2 refers to second-order EMA.}
    \label{fig:averaging_track_bat}
\end{figure}

\begin{figure}[H]
    \includegraphics[width=\linewidth]{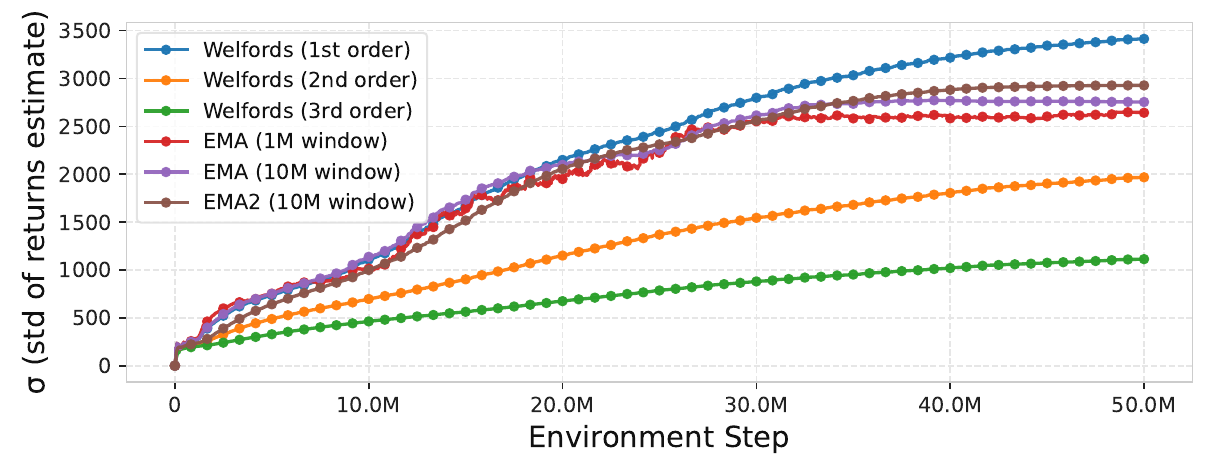}
    \caption{Graph tracking the standard deviation of returns during training using different averaging methods on Phoenix with discount rate $\gamma=0.997$. Data was collected using our final recommended method, which itself uses second-order Welford's. We find that lower discount rates have far more stable average returns. EMA2 refers to second-order EMA.}
    \label{fig:averaging_track_pho}
\end{figure}

\begin{figure}[H]
    \includegraphics[width=\linewidth]{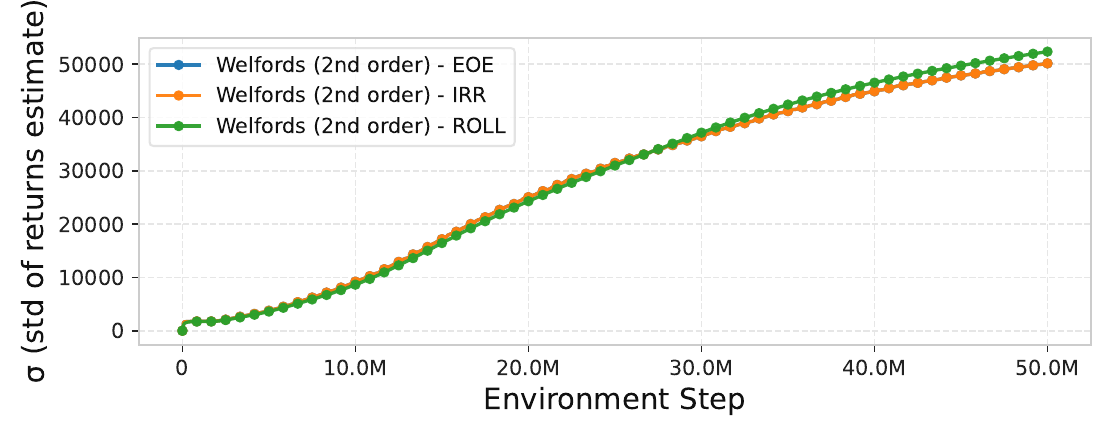}
    \caption{Graph tracking the standard deviation of returns during training using different return computation methods on BattleZone with discount rate $\gamma=0.9997$. Data was collected using our final recommended method, which itself uses second-order Welford's. We find that irrelevancy or waiting until episodes end acts almost identically. Using the discounted rolling sum of reward produces marginally different results.}
    \label{fig:ret_method_bat}
\end{figure}

\begin{figure}[H]
    \includegraphics[width=\linewidth]{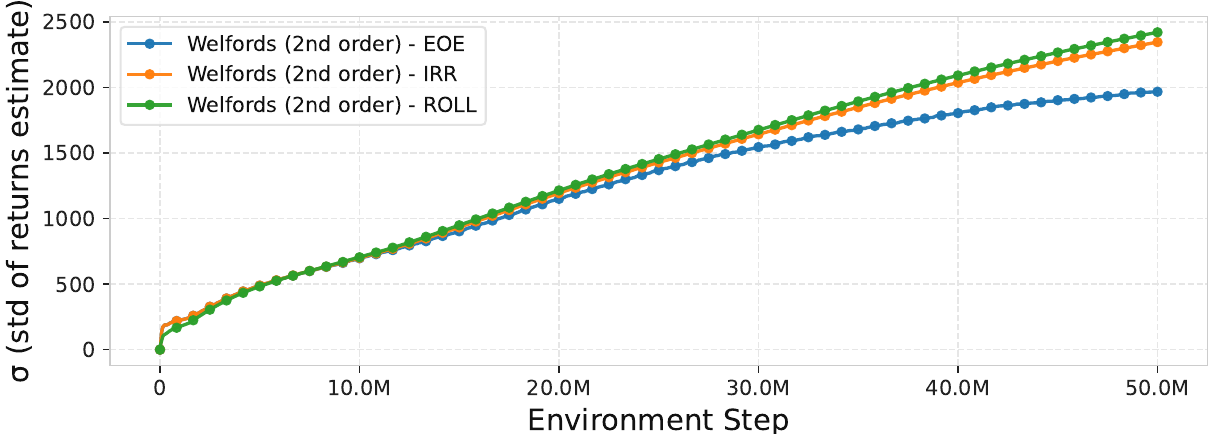}
    \caption{Graph tracking the standard deviation of returns during training using different return computation methods on Phoenix with discount rate $\gamma=0.997$. Data was collected using our final recommended method, which itself uses second-order Welford's. We find that using the end-of-episode (EOE) method differs substantially due to the environment's large amount of episodes ending in truncation rather than termination, which EOE ignores. Similarly to BattleZone, using the discounted rolling sum of reward produces marginally different results to IRR.}
    \label{fig:ret_method_pho}
\end{figure}

To further explore the impact of different averaging methods for Q-value return tracking, Figures \ref{fig:averaging_track_bat} and \ref{fig:averaging_track_pho} demonstrate the impact of the standard deviation of returns on the same data. Furthermore, Figures \ref{fig:ret_method_bat} and \ref{fig:ret_method_pho} demonstrate the impact of different return computation methods.

\newpage
\FloatBarrier

\begin{figure}[!htbp]
\section{Pot of Gold Detailed Architecture}
\label{app:pog_arch}
    \centering
    \includegraphics[width=\linewidth]{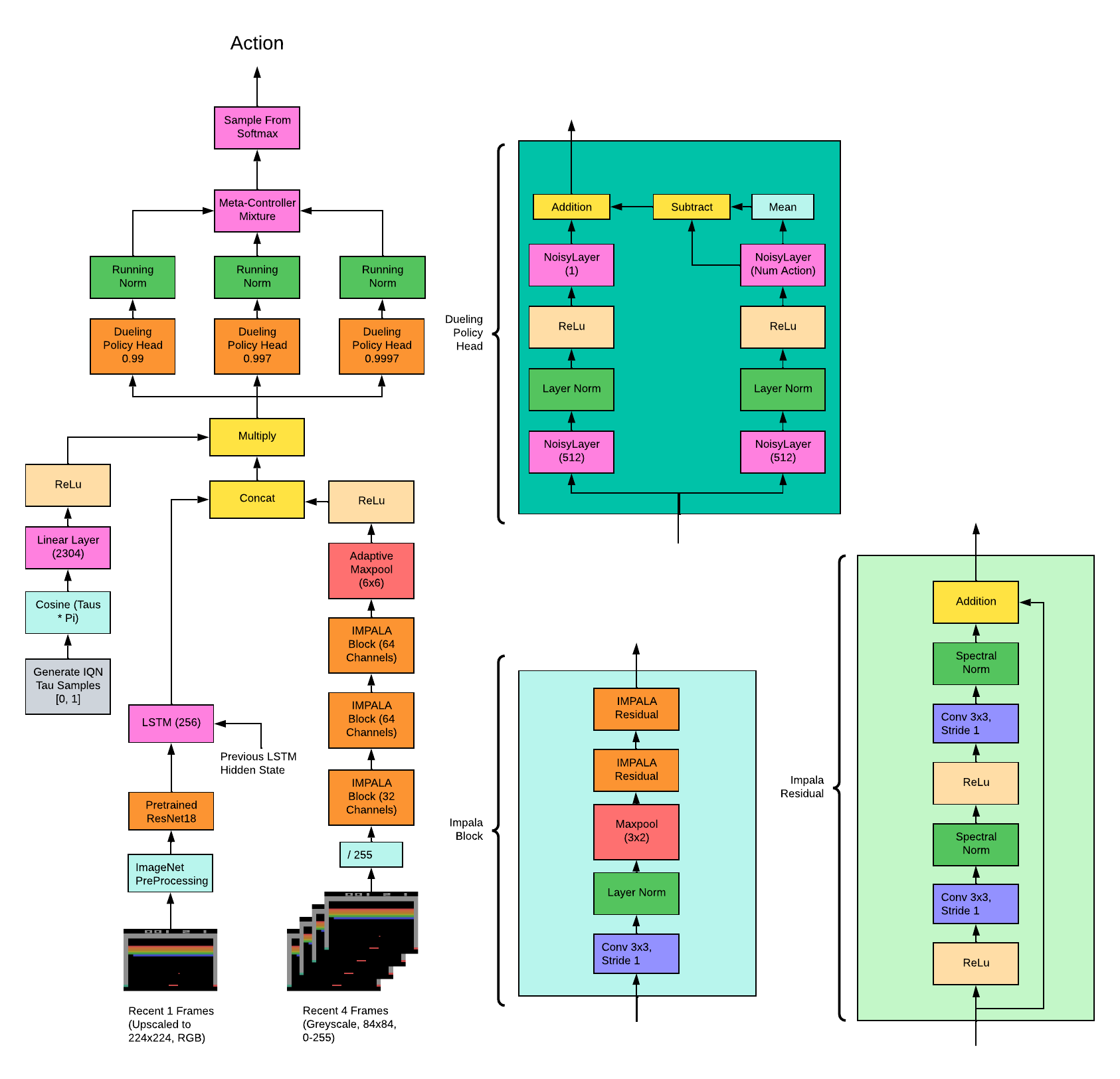}
    \caption{Architecture diagram of the Pot of Gold algorithm.}
    \label{fig:arch}
\end{figure}

\newpage
\FloatBarrier

\section{The Combined Pot of Gold Algorithm}
\label{app:total_pog}

As PoG is built on a sequence of improvements using the original DQN algorithm \citep{mnih2015human} as a base, below we list all of the improvements and their respective papers used in the final Pot of Gold algorithm:

\begin{itemize}
    \item \textbf{Rainbow} \citep{hessel2018rainbow}:
    \item Prioritized Experience Replay \citep{schaul2015prioritized}
    \item Noisy Networks \citep{fortunato2019noisynetworksexploration}
    \item Dueling Networks \citep{wang2016dueling}
    \item N-Step \citep{sutton1988learning}
    \newline
    
    \item \textbf{Beyond The Rainbow} \citep{clarkbeyond}:
    \item Parallel Environments \citep{schmidt2021fast}
    \item Implicit Quantile Networks \citep{dabney2018implicit}
    \item Munchausen RL \citep{vieillard2020munchausen}
    \item Spectral Norm \citep{miyato2018spectral}
    \item IMPALA + Maxpool \citep{espeholt2018impala}
    \item Layer Normalization (Incl. Appendix) \citep{ba2016layer}
    \newline

    \item \textbf{Recurrent Integration via Simplified Encodings} \citep{clark2025recurrent}
    \newline

    \item \textbf{Pot of Gold:}
    \item Learning a Family of Policies \citep{badia2020never}
    \item Meta-Controller Optimization \citep{badia2020agent57}
    \item Policy Mixtures \citep{fan2022generalized, fan2023learnable}
    \item Q-Value Rescaling \citep{stable-baselines3}
    \item TD-error Rescaling \citep{kapturowski2022human, schaul2021return}
    \item Shared Torso with Per-Policy Linear Layers \citep{kapturowski2022human}
    \item Mutation-Based Meta-Controller (PoG)
    \item Second-Order Welford's Method (PoG)
    \item Running Mixture Normalization (PoG)
    
\end{itemize}

\newpage
\FloatBarrier

\section{The Atari Benchmark Leaderboard}
\label{app:more_algos}

\begin{figure}[!htbp]
    \centering
    \includegraphics[width=\linewidth]{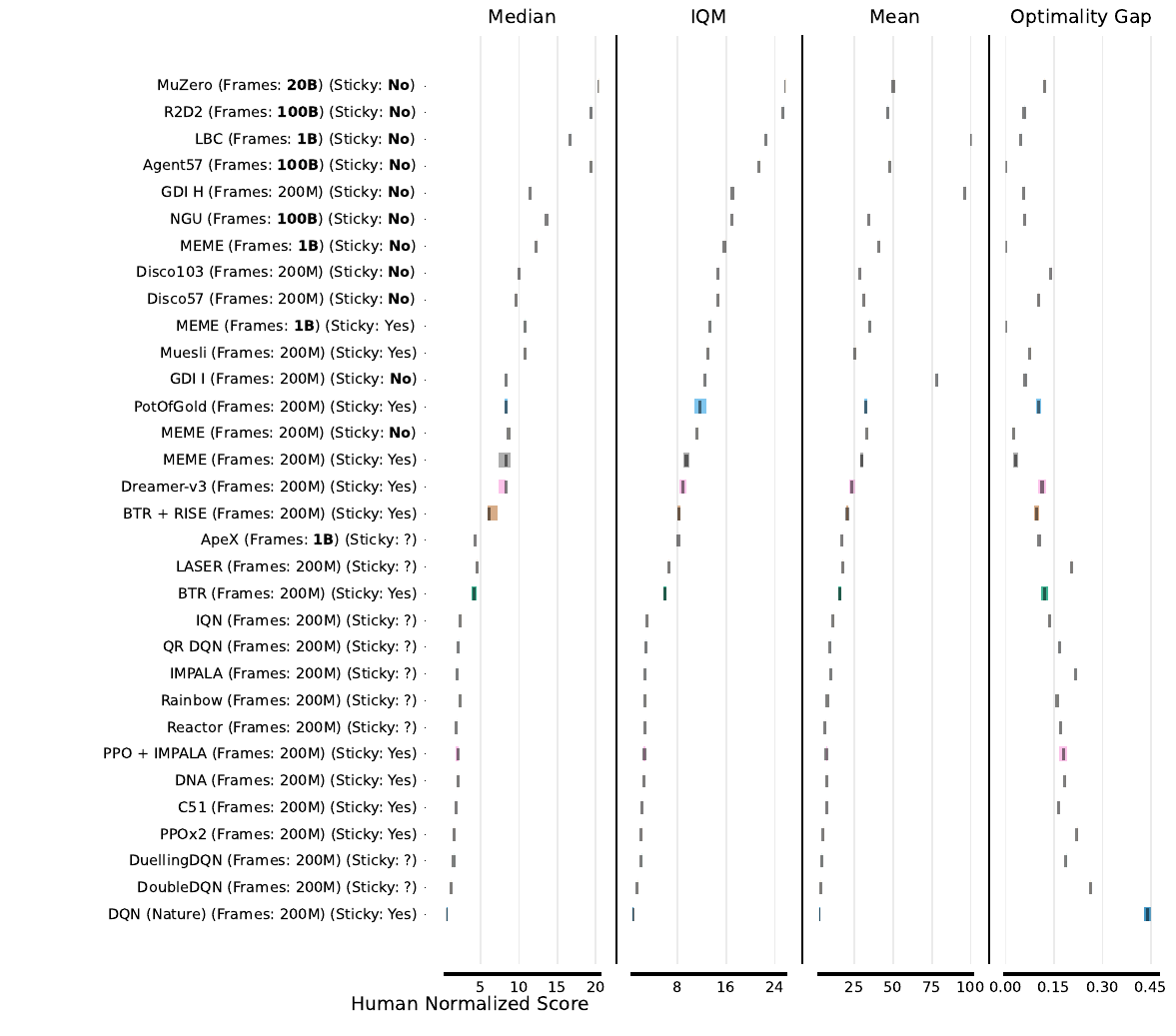}
    \caption{Median, IQM, Mean, and Optimality of many algorithms on the Atari-57 benchmark. We only included algorithms evaluated on all 57 games (hence the exclusion of some popular algorithms such as the original PPO and Go-Explore). We further included algorithms that use no life information (as recommended by \citet{machado2018revisiting}) as well as those using terminal-on-life-loss; although terminal-on-life-loss alters episode structure, it generally \textit{lowers} performance and is therefore a fair handicap to include. We excluded algorithms that use life information (such as PQN), as this massively and unfairly inflates perceived performance. ``Sticky'' refers to sticky actions, where the environment has a 25\% chance to repeat an action against the agent's preference (``?'' indicates we could not determine whether the setting was used). Almost all algorithms here also use 30 no-op starts, with some exceptions such as Muesli. As shown by algorithms such as MEME, disabling sticky actions yields a meaningful performance advantage from the more deterministic environment. Algorithms are ranked by IQM. If the number of frames differs from 200M, it is highlighted in bold to mark this advantage. Missing 95\% confidence interval bars indicate that we could not find results over multiple seeds, not that the algorithm is more reliable.}
    \label{fig:leaderboard}
\end{figure}

To provide a comprehensive overview of prior state-of-the-art, Figure \ref{fig:leaderboard} shows the performance of different algorithms following \citet{agarwal2021deep}. Below is a full list of citations for the core algorithms provided in this Figure:
\begin{itemize}
    \item MuZero \citet{schrittwieser2020mastering}
    \item R2D2 \citet{kapturowski2018recurrent}
    \item LBC \citet{fan2023learnable}
    \item Agent57 \citet{badia2020agent57}
    \item GDI \citet{fan2022generalized}
    \item NGU \citet{badia2020never}
    \item MEME \citet{kapturowski2022human}
    \item Disco \citet{oh2025discovering}
    \item Muesli \citet{hessel2021muesli}
    \item Dreamer-v3 \citet{hafner2025mastering}
    \item BTR + RISE \citet{clark2025recurrent}
    \item Ape-X \citet{horgan1803distributed}
    \item LASER \citet{schmitt2020off}
    \item BTR \citet{clarkbeyond}
    \item IQN \citet{dabney2018implicit}
    \item QR-DQN \citet{dabney2018distributional}
    \item IMPALA \citet{espeholt2018impala}
    \item Rainbow \citet{hessel2018rainbow}
    \item Reactor \citet{gruslys2017reactor}
    \item PPO \citet{schulman2017proximal}
    \item DNA \citet{aitchison2022dna}
    \item C51 \citet{bellemare2017distributional}
    \item Dueling DQN \citet{wang2016dueling}
    \item Double DQN \citet{van2016deep}
    \item DQN \citet{mnih2015human}
\end{itemize}

\textbf{Claims of SOTA.} In this paper, we claim that PoG achieves SOTA performance under the standard evaluation protocol established by \citet{machado2018revisiting}: 200M frames, sticky actions, 30 random no-op starts, and no use of life information. We are aware that several algorithms report higher IQMs under non-standard conditions. These fall into three categories: (i) algorithms trained with larger frame budgets, (ii) GDI-H and GDI-I \citep{fan2022generalized}, which omit sticky actions, and (iii) Muesli \citep{hessel2021muesli}, which omits no-op starts.

First, larger frame budgets unsurprisingly provide a significant advantage and account for several of the higher reported IQMs. Second, omitting sticky actions (as in GDI-H and GDI-I) makes the Atari environment substantially more deterministic, which inflates performance. Third, omitting no-op starts (as in Muesli) similarly reduces environmental stochasticity. We acknowledge that, had these algorithms been evaluated under the standard protocol, they may still have outperformed PoG, but this cannot be verified, as none of them released code.

\newpage
\FloatBarrier

\section{Compute Accessibility Breakdown}
\label{app:compute_breakdown}

While we claim that PoG is substantially more accessible than prior state-of-the-art methods, directly comparing compute requirements across algorithms is difficult: each method was developed on different hardware and reports compute differently. To support our accessibility claim concretely, Table~\ref{tab:compute_breakdown} summarizes the design choices that contribute most to each algorithm's compute footprint, contrasting PoG with MEME \citep{kapturowski2022human}, Dreamer-v3 \citep{hafner2025mastering}, Muesli \citep{hessel2021muesli}, and DiscoRL \citep{oh2025discovering}.

\begin{table}[ht]
\centering
\caption{Compute-relevant design choices across PoG and four comparable algorithms. Values are taken from the original papers; ``--'' denotes information not reported in a directly comparable form. DiscoRL's reported compute corresponds to the final algorithm, not the compute used to discover the algorithm.}
\label{tab:compute_breakdown}
\small
\setlength{\tabcolsep}{4pt}
\begin{tabular}{l c c c c c}
    \toprule
    Category & PoG & MEME & Dreamer-v3 & Muesli & DiscoRL \\
    \midrule
    GPU & RTX5090 & 5xTPUv4 & A100 & -- & 16xTPUv3 \\
    Walltime (h) & 11 & -- & 185 & -- & -- \\
    Recurrent? & Yes (RISE) & Yes (LSTM) & Yes (RSSM) & Yes (LSTM) & Yes (LSTM) \\
    Observation & 84$\times$84 gray & 210$\times$160 gray & 64$\times$64 RGB & 96$\times$96 RGB& -- \\
    ResNet Size & [32,64,64] & [64,128,128,64] & N\slash A & [64,128,128,64] & [256,384,384,256]\\
    World model & No & No & Yes & Yes (auxiliary) & No \\
    Replay buffer & $\approx$1M frames & $\approx$ 16M frames & 5M frames & 6M Frames & 1.76M frames \\
    Code released? & Yes & No & Yes & No & Partial \\
    \bottomrule
\end{tabular}
\end{table}

\textbf{Summary.} PoG's compute efficiency does not stem from any single design choice but from the cumulative effect of several: $84 \times 84$ grayscale observations, lightweight recurrence via RISE, a relatively small replay buffer, and the absence of an auxiliary world model or model-based rollouts. Each of these is a deliberate inheritance from BTR-RISE rather than a novel contribution of this paper, but together they enable our novel multi-policy and rescaling components to be deployed at a compute scale accessible to single-GPU desktop research. We view this as evidence that algorithmic progress in multi-policy RL does not require distributed infrastructure, and we hope it lowers the barrier for further research in this direction.

\section{Justification for Choice of Ablation Environments}
\label{app:env_choice}

Throughout our ablations, we chose to use 5 environments, including: BattleZone, NameThisGame, Phoenix, Zaxxon, and Gravitar, which differ from the Atari-5 benchmark proposed in \citet{aitchison2023atari}, which aims to provide environments representative of the entire suite. While we originally planned to use the recommended Atari-5 benchmark we found some significant issues. We found that [BattleZone, NameThisGame, Phoenix] (the Atari-3 set) all provided interesting experiments with very high skill ceilings. The other two environments in the set (DoubleDunk and Qbert) however, had problems. In DoubleDunk, even our base algorithm BTR-RISE achieved performance very close to the game's max possible performance (23/24, similar to MEME and others), leaving little room for improvement. Secondly, Qbert contains an exploit where the agent can achieve a large score. While this in itself is not a problem, we found that confidence intervals on Qbert were extremely large, requiring over 10 seeds to provide an accurate score. To save compute, we opted for environments that could be reliably evaluated more easily. 

To replace DoubleDunk and Qbert, we opted to use Zaxxon and Gravitar. In the Atari-5 paper, Zaxxon was found to be the best sole predictor of Atari median performance, making it a natural choice to represent the entire suite. Lastly, we chose Gravitar as an example of a hard exploration task. We chose Gravitar over other environments as it was the best predictor of performance over the entire suite out of the hard exploration tasks.

\newpage
\FloatBarrier

\section{Base Agent: BTR-RISE}
\label{app:rise_edits}

We use BTR-RISE as our base agent, with minor modifications.

\begin{itemize}
    \item \textbf{Context Length: } We use a context length of 80 rather than BTR-RISE's 160. Their ablations showed little difference in performance between them, but substantial walltime improvements.
    \item \textbf{PyTorch AMP + Torch Compile:} We included two key throughput optimizations in the BTR-RISE, namely Automatic Mixed Precision (using 16-bit floats instead of 32-bit floats in many places) and compiled torch code, which compiles key parts of models.
    \item \textbf{Layer Norm + Weight Decay: } In the appendix of the BTR paper, they found layer norm to improve performance, so we used this adaptation. We also used AdamW (Adam optimizer with weight decay), following findings from \citep{lyle2024normalization}. We linearly decay the weight decay from 0.01 to 0 throughout training. We found that this provided a very minor improvement.
    \item \textbf{RISE Variants:} RISE uses two streams, one for the IMPALA CNN and one for the LSTM. While originally these were combined using an extra linear layer and multiplication, in an ablation, they showed that simply concatenating the two streams performed similarly with less complexity and lower walltime.
\end{itemize}

\section{PPO Experiment Details}
\label{app:ppo}

All PPO variants are built on the CleanRL implementation \cite{huang2022cleanrl} of
PPO \cite{schulman2017proximal}, using the standard Atari preprocessing
pipeline: greyscaling, $84\times84$ downsampling, 4-frame stacking,
frame-skip of 4 (MaxAndSkip), sticky actions
(\texttt{repeat\_action\_probability}$=0.25$), and EpisodicLifeEnv
during training. Evaluation uses full-game episodes without
EpisodicLifeEnv, with 300 deterministic (greedy) episodes per run to
match PoG's evaluation protocol.

\paragraph{Baseline PPO.}
The baseline follows the standard CleanRL Atari configuration. Rewards
are clipped to $[-1,1]$, matching the original PPO paper. The network
architecture is a three-layer convolutional encoder (identical to
Nature DQN~\cite{mnih2015human}) followed by a 512-unit linear layer,
with separate actor and critic linear heads.

\paragraph{PPO + Rescaling} Reward clipping is replaced with PoG's second-order Welford reward
rescaling (Equation \ref{k-th order welford}), using the
irrelevancy-truncated return computation method (IRR, Appendix \ref{alg:returns}). The scaling coefficient $\alpha=0.5$ and post-rescaling clip range
$V_{\text{clip}}=10.0$ match the values used in PoG. The single policy
uses $\gamma=0.99$.

\paragraph{PPO + Multi-Policy + Rescaling.} 
The shared CNN encoder is extended with $K=3$ independent actor and
critic linear heads, one per discount rate $\gamma \in
\{0.99,\,0.997,\,0.9997\}$, mirroring PoG's per-policy head design. Each policy has its own \texttt{QValueTracker} for reward rescaling. A simplified meta-controller selects a single acting policy at the start of each episode: with probability $0.5$ it exploits the policy with the highest mean return in a sliding window of 160
episodes (a policy must have accumulated at least 8 episodes before becoming eligible), and with probability $0.5$ it selects uniformly at random. Unlike PoG's meta-controller, this variant does not use policy mixtures or the mutation operator. All three heads train on all collected data regardless of which policy acted, matching PoG's default data-sharing setting.

\begin{table}[h]
\centering
\caption{Hyperparameters for PPO experiments. Values shared across all
three variants (Baseline, +Rescaling, +Multi-Policy+Rescaling) are
listed once; variant-specific parameters are marked accordingly.}
\label{tab:ppo_hparams}
\begin{tabular}{lc}
\toprule
\textbf{Hyperparameter} & \textbf{Value} \\
\midrule
\multicolumn{2}{l}{\textit{Shared across all variants}} \\
Learning rate & $7 \times 10^{-4}$ (linearly annealed to 0) \\
Parallel environments & 64 \\
Steps per rollout & 128 \\
Minibatches & 4 \\
Update epochs & 4 \\
PPO clip coefficient & 0.1 \\
Entropy coefficient & 0.01 \\
Value function coefficient & 0.5 \\
GAE $\lambda$ & 0.95 \\
Gradient clip norm & 0.5 \\
Evaluation episodes & 300 \\
\midrule
\multicolumn{2}{l}{\textit{Baseline PPO only}} \\
Reward clipping range & $[-1, 1]$ \\
Discount rate $\gamma$ & 0.99 \\
\midrule
\multicolumn{2}{l}{\textit{+Rescaling and +Multi-Policy+Rescaling}} \\
Return scaling $\alpha$ & 0.5 \\
Post-rescaling clip $V_{\text{clip}}$ & 10.0 \\
Return computation method & IRR (Appendix~D) \\
Statistics tracker & Second-order Welfords (Appendix~H) \\
\midrule
\multicolumn{2}{l}{\textit{+Multi-Policy+Rescaling only}} \\
Discount rates & $[0.99,\; 0.997,\; 0.9997]$ \\
Number of policy heads $K$ & 3 \\
Meta-controller window size & 160 episodes \\
Meta-controller min.\ episodes & 8 \\
Exploit probability & 0.5 \\
Random probability & 0.5 \\
Data sharing & All heads train on all data \\
\bottomrule
\end{tabular}
\label{table: ppo_hyperparams}
\end{table}

Table \ref{table: ppo_hyperparams} contains the hyperparameters used to run experiments.

\subsection{PPO + Multi-Policy + Rescaling results in Atari-57}
Table \ref{tab:ppo} demonstrates that PoG's contributions transfer to PPO on Atari-3. To assess whether these gains hold across a broader range of environments, we evaluate PPO + Multi-Policy + Rescaling on the full Atari-57 benchmark. Following the original PPO paper, we train for 40M frames rather than the 200M used for PoG, under the same sticky-actions protocol (30 no-op starts, no life information). We note two deliberate hyperparameter departures from the original PPO paper: we increase the number of parallel environments from 8 to 64 relative to the original PPO paper, and scale the learning rate proportionally following the linear scaling rule \citep{khatri2025art}.

Rather than computing a single set of advantages over the rollout, we compute independent GAE estimates for each policy head using its own discount rate and rescaled rewards. Concretely, after each rollout of length $T$, we produce $K$ separate advantage sequences $\{\hat{A}^k_t \}^T_{t=1}$ where each $\hat{A}^k_t$ is computed via the standard GAE recurrence using $\gamma_k\lambda$ and the value estimates from critic head $k$. The rewards fed into each GAE computation are rescaled using the return statistics accumulated by policy $k$'s tracker, so each head operates on a consistently normalized learning target calibrated to its own effective horizon. This means the three heads are solving three distinct, self-consistent prediction problems over the shared rollout data, rather than competing over a single reward signal whose scale is appropriate for only one of them.

Each policy head maintains an independent Q-Value tracker that accumulates return statistics using second-order Welford's method, as described in Section \ref{subsec:balance}. At each environment step, only the tracker belonging to the currently active policy for that environment is updated. A policy that is infrequently selected by the meta-controller will therefore accumulate return statistics slowly, producing a less well-calibrated rescaling divisor $\sigma_k$ early in training. In practice this is self-correcting: the meta-controller's random selection mode (probability 0.5) ensures all policies receive sufficient data collection time to build reliable statistics, and the minimum episode threshold $n_{min}$ prevents a policy from being exploited before its tracker has stabilized.

The meta-controller operates at episode boundaries on a per-environment basis. When an episode terminates or truncates in environment $i$, the completed episode's return is recorded and a new policy is selected for that environment's next episode. Policy switching is not synchronized across environments or aligned to rollout boundaries; at any given step within a rollout, different environments may be executing different policy heads. The active policy assignment is stored for every (step, environment) pair throughout the rollout, enabling correct attribution of transitions to heads during both the tracker update and the per-policy GAE computation. This fine-grained switching increases the diversity of policies contributing to each rollout relative to a scheme that switches only between rollouts, providing more balanced data collection across heads within a fixed wall-time budget. 

Transitions collected by a policy are shared across all heads; all $K$ heads are updated jointly within a single forward-backward pass per minibatch. The shared CNN encoder is run once per minibatch, and the resulting hidden representations are passed through all $K$ actor and critic heads simultaneously. The per-head policy gradient, value, and entropy losses are summed into a single scalar before the backwards pass. Gradients from all heads flow through the shared encoder in one pass. This has two important consequences. First, it is computationally efficient: the CNN is evaluated only once per minibatch regardless of $K$. Second, and more substantively, it means the shared encoder receives $K$ concurrent gradient signals per update rather than $K$ sequential ones, acting as an implicit feature-distillation mechanism that regularizes the shared representation toward features useful across all discount horizons simultaneously.

\begin{table} 
\centering
{\fontsize{9.5}{9.5}\selectfont
\captionof{table}{Scores on the Atari benchmark (40M) comparing Random, Human, PPO, and PPO with Second Order Welford's Reward Rescaling and Multi-Policy Learning.}
    \label{pporesults}
    \begin{adjustbox}{max width=\textwidth,center}
    \begin{tabular}{c c c c c}
    \toprule
Game & Random & Human & PPO & PPO + RR + MP (mean) \\
\midrule
Alien & 228 & 7,128 & 1,487 & \textbf{2,504} \\
Amidar & 6 & 1,720 & 637 & \textbf{688} \\
Assault & 222 & 742 & 6,262 & \textbf{8,223} \\
Asterix & 210 & 8,503 & 3,629 & \textbf{4,609} \\
Asteroids & 719 & 47,389 & 1,416 & \textbf{2,472} \\
Atlantis & 12,850 & 29,028 & 908,862 & \textbf{1,003,860} \\
BankHeist & 14 & 753 & \textbf{1,048} & 1,005 \\
BattleZone & 2,360 & 37,188 & 30,640 & \textbf{37,446} \\
BeamRider & 364 & 16,926 & 3,976 & \textbf{7,155} \\
Berzerk & 124 & 2,630 & 845 & \textbf{1,101} \\
Bowling & 23 & 161 & \textbf{50} & 41 \\
Boxing & 0 & 12 & \textbf{95} & 93 \\
Breakout & 2 & 30 & \textbf{187} & 78 \\
Centipede & 2,091 & 12,017 & 3,893 & \textbf{33,054} \\
ChopperCommand & 811 & 7,388 & 3,196 & \textbf{4,834} \\
CrazyClimber & 10,780 & 35,829 & \textbf{119,706} & 114,199 \\
Defender & 2,874 & 18,689 & \textbf{47,427} & 38,247 \\
DemonAttack & 152 & 1,971 & 54,802 & \textbf{67,155} \\
DoubleDunk & -19 & -16 & \textbf{-1} & -1 \\
Enduro & 0 & 860 & \textbf{811} & 659 \\
FishingDerby & -92 & -39 & 9 & \textbf{27} \\
Freeway & 0 & 30 & \textbf{29} & 21 \\
Frostbite & 65 & 4,335 & 436 & \textbf{554} \\
Gopher & 258 & 2,412 & 1,080 & \textbf{1,224} \\
Gravitar & 173 & 3,351 & 873 & \textbf{920} \\
Hero & 1,027 & 30,826 & \textbf{19,587} & 14,859 \\
IceHockey & -11 & 1 & -5 & \textbf{-4} \\
Jamesbond & 29 & 303 & 1,024 & \textbf{3,619} \\
Kangaroo & 52 & 3,035 & \textbf{7,133} & 4,353 \\
Krull & 1,598 & 2,666 & 7,689 & \textbf{9,215} \\
KungFuMaster & 258 & 22,736 & 28,867 & \textbf{44,114} \\
MontezumaRevenge & 0 & 4,753 & \textbf{0} & \textbf{0} \\
MsPacman & 307 & 6,952 & 2,295 & \textbf{2,878} \\
NameThisGame & 2,292 & 8,049 & 9,496 & \textbf{12,537} \\
Phoenix & 761 & 7,243 & 6,823 & \textbf{10,623} \\
Pitfall & -229 & 6,464 & \textbf{0} & \textbf{0} \\
Pong & -21 & 15 & \textbf{14} & 6 \\
PrivateEye & 25 & 69,571 & \textbf{67} & 6 \\
Qbert & 164 & 13,455 & \textbf{15,951} & 5,491 \\
Riverraid & 1,338 & 17,118 & 7,734 & \textbf{7,784} \\
RoadRunner & 12 & 7,845 & \textbf{32,850} & 16,530 \\
Robotank & 2 & 12 & 23 & \textbf{33} \\
Seaquest & 68 & 42,055 & 1,233 & \textbf{1,524} \\
Skiing & -17,098 & -4,337 & \textbf{-29,975} & -29,975 \\
Solaris & 1,236 & 12,327 & \textbf{676} & 578 \\
SpaceInvaders & 148 & 1,669 & 1,052 & \textbf{1,662} \\
StarGunner & 664 & 10,250 & \textbf{48,144} & 35,162 \\
Tennis & -24 & -8 & \textbf{-1} & -1 \\
TimePilot & 3,568 & 5,229 & \textbf{5,928} & 2,579 \\
Tutankham & 11 & 168 & \textbf{207} & \textbf{207} \\
UpNDown & 533 & 11,693 & 279,834 & \textbf{286,061} \\
Venture & 0 & 1,188 & 1 & \textbf{408} \\
VideoPinball & 0 & 17,668 & 0 & \textbf{3,488} \\
WizardOfWor & 564 & 4,756 & \textbf{7,920} & 5,584 \\
YarsRevenge & 3,093 & 54,577 & 47,629 & \textbf{56,018} \\
Zaxxon & 32 & 9,173 & 9,246 & \textbf{13,319} \\

\midrule
Median ($\uparrow$) & 1.000 & 0.000 & 0.939 & 0.881  \\
IQM ($\uparrow$) & 1.000 & 0.000 & 0.930 & 1.003 \\
Mean ($\uparrow$) & 1.000 & 0.000 & 3.551 & 3.958  \\

\bottomrule
    \end{tabular}
    \end{adjustbox}
}
\end{table}

Table \ref{pporesults} reports per-game scores at 40M frames across all 57 games. PPO + Multi-Policy + Rescaling achieves a human-normalised IQM of 1.003 compared to 0.930 for baseline PPO, a mean of 3.958 compared to 3.551 and a median of 0.881 compared to 0.939 for PPO.

These results should be interpreted with the following caveat. We train for 40M frames rather than the 200M used for PoG, following the original PPO paper; the relative gains may therefore understate the eventual benefit of multi-policy learning at longer training horizons. Despite this limitations, the consistent gains across the Atari-57 suite provide strong evidence that both reward rescaling and multi-policy learning transfer beyond the PoG algorithm.

\subsection{Effect of Data Sharing in PPO.} \label{sec: ppo-data-sharing}
\begin{figure}[!htbp]
    \centering
    \includegraphics[width=0.65\linewidth]{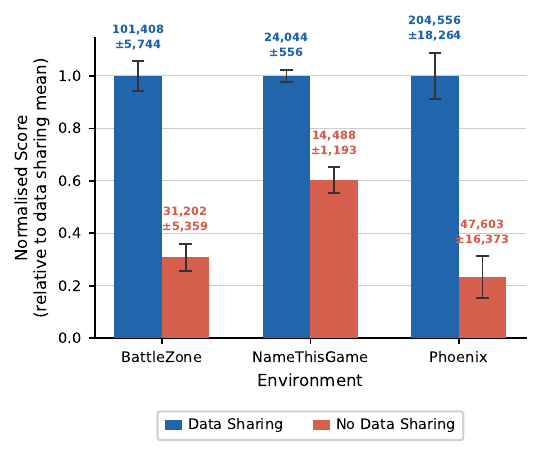}
    \caption{The impact of data sharing on representation learning in multi-policy PPO. This plot compares final performance (at 200M frames) between our default architecture, where all $K=3$ policy heads train on the entire shared rollout batch (blue), versus an ablated version where each policy trains exclusively on the transitions it collected (red). Scores are normalized relative to the data-sharing mean, with error bars indicating 95\% confidence intervals across 3 seeds. Preventing data sharing causes a severe performance collapse (dropping to 23–60\% of the baseline).}
    \label{fig:ppo_data_sharing}
\end{figure}

As noted in Section \ref{subsec:whatdata}, we ablate the effect of data sharing across distinct policy heads within our multi-policy PPO architecture. By default, our implementation shares data across the distinct policy heads and all $K=3$ policy heads compute losses and update using the entirety of the collected rollout batch, regardless of which policy the meta-controller selected to act in the environment. We evaluated the impact of strictly partitioning the batch during the update phase, forcing each policy to train exclusively on the specific transitions it collected. As shown in Figure \ref{fig:ppo_data_sharing}, strictly isolating the data causes a severe collapse in performance across the tested environments. Across the three environments tested, preventing data sharing reduced final performance to between 23\% and 60\% of the shared baseline.

We explicitly acknowledge that sharing rollout data across distinct PPO heads introduces theoretical off-policy violations. Specifically, calculating Generalized Advantage Estimation (GAE) using transitions generated by a behavior policy $\pi_{behavior}$ to update a target policy $\pi_{target}$ violates strict on-policy assumptions in PPO. However, our empirical results suggest that the benefits of shared data drastically outweigh the noise introduced by uncorrected off-policy advantage estimates. We hypothesize that this is due to two main causes. 
Firstly, \citet{cobbe2021phasic} demonstrated that optimizing multiple objectives through a shared convolutional representation in PPO often leads to destructive gradient interference. When data sharing is disabled in our architecture, this interference becomes severe. Policies that are rarely selected by the meta-controller suffer from batch starvation, causing them to backpropagate highly volatile gradients into the shared CNN. Utilizing shared data across all heads mitigates this instability. By ensuring that the shared torso receives $K$ dense, concurrent gradient signals for every transition, it effectively acts as a stable feature-distillation mechanism, potentially overcoming interference and accelerating representation learning.
Secondly, \citet{engstrom2020implementation} demonstrated that PPO's empirical success frequently deviates from its theoretical trust-region underpinnings, relying heavily on the heuristic robustness of its surrogate clipping mechanism. We observe a similar phenomenon; because the ratio $\frac{\pi_{target}}{\pi_{behavior}}$ naturally acts as an importance sampling weight during the shared update, the clipping bounds act as a pessimistic truncator for off-policy data. It effectively zeroes out gradients when a target policy severely diverges from the behavior policy that collected the transition. 

\newpage
\FloatBarrier

\section{Action Agreement Analysis}
\label{app:action_agree}

\begin{figure}[H]
    \includegraphics[width=\linewidth]{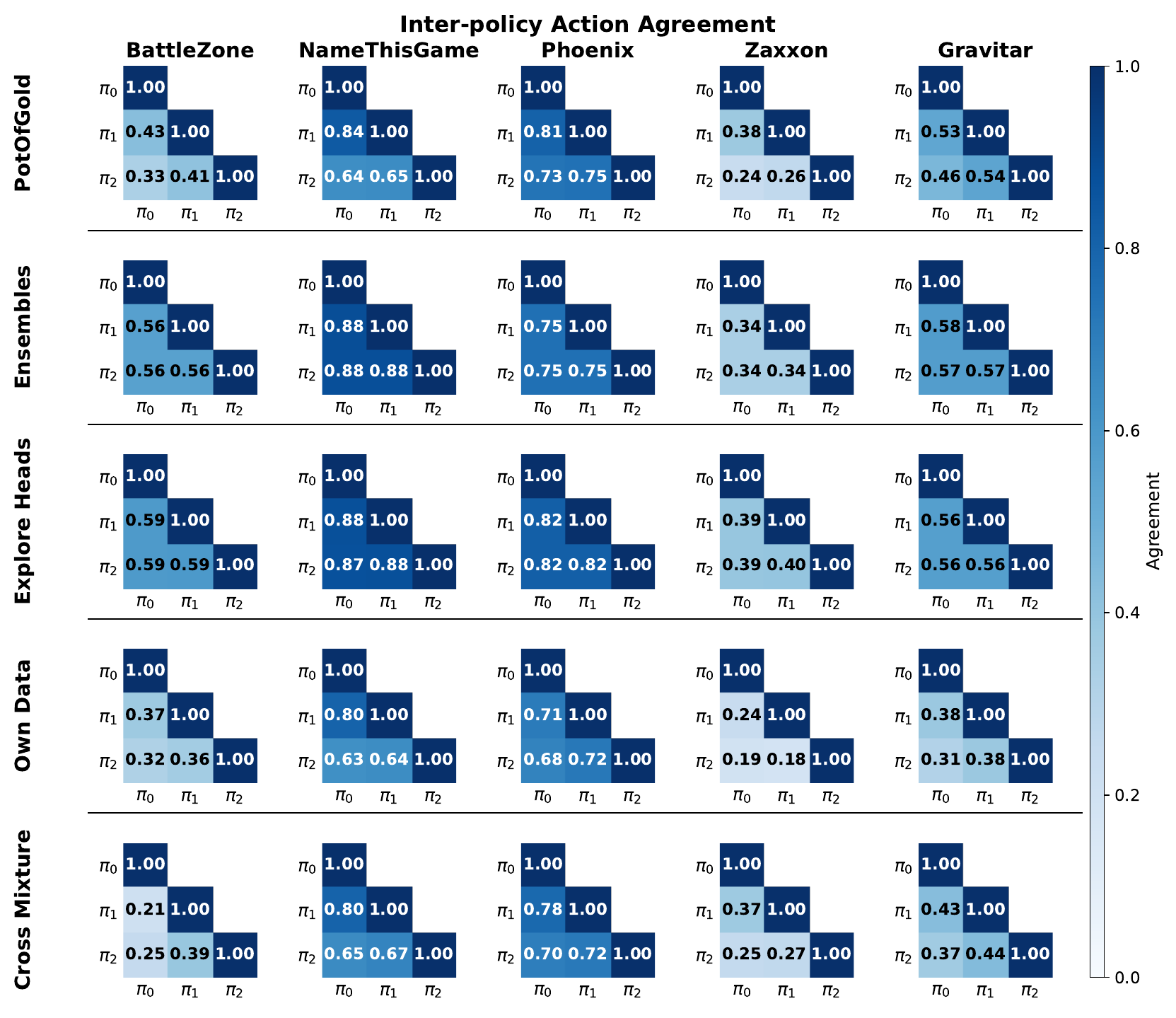}
    \caption{Matrices showing how often different policies within a single agent agree on the best action. Explanations of the ablated version of PoG can be found in the main paper. $\pi_0,\pi_1,\pi_2=0.99,0.997,0.9997$ respectively, with the exception of \textit{Ensembles} and \textit{Explore Heads}, which use the optimal discount rate per environment for all three heads. We find that (as expected), when all policies use the same discount rate, action agreements are higher on average. However, we still find that action agreement is heavily dependent on the environment, and that even using the same discount rate can produce diverse policies. We also find that the policies trained on only their own data produce more diverse policies, but decreased performance.}
    \label{fig:agree}
\end{figure}

Figure \ref{fig:what_policies} demonstrates how often the different policies learned by PoG agree on what the best action is. To further explore this form of analysis, Figure \ref{fig:agree} provides similar matrices for many of our ablations, which also use multiple policies. 

\subsection{Ablations}

\subsection{Atari-57}

\begin{figure}[H]
    \includegraphics[width=\linewidth]{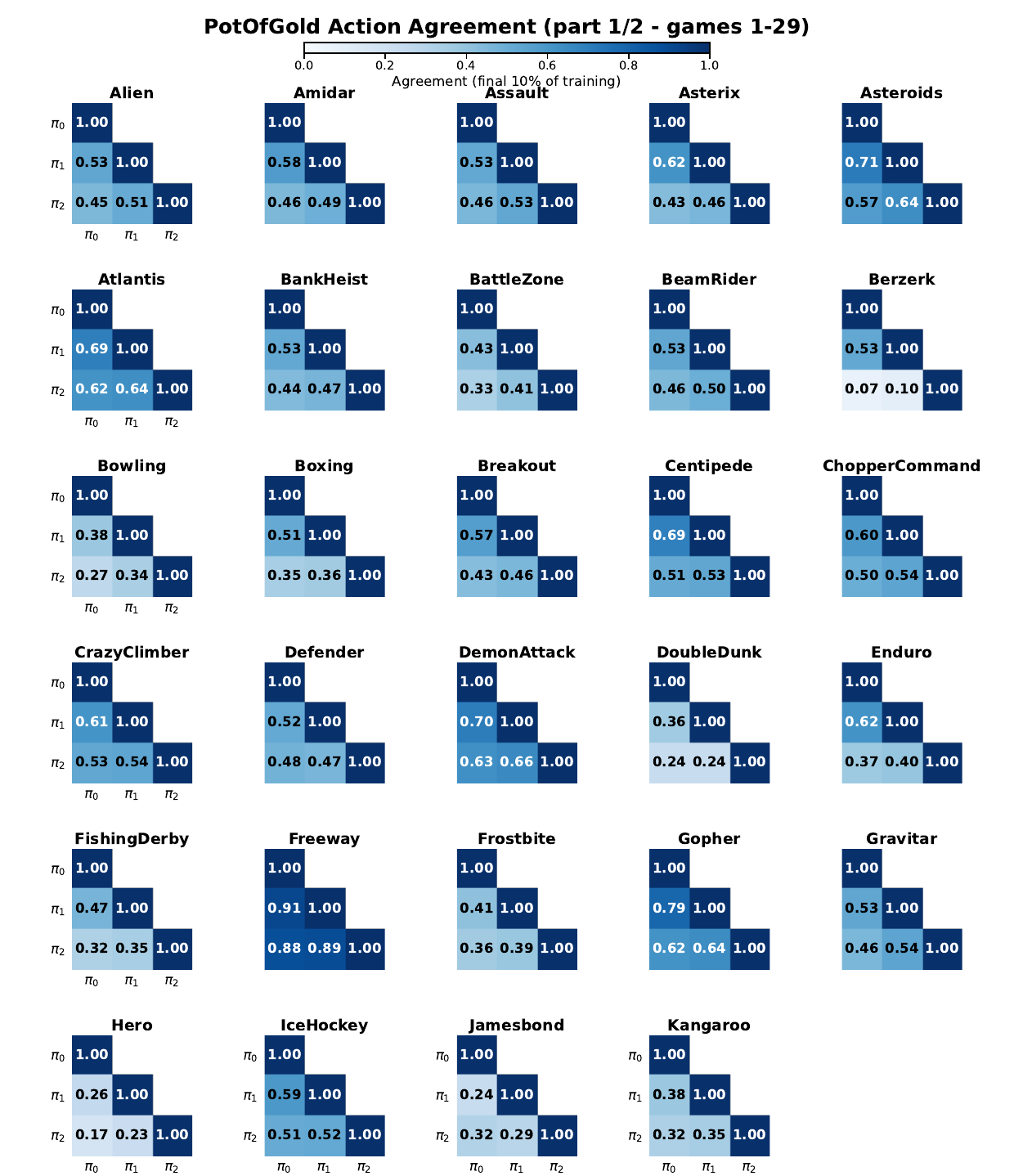}
    \caption{Matrices showing how often different policies within a single agent agree on the best action. $\pi_0,\pi_1,\pi_2=0.99,0.997,0.9997$ respectively.}
    \label{fig:agree57_p1}
\end{figure}

\begin{figure}[H]
    \includegraphics[width=\linewidth]{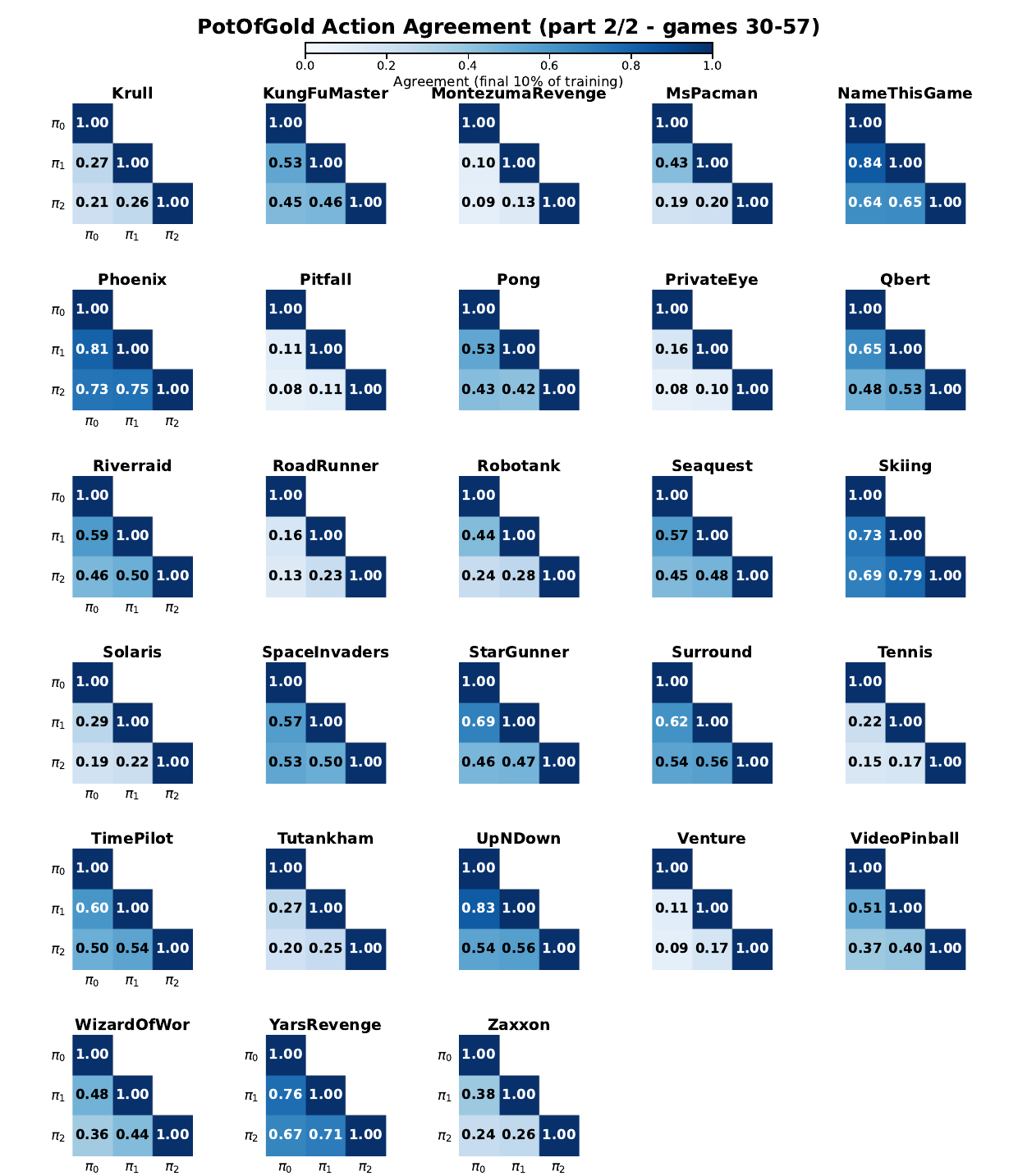}
    \caption{Matrices showing how often different policies within a single agent agree on the best action. $\pi_0,\pi_1,\pi_2=0.99,0.997,0.9997$ respectively.}
    \label{fig:agree57_p2}
\end{figure}

Figures \ref{fig:agree57_p1} and \ref{fig:agree57_p2} show action agreement in PoG for all 57 Atari games. Across the suite, we found that hard exploration games (Pitfall, Montezuma's Revenge, Private Eye, and Berzerk) all had very low action agreement, with Berzerk having the lowest value of just 7\% between policies 0 and 2. This is likely due to there being no signal to favor one action over another. Freeway had by far the most similar policies, reaching 91\% between policies 0 and 1.

\newpage
\FloatBarrier

\section{Meta-Controller Selection}
\label{app:meta_controller}

\begin{figure}[H]
    \includegraphics[width=\linewidth]{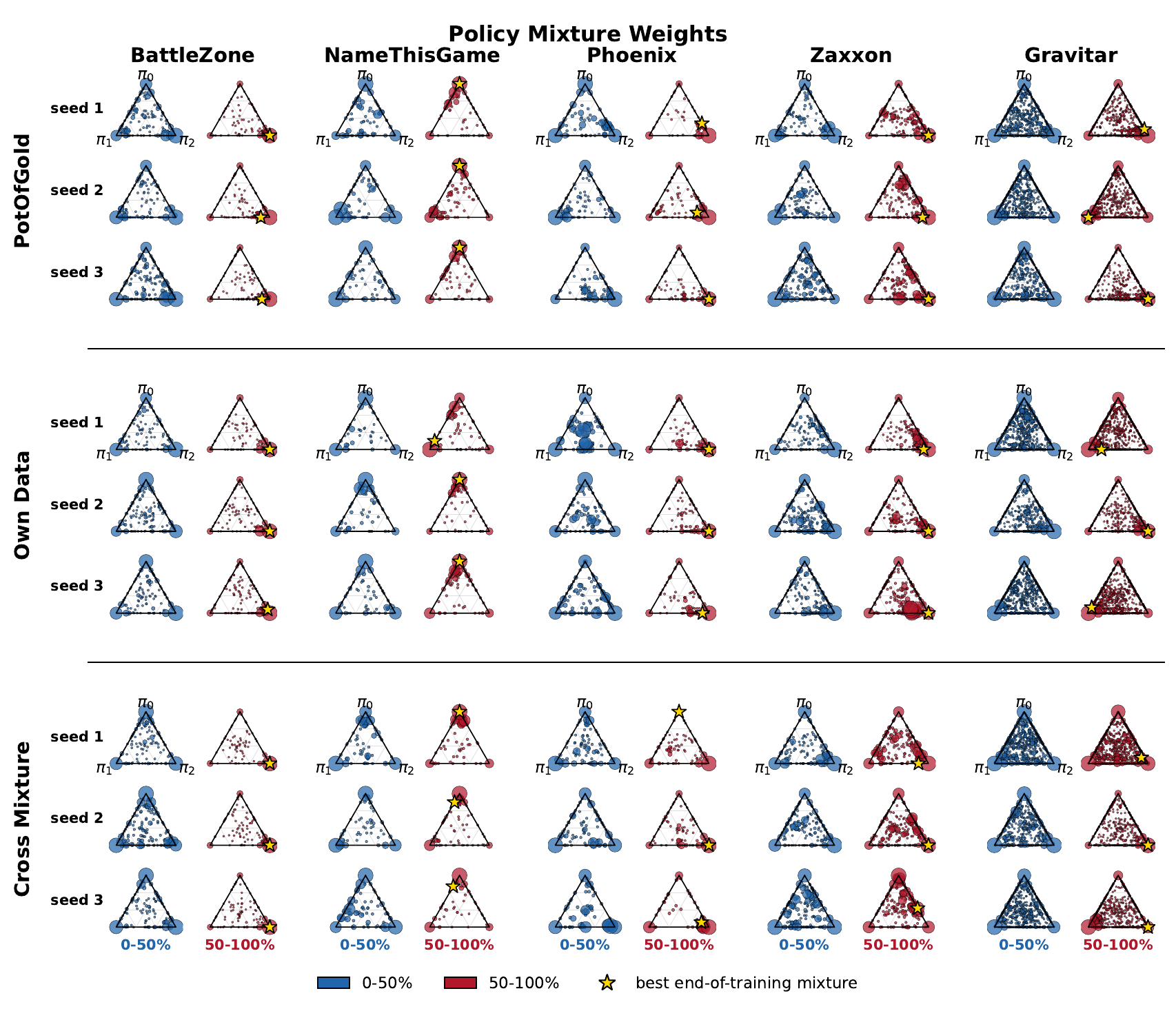}
    \caption{Plots showing the policy mixtures used throughout training and for the final evaluation, for PoG and ablations with different data.}
    \label{fig:triangle_ablate}
\end{figure}

\begin{figure}[H]
    \includegraphics[width=\linewidth]{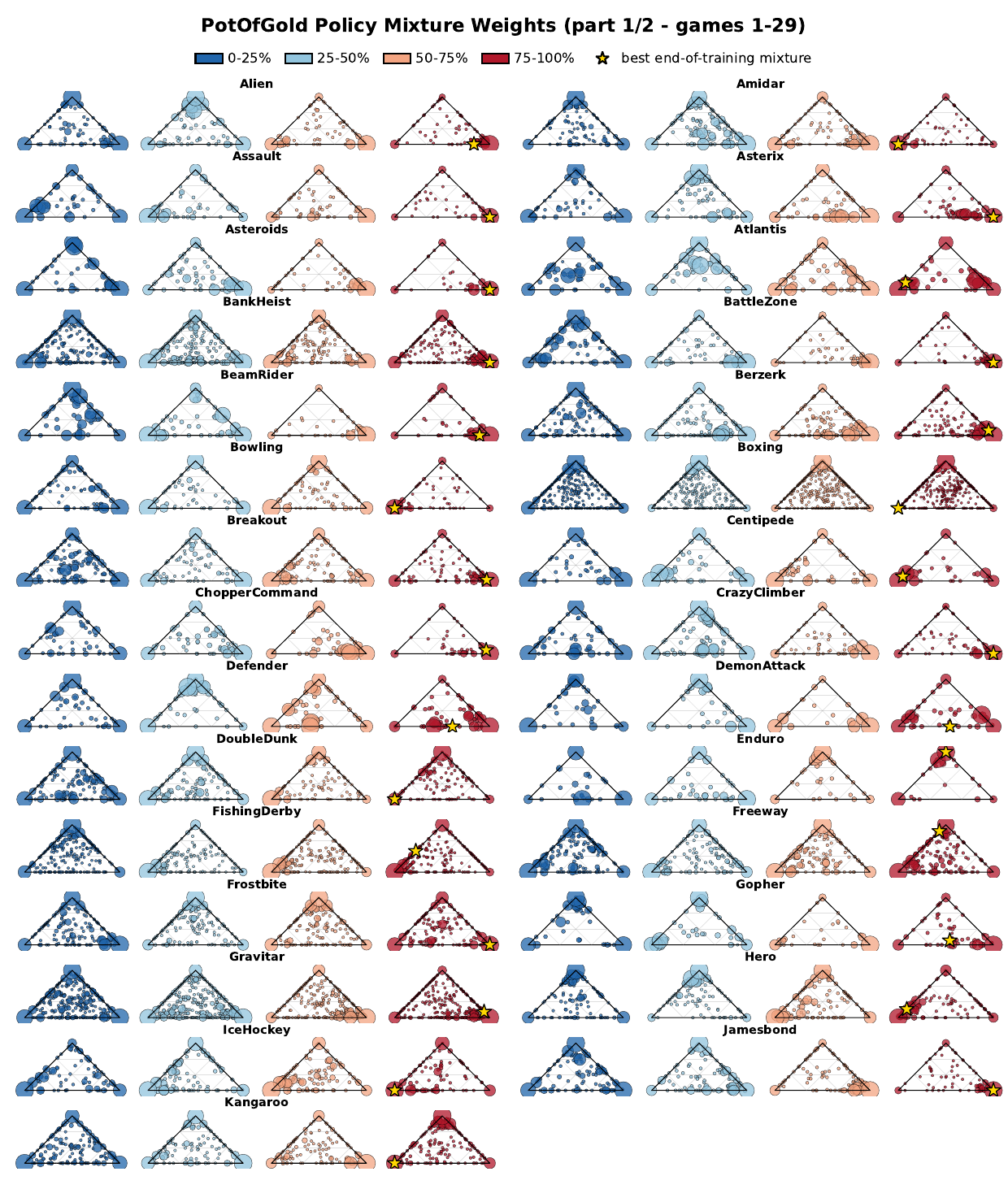}
    \caption{Policy mixtures PoG used throughout training on 29 games from the Atari-57 benchmark. Results show a single seed to show clear progression throughout training.}
    \label{fig:triangle57}
\end{figure}

\begin{figure}[H]
    \includegraphics[width=\linewidth]{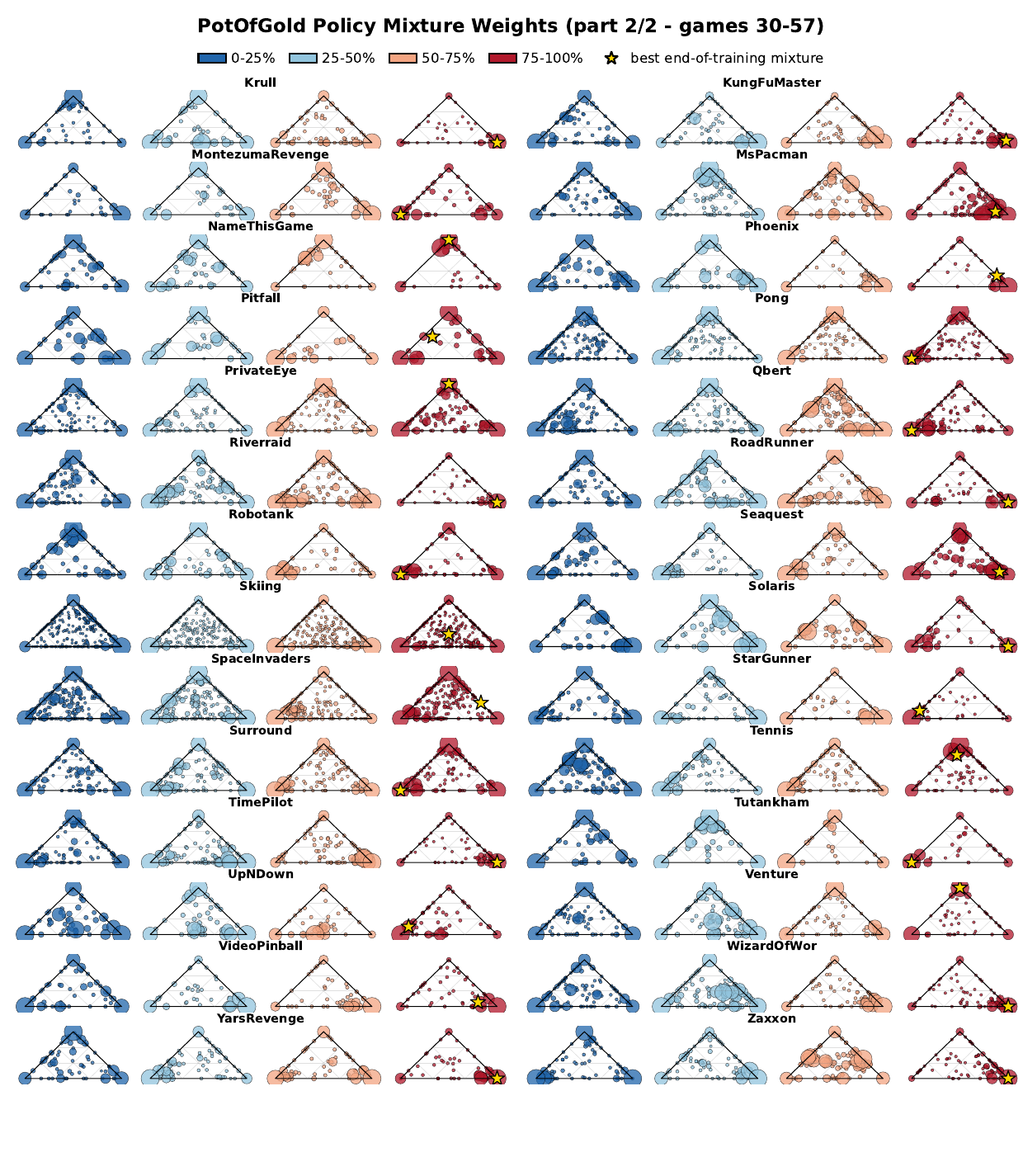}
    \caption{Policy mixtures PoG used throughout training on 29 games from the Atari-57 benchmark. Results show a single seed to show clear progression throughout training.}
    \label{fig:triangle57_2}
\end{figure}

Figure \ref{fig:what_policies} explores which policies are used in PoG throughout training. In this appendix, we further explore this in our ablation around which data is used (Figure \ref{fig:triangle_ablate}), and also across the entire Atari-57 benchmark (Figures \ref{fig:triangle57} and \ref{fig:triangle57_2}). In most environments, the meta-controller simply converged on a single policy, however did use mixtures in some rare cases. We found the most strange example to be \textit{Skiing}, where the agent converged on an equal mixture of all three policies. Furthermore, hard-exploration tasks such as \textit{Montezuma's Revenge}, where no reward was found, use highly stochastic policies; this is simply a result of the meta-controller being indifferent since all policies provide no reward. In \textit{Pitfall}, the agent also finds no positive reward, but learns a deterministic policy to avoid the game's negative rewards.

\subsection{Ablations}

\subsection{Atari-57}

\newpage
\FloatBarrier

\section{Meta-Controller Testing}
\label{app:meta_controller_ablate}

\begin{figure}[H]
    \includegraphics[width=\linewidth]{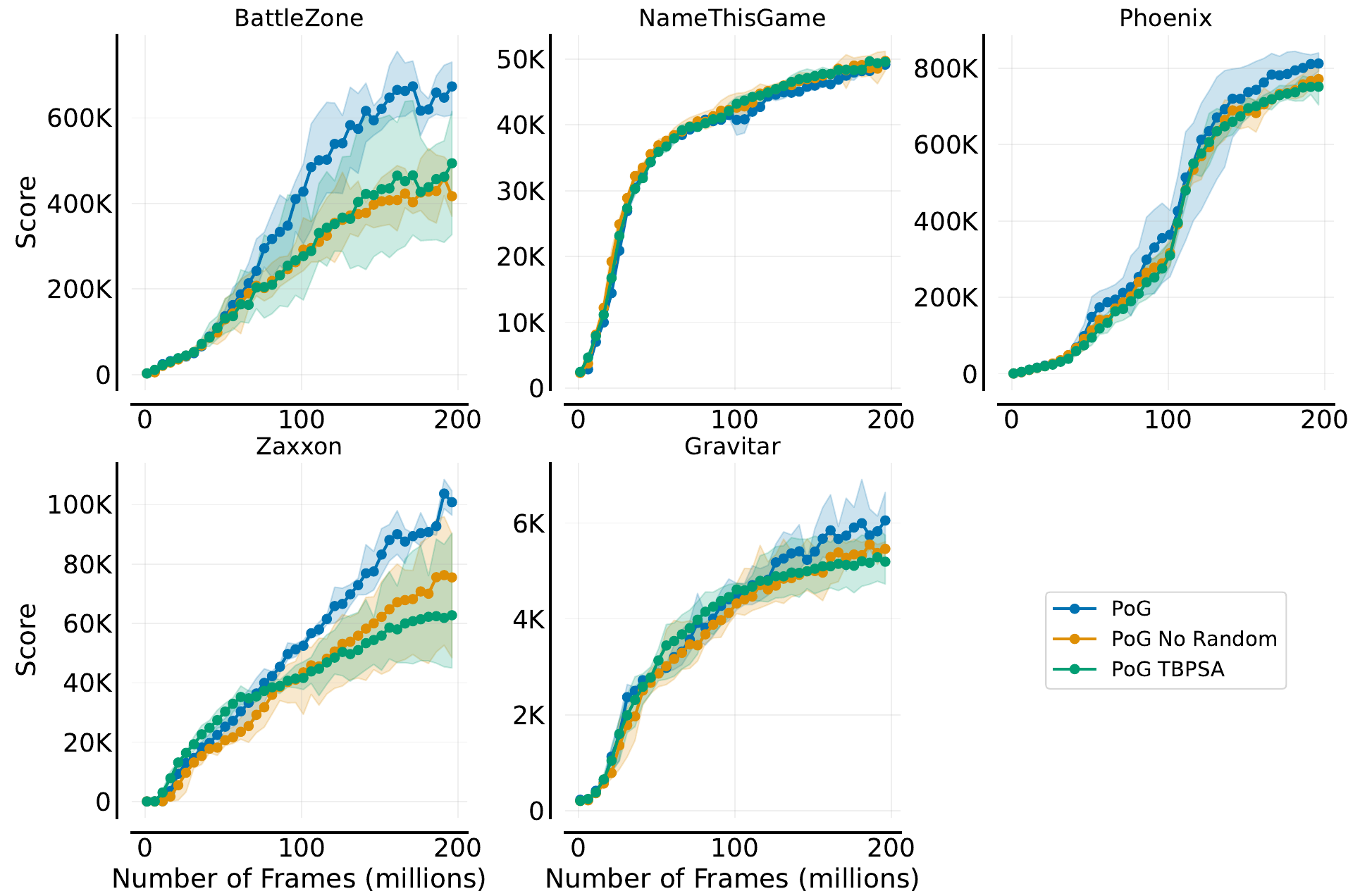}
    \caption{Testing different meta-controllers in the PoG algorithm.}
    \label{fig:meta}
\end{figure}

While developing our Meta-Controller, we tested some alternatives, shown in Figure \ref{fig:meta}. We tested a variant of the PoG meta controller which do not choose random mixtures, instead only exploiting and using mutations (called \textit{No Random}). Secondly, we also tested using genetic algorithms for optimization, namely methods from the Nevergrad library \citep{nevergrad}. We found Test-Based Population Size Adaptation (\textit{TBPSA}) to be the most appropriate, since it is suited for dealing with noisy evaluations. For TBPSA, the optimizer was periodically replaced and warm-started with data from the previous optimizer. Overall, we found that the variant used in PoG performed best, but still had similar performance across multiple environments.

\newpage
\FloatBarrier

\section{Stochasticity During Training}
\label{app:stoch}

\begin{figure}[H]
    \includegraphics[width=\linewidth]{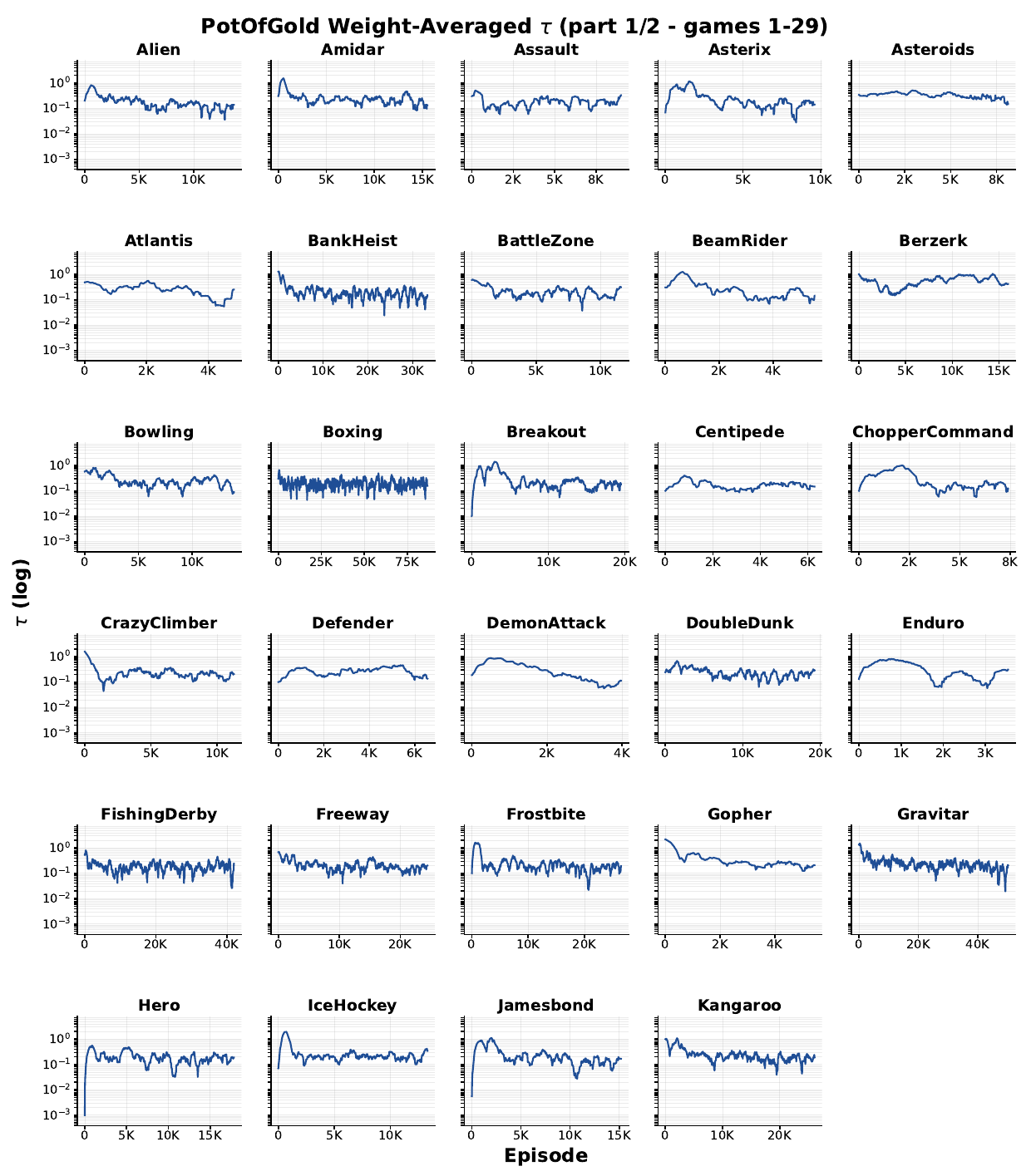}
    \caption{Tau values used in the PoG algorithm throughout training, with lower values indicating more deterministic policies, and higher values acting more stochastically.}
    \label{fig:tau1}
\end{figure}

\begin{figure}[H]
    \includegraphics[width=\linewidth]{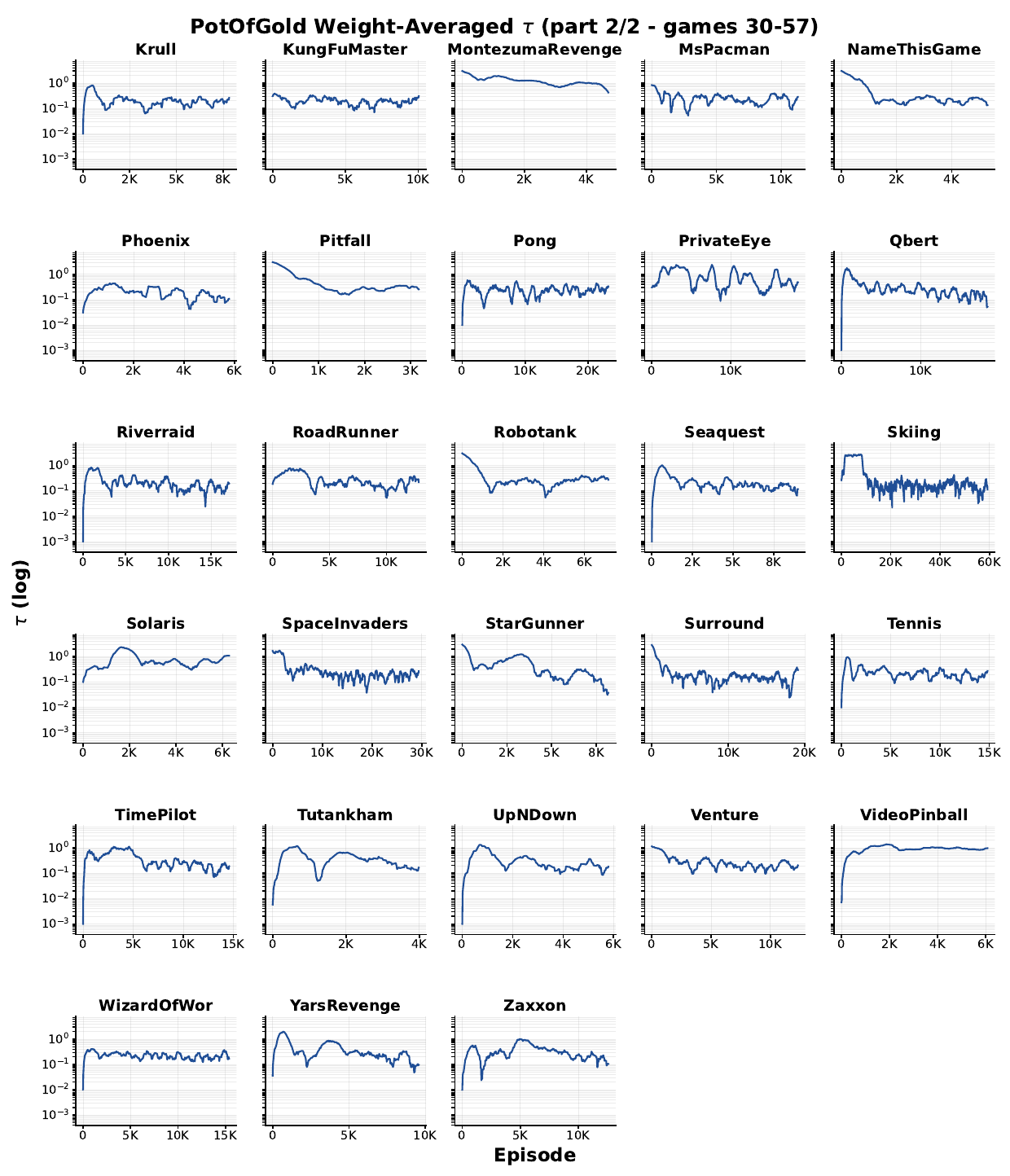}
    \caption{Tau values used in the PoG algorithm throughout training, with lower values indicating more deterministic policies, and higher values acting more stochastically.}
    \label{fig:tau2}
\end{figure}

PoG's policy mixtures include the use of a per-policy $\tau$ which controls how stochastic the policies are. Figures \ref{fig:tau1} and \ref{fig:tau2} show the tau used (weighted by the amount of weight on that policy) throughout training. Almost all games converged on $\tau=0.1$, however often used higher values early in training (such as \textit{Skiing}). Interestingly, \textit{Video Pinball} maintained a high $\tau$ of 1.0 throughout training.

\newpage
\FloatBarrier

\section{Q-Values Throughout Training}
\label{app:q_vals}

\begin{figure}[H]
    \includegraphics[width=\linewidth]{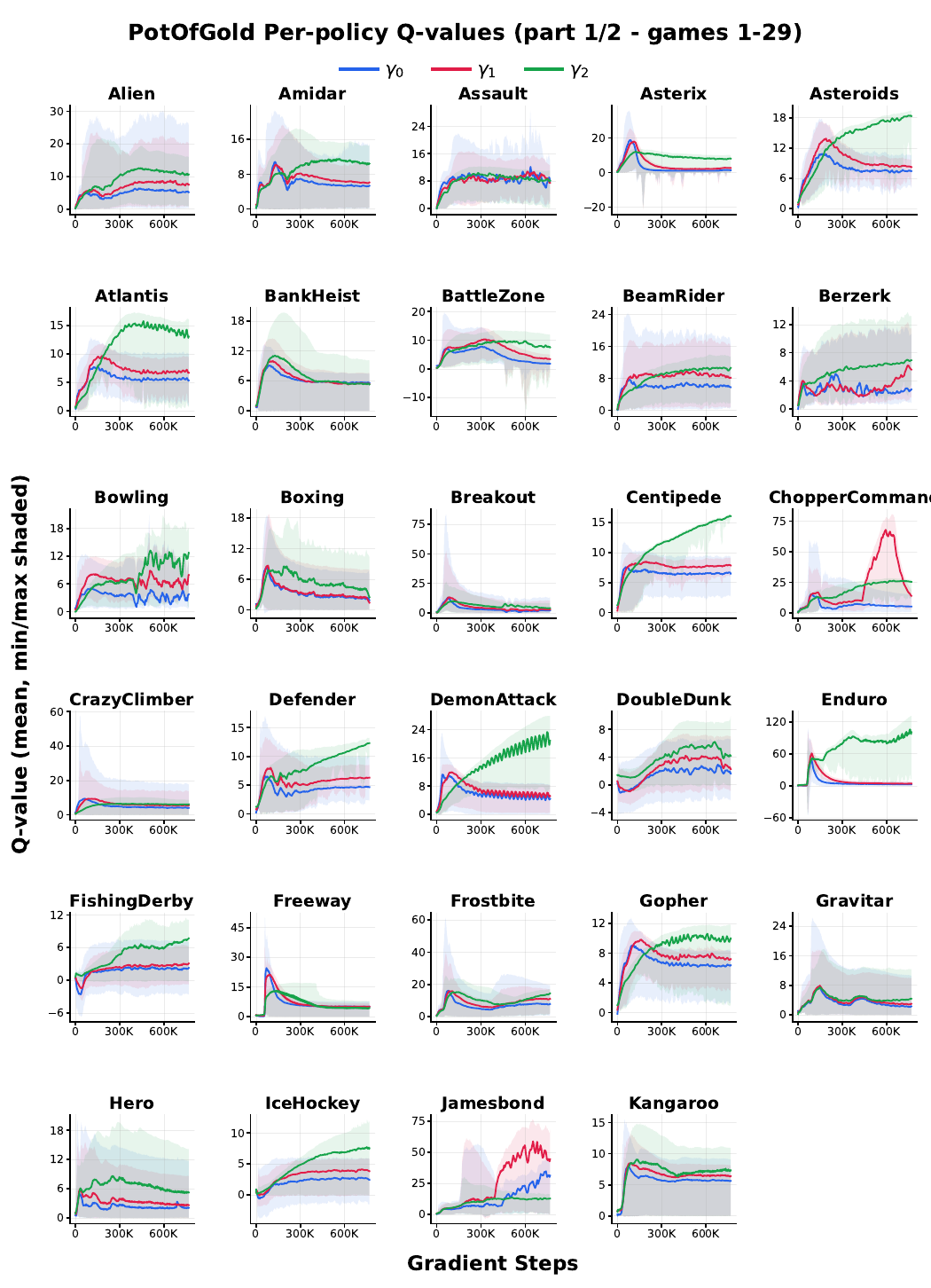}
    \caption{Q-values of all three of PoG's policies throughout training.}
    \label{fig:qval1}
\end{figure}

\begin{figure}[H]
    \includegraphics[width=\linewidth]{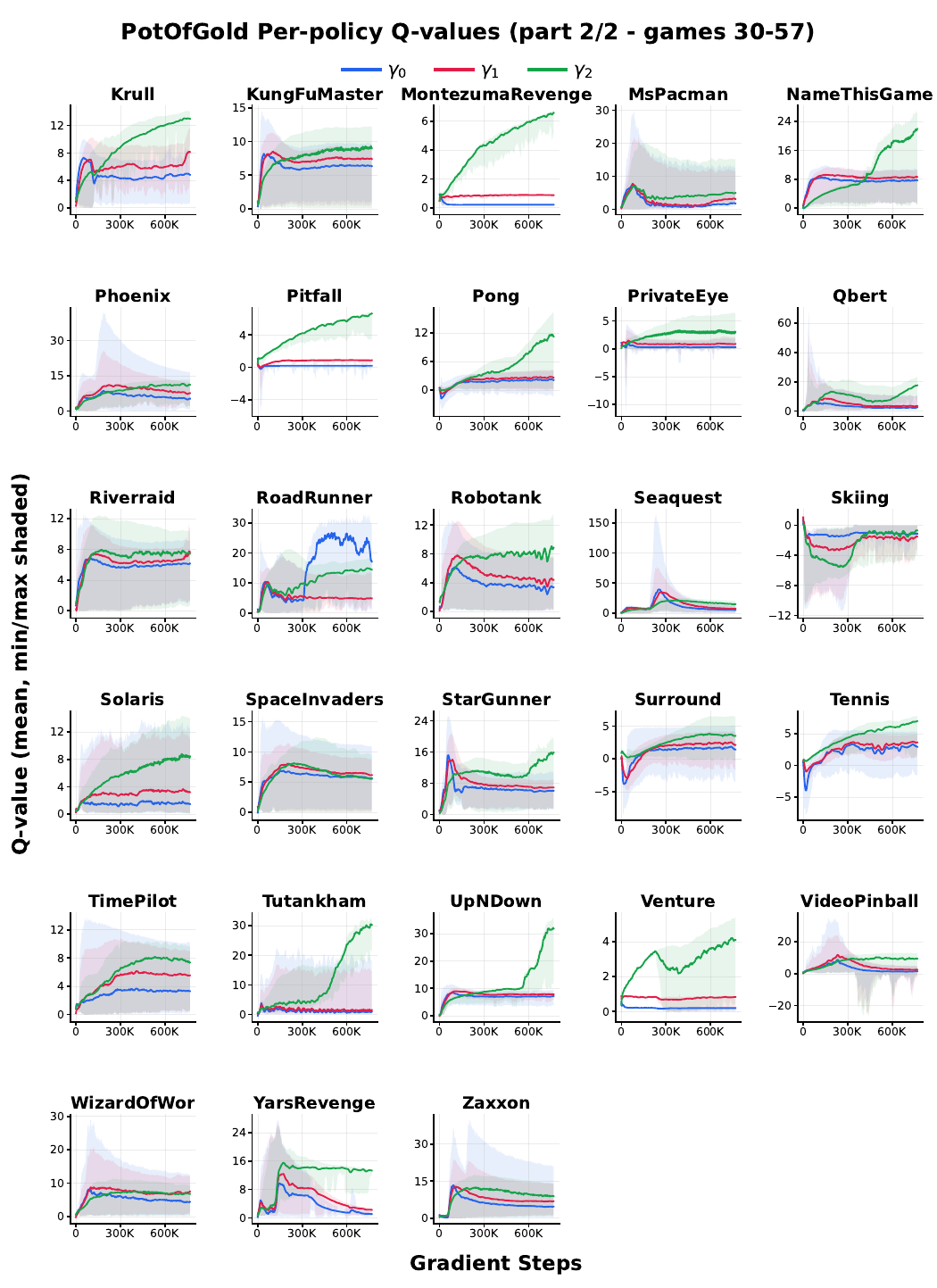}
    \caption{Q-values of all three of PoG's policies throughout training.}
    \label{fig:qval2}
\end{figure}

In section \ref{subsec:balance}, we describe our method for balancing the learning of Q-values. In Figures \ref{fig:qval1} and \ref{fig:qval2} we show the resulting Q-values predicted by the model. However, these include intrinsic rewards (entropy rewards from Munchausen RL \citep{vieillard2020munchausen}), which largely distort the Q-values in many games as the algorithm attempts to push optimal Q-values towards infinity. After 100M frames in BTR \citep{clarkbeyond}, and therefore PoG, $\epsilon$-greedy is disabled, which often leads to Q-values quickly growing. This can be seen in many games, including \textit{Pong} and \textit{NameThisGame}. Interestingly, many games in Atari also observe overflow errors; this occurs when the player reaches a score of 999\_999, then gets a single reward, taking the score over one million and looping back to 0, resulting in a single reward of -1\_000\_000. In the games \textit{BattleZone}, \textit{Asterix}, and \textit{Video Pinball}, these can be observed as large negative spikes, but still stay in a reasonable range.

\begin{figure}[H]
    \includegraphics[width=\linewidth]{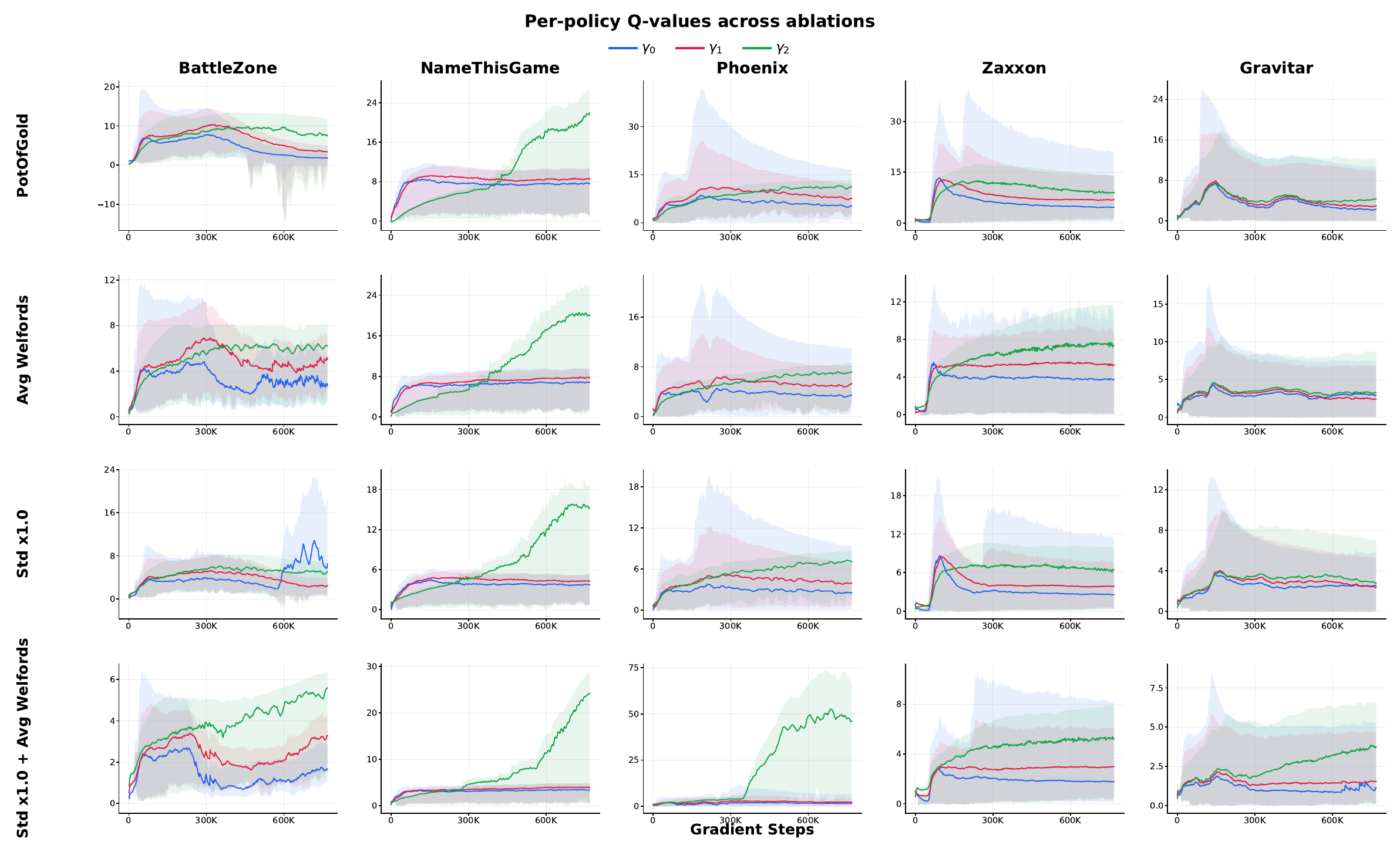}
    \caption{Q-values of all three of PoG's policies throughout training, against ablations with different stability mechanisms.}
    \label{fig:qval_rescale}
\end{figure}

\begin{figure}[H]
    \includegraphics[width=\linewidth]{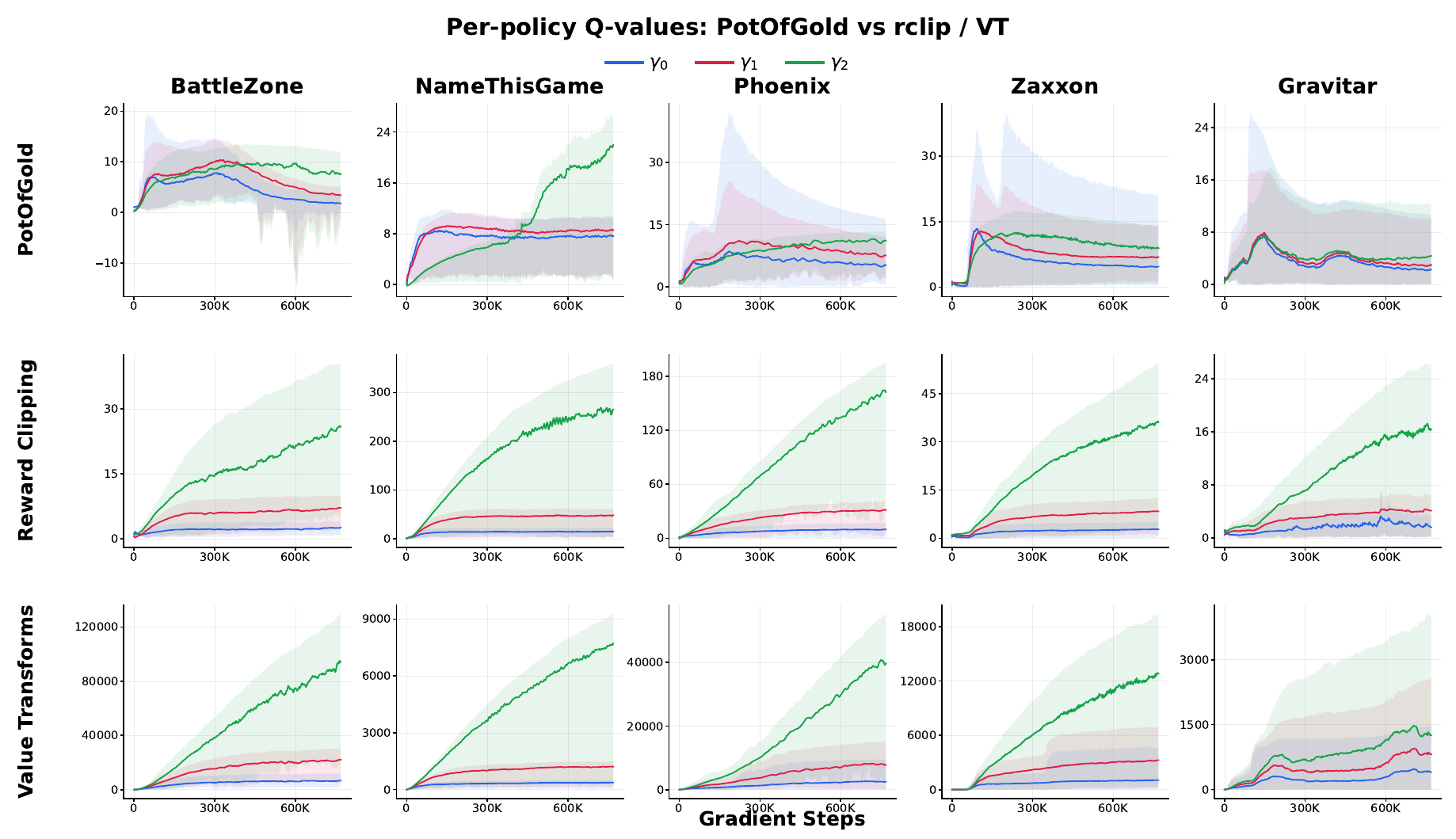}
    \caption{Q-values of all three of PoG's policies throughout training, against other mechanisms for rescaling returns.}
    \label{fig:qval_vt}
\end{figure}

Despite entropy rewards skewing this data, Q-values are fairly stable across different environments. This is in contrast to Figure \ref{fig:qval_vt}, which shows our reward rescaling against other popular methods, which vary substantially across environments. Furthermore, Figure \ref{fig:qval_rescale} shows our reward rescaling with different components ablated, finding the full PoG algorithm to be the most stable.

\raggedbottom

\subsection{Atari-57}

\subsection{Rescaling Stability Ablations}

\subsection{Comparison Against Other Rescaling Methods}

\newpage
\FloatBarrier

\section{Compute Resources}
\label{app:compute_resources}

Throughout this work, while we target desktop PCs to ensure accessibility, we ran experiments on a variety of hardware to ensure statistical rigor. For the main PoG algorithms, below are the resource / compute requirements.

\begin{itemize}
\item NVIDIA RTX 5090, Intel-i9 13900K (24 Cores), 64GB memory - Desktop PC (11 Hours)
\item NVIDIA RTX 4090, Intel-i9 13900K (24 Cores), 64GB memory - Desktop PC (15 Hours)
  \item NVIDIA H100 clusters (single GPU), 48 CPU cores, 500GB memory (22 Hours)
  \item NVIDIA A100 clusters , 48 CPU cores, 500GB memory (24 Hours)
  \item NVIDIA L4 clusters (single GPU), 12 CPU cores, 1TB memory (46 Hours)
  \item NVIDIA RTX 3060, AMD Ryzen 5 5600x (6 cores), 32 GB (40 Hours)
\end{itemize}

All ablations we ran used similar compute requirements to the main PoG algorithm. The only exception were the ablations which used a single policy (Figure \ref{fig:discount_rates}, which used slightly less).

Atari-57 (3 Seeds, 57 envs, H100) - 57 * 3 * 22 = 3762

Figure \ref{fig:discount_rates} (Single Policy, 3 discount rates, 3 seeds, 5 envs, RTX4090) = 3 * 5 * 3 * 15 = 675

Figure \ref{fig:ensemble_explore} (Ensemble and Explore variants, 3 seeds, 5 envs, A100) = 3 * 5 * 2 * 24 = 720

Figure \ref{fig:which_data} (Own Data and Cross-Mixture Training, 3 seeds, 5 envs, L4) = 3 * 5 * 2 * 46 = 2300

Figure \ref{fig:balance} (No Second-Order, No std x0.5, No both, 3 seeds, 5 envs, RTX4090) = 3 * 5 * 3 * 15 = 675

Figure \ref{fig:balance} (Clipping, Value Transforms, 3 seeds, 5 envs, RTX5090) = 2 * 3 * 5 * 11 = 330

Figure \ref{fig:meta} (No Random + TBPSA, 3 seeds, 5 envs, RTX5090) = 2 * 3 * 5 * 11 = 330

Total (PoG): 8,792 Hours / 366.3 Days

Table \ref{pporesults} Atari-57, (PPO 40M, 3 seeds, RTX 3060, each PPO 40M run took 2 hours) = 57 * 3 * 2 = 342

Table \ref{tab:ppo} Atari-3, (PPO 200M, 3 seeds, RTX 3060, each PPO 40M run took 12 hours) = 3 * 3 * 12 = 108

Figure \ref{fig:ppo_data_sharing} Atari-3, (PPO 200M, 3 seeds, RTX 3060, each PPO 40M run took 12 hours) = 3 * 3 * 12 = 108

Total (PPO): 558 Hours / 23.25 Days

Total PoG + PPO = 8,792 + 558 = 9,350 Hours / 389.6 Days

The full research project required marginally more compute than stated here due to failed experiments while developing the PoG algorithm.

\section{Broader Impacts}
\label{app:impact}

This work introduces an algorithmic improvement to deep reinforcement learning. We discuss the broader impacts of this contribution.

\paragraph{Accessibility and reproducibility.}
PoG is designed to run on a single consumer GPU in approximately 11 hours, in contrast to prior state-of-the-art methods that require distributed training infrastructure unavailable to most researchers. We also release source code, which prior top-performing multi-policy methods have not. We see this as a positive impact on the research community: lower computational and informational barriers enable broader participation in RL research, more reliable reproduction of results, and reduced energy consumption per experiment. We hope this also makes the methods studied here more accessible to educators and to researchers in adjacent fields who wish to build on or scrutinize this line of work.

\paragraph{Dual-use considerations.}
Reinforcement learning algorithms are general-purpose tools, and improvements to RL can in principle be applied to applications with negative societal impact. Our work focuses on game environments and does not directly contribute capabilities tied to such applications, but we acknowledge that algorithmic progress in RL contributes to the general capability of agents that may eventually be deployed in higher-stakes settings. We believe the practical impact of this paper on such risks is small relative to the broader trajectory of the field, but it is not zero.

\paragraph{Environmental impact.}
The training cost of PoG is substantially lower than that of comparable state-of-the-art methods; approximately 11 hours on a single consumer GPU, compared to 185 GPU-hours for Dreamer-v3 and undisclosed but considerably larger compute requirements for distributed methods such as MEME. We view PoG as a step toward a more compute-efficient frontier in deep RL, with corresponding reductions in the carbon footprint of future RL research that builds on these techniques.

\section{Additional Environments}
\label{app:envs}

\FloatBarrier

\subsection{Procgen}

\begin{figure}[H]
    \includegraphics[width=\linewidth]{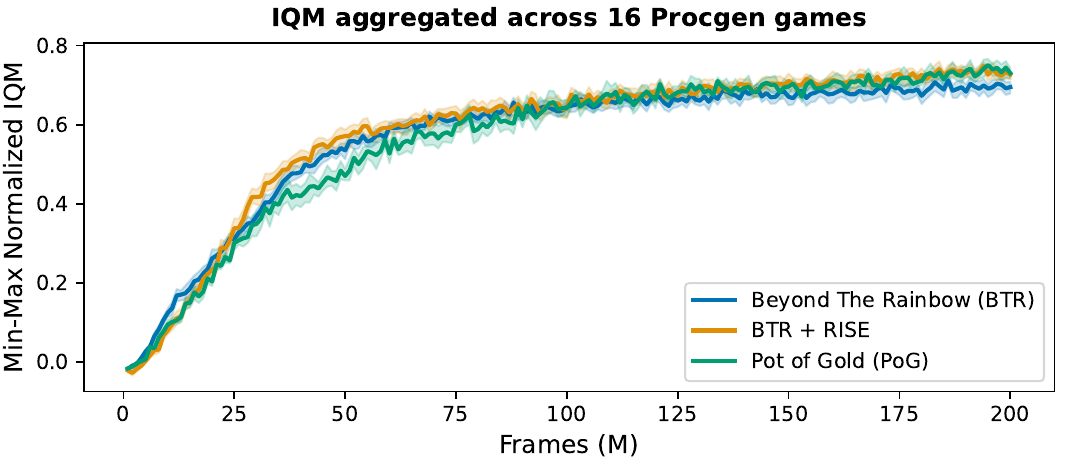}
    \caption{IQM Performance on the Procgen environment averaged across all 16 environments.}
    \label{fig:procgen_curve}
\end{figure}

\begin{figure}[H]
    \includegraphics[width=\linewidth]{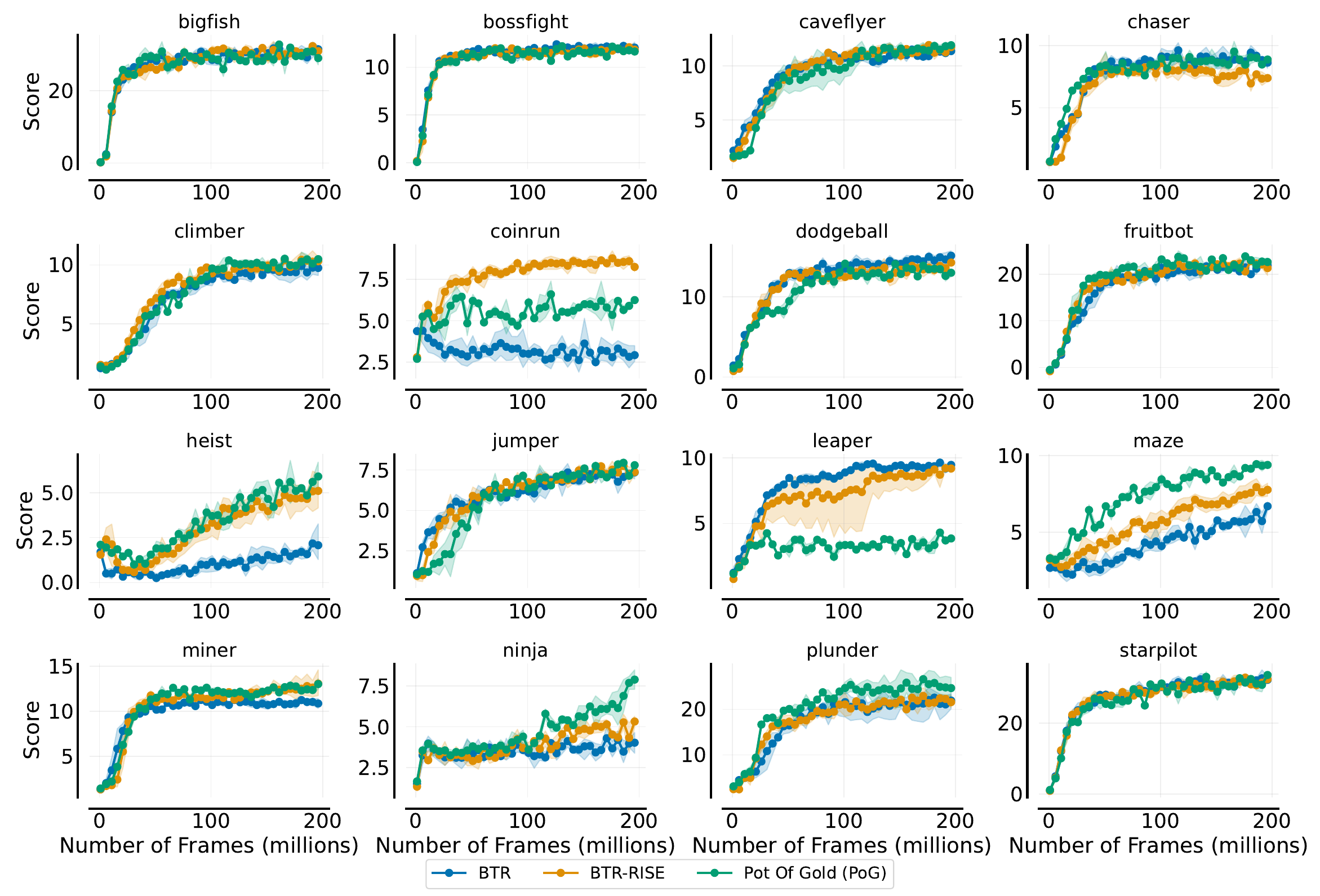}
    \caption{Individual performance curves for all 16 Procgen environments.}
    \label{fig:procgen_indiv}
\end{figure}

\begin{figure}[H]
    \includegraphics[width=\linewidth]{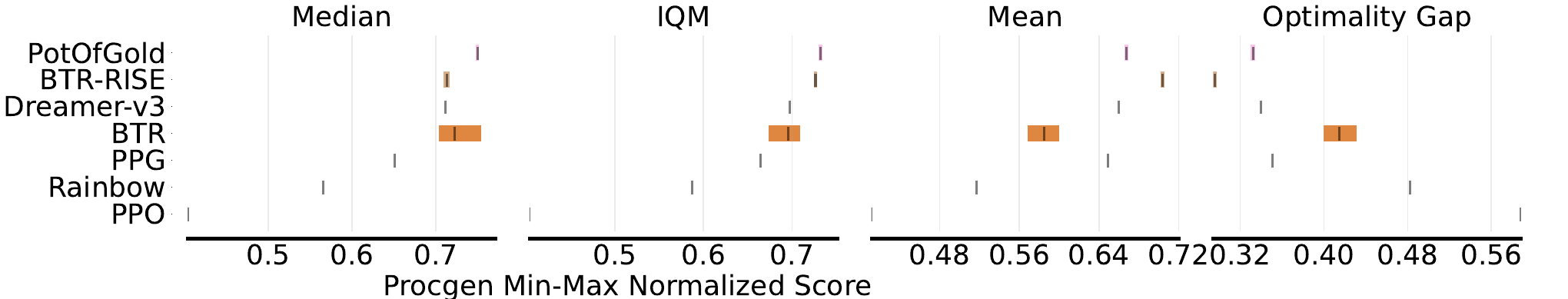}
    \caption{Median, IQM, Mean and Optimality gap of different algorithms on Procgen.}
    \label{fig:procgen_more_algos}
\end{figure}

The Procgen benchmark \citep{cobbe2020leveraging} was proposed as an alternative to inherently more deterministic environments, such as Atari, to assess how well RL algorithms generalize beyond the data on which they were trained. The benchmark uses procedurally generated environments, resulting in a more stochastic transition function. We show results tables, hyperparameters, performance curves and individual curves in Tables \ref{tab:procgen} and \ref{tab:proc_env} and Figures \ref{fig:procgen_curve}, and \ref{fig:procgen_indiv}. The algorithm used was identical to that of Atari, except adapting the number of CNN channels to accommodate the 64x64 observations instead of Atari's 84x84. Below, we provide a review of prior methods that use the same evaluation as PoG, namely 200M frames with an unlimited training and testing distribution. Their boxplot performance is shown in Figure \ref{fig:procgen_more_algos}. We found that PoG's improvements did not help Procgen as much as Atari. We hypothesise two main reasons: firstly, Procgen has rewards more natural to RL agents, meaning normalisation mechanisms such as those in PoG are less beneficial. Secondly, PoG's meta-controller may have been unable to reliably evaluate which policy was best due to high levels of stochasticity in the environments.

\begin{itemize}
    \item PPO \citep{schulman2017proximal}
    \item Rainbow + IMPALA (width 4) \citep{hessel2018rainbow, cobbe2020leveraging}
    \item Phasic Policy Gradient \citep{cobbe2021phasic}
    \item Dreamer-v3 \citep{hafner2025mastering}
\end{itemize}

\begin{table}[!htbp]
\centering
{\fontsize{9.5}{9.5}\selectfont
\captionof{table}{Scores at 200M Frames on the Procgen benchmark. Rainbow uses the IMPALA architecture with width 4, compared to BTR, BTR-RISE, and PoG width of 2.}
    \begin{adjustbox}{max width=\textwidth,center}
    \begin{tabular}{c c c c c c c c c c}
    \toprule

Game & Min & Max & PPO & PPG & Dreamer-v3 & Rainbow & BTR & BTR-RISE & PotOfGold \\
\midrule
Bigfish & 0.00 & 40.00 & 10.92 & 31.26 & 8.62 & \textbf{32.00} & 31.11 & 30.38 & 30.15 \\
Bossfight & 0.50 & 13.00 & 10.47 & 11.46 & 11.61 & 11.00 & 11.75 & \textbf{11.94} & 11.78 \\
Caveflyer & 2.00 & 13.40 & 6.03 & 10.02 & 9.42 & 11.50 & \textbf{11.67} & 11.54 & 11.61 \\
Chaser & 0.50 & 14.20 & 4.48 & 8.57 & 5.49 & 6.80 & \textbf{8.71} & 7.03 & 8.05 \\
Climber & 1.00 & 12.60 & 7.59 & 10.24 & \textbf{11.43} & 7.50 & 9.85 & 9.81 & 10.51 \\
Coinrun & 5.00 & 10.00 & 7.93 & 8.98 & \textbf{9.86} & 4.00 & 3.55 & 8.37 & 5.60 \\
Dodgeball & 1.50 & 19.00 & 4.80 & 10.31 & 10.93 & 11.50 & \textbf{14.54} & 13.96 & 13.13 \\
Fruitbot & -0.50 & 27.20 & 20.28 & \textbf{24.32} & 11.04 & 17.50 & 20.81 & 22.36 & 21.82 \\
Heist & 2.00 & 10.00 & 2.25 & 3.77 & \textbf{8.51} & 1.50 & 1.75 & 5.32 & 5.08 \\
Jumper & 1.00 & 10.00 & 5.09 & 5.84 & \textbf{9.17} & 7.80 & 7.30 & 7.45 & 7.72 \\
Leaper & 1.50 & 10.00 & 5.90 & 8.76 & 7.05 & 7.00 & \textbf{9.20} & 9.15 & 3.87 \\
Maze & 4.00 & 10.00 & 4.97 & 7.06 & 6.85 & 4.50 & 6.35 & 7.62 & \textbf{9.40} \\
Miner & 1.50 & 20.00 & 7.56 & 9.08 & 5.71 & 9.00 & 11.29 & \textbf{12.98} & 12.96 \\
Ninja & 2.00 & 10.00 & 6.16 & 9.38 & \textbf{9.82} & 6.00 & 3.38 & 5.78 & 6.80 \\
Plunder & 3.00 & 30.00 & 11.16 & 13.44 & 23.81 & 18.00 & 20.57 & 21.51 & \textbf{25.57} \\
Starpilot & 1.50 & 35.00 & 17.00 & 21.57 & 28.00 & 31.00 & \textbf{32.64} & 31.15 & 30.83 \\
\midrule
Median ($\uparrow$) & 0.00 & 1.00 & 0.404 & 0.651 & 0.712 & 0.566 & 0.723 & 0.713 & \textbf{0.750} \\
IQM ($\uparrow$) & 0.00 & 1.00 & 0.404 & 0.664 & 0.698 & 0.587 & 0.695 & 0.726 & \textbf{0.732} \\
Mean ($\uparrow$) & 0.00 & 1.00 & 0.412 & 0.649 & 0.660 & 0.517 & 0.585 & \textbf{0.704} & 0.668 \\
Optimality Gap ($\downarrow$) & 0.00 & 1.00 & 0.588 & 0.351 & 0.340 & 0.483 & 0.415 & \textbf{0.296} & 0.332 \\
\textgreater $R_{\max}$ & - & - & 0 & 0 & 0 & 0 & 0 & 0 & 0 \\
\bottomrule
\label{tab:procgen}
    \end{tabular}
    \end{adjustbox}
}

\end{table}

\begin{center}
\begin{table}[!htbp]
\centering
\caption{Environment Details for Procgen Experiments.}
\begin{tabular}{c c c c c c c c}

    \toprule
    Hyperparameter & Value\\
    \midrule
    Grey-Scaling & True \\
    Observation Size & 64x64 \\
    Frames Stacked & 4 \\
    Reward Clipping & False \\
    Max frames per episode & 108K \\
    Distribution Mode & Hard \\
    Number of Unique Levels (Train \& Test) & Unlimited \\
    \bottomrule
\end{tabular}
\label{tab:proc_env}
\end{table}
\end{center}

\subsection{Vizdoom}

\begin{figure}[H]
    \includegraphics[width=\linewidth]{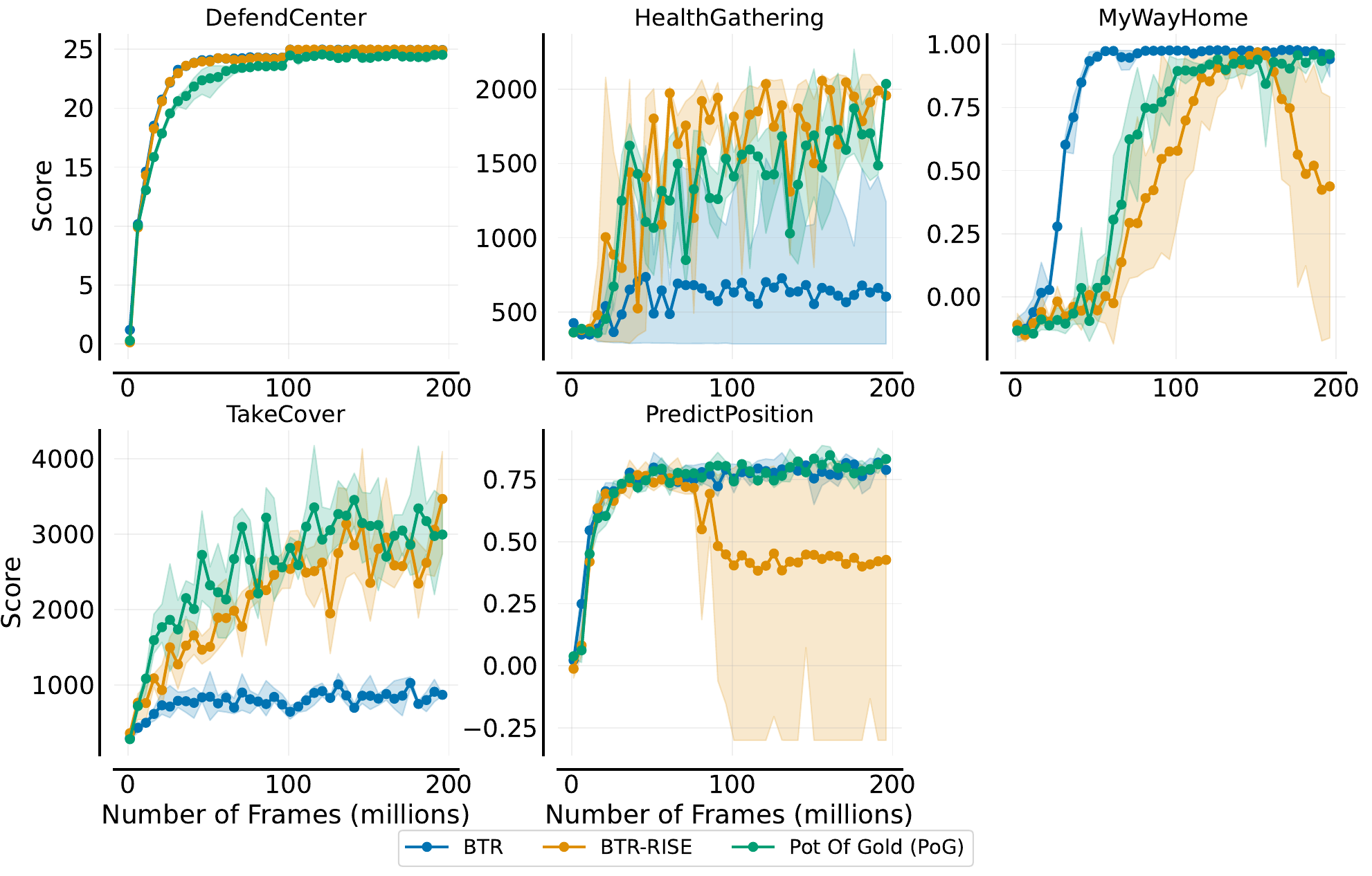}
    \caption{Sample efficiency curves of different Vizdoom games.}
    \label{fig:vizdoom_more_algos}
\end{figure}

\begin{figure}[H]
    \includegraphics[width=\linewidth]{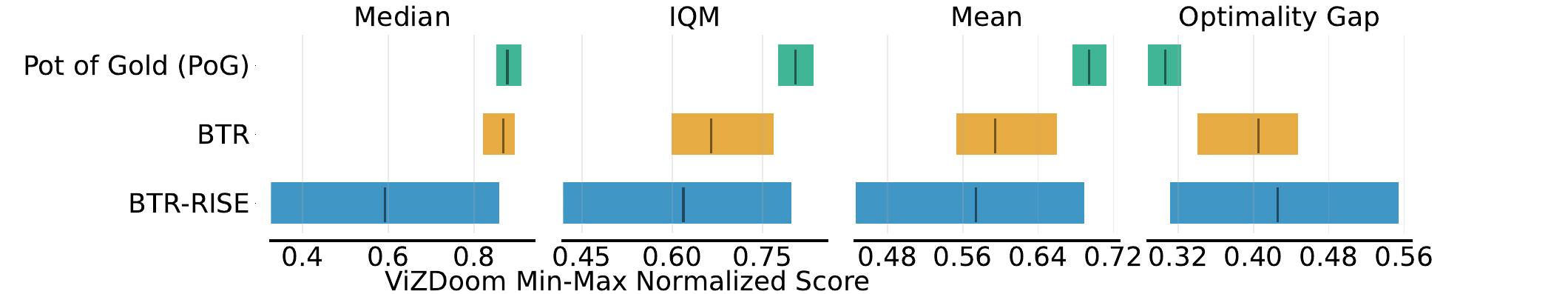}
    \caption{Boxplot of different Vizdoom games, using min-max normalization using the lowest and lowest single score from across the three algorithms, throughout training.}
    \label{fig:vizdoom_box}
\end{figure}

The Vizdoom benchmark \citep{kempka2016vizdoom} was proposed as an early benchmark for DRL algorithms, testing their performance on first-person shooter games. While the benchmark some prior algorithms have tested on Vizdoom, no set of games or protocols has ever been established. Therefore, we simply compare to prior algorithms in the PoG lineage, ensuring a fair comparison. Figure \ref{fig:vizdoom_more_algos} shows IQM performance throughout training, Figure \ref{fig:vizdoom_more_algos} shows individual game performance, Figure \ref{fig:vizdoom_box} shows boxplot performance, and Table \ref{tab:vizdoom} shows the full results table. Furthermore, no aggregation method was ever provided for averaging over environments, we average using min-max individual scores from throughout the three algorithms. 

\begin{figure}[H]
    \includegraphics[width=\linewidth]{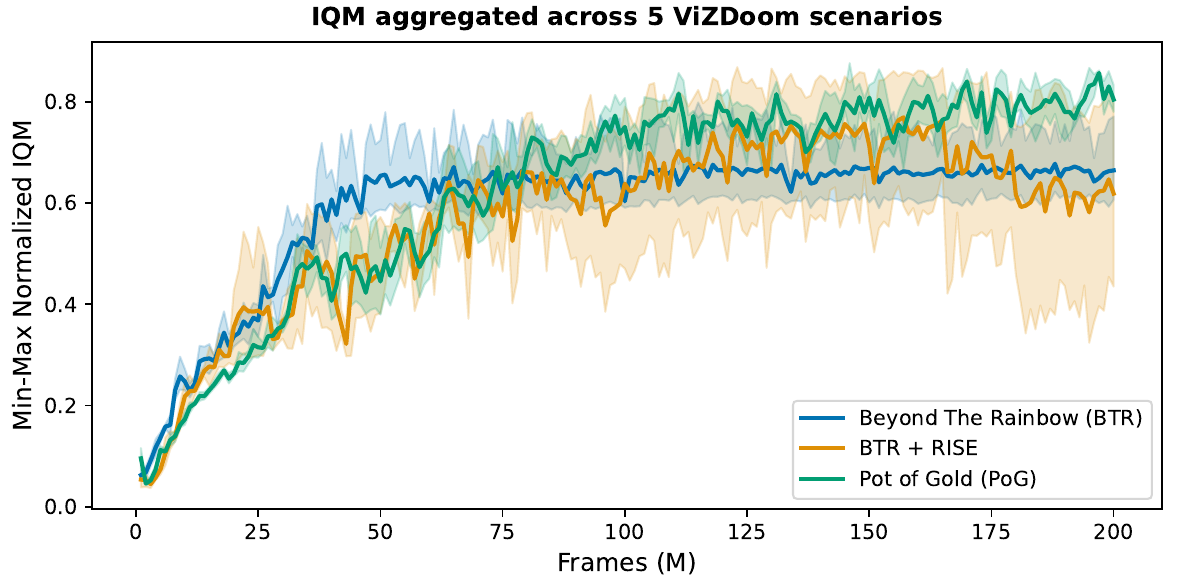}
    \caption{IQM performance on the Vizdoom benchmark.}
    \label{fig:vizdoom_iqm}
\end{figure} 

\begin{table}[!htbp]
\centering
{\fontsize{9.5}{9.5}\selectfont
\captionof{table}{Scores at 200M Frames on the Vizdoom benchmark. Min and Max denote the lowest and highest single scores observed across the three algorithms throughout training, used for min-max normalization.}
    \begin{adjustbox}{max width=\textwidth,center}
    \begin{tabular}{c c c c c c c c c c}
    \toprule

Game & Min & Max & BTR & BTR-RISE & Pot of Gold (PoG) \\
\midrule
DefendCenter & -1.00 & 26.00 & 24.96 & \textbf{24.98} & 24.42 \\
HealthGathering & 284.00 & 2670.00 & 675.95 & \textbf{1834.21} & 1701.77 \\
MyWayHome & -0.21 & 1.00 & 0.95 & 0.50 & \textbf{0.96} \\
PredictPosition & -0.30 & 0.97 & 0.80 & 0.44 & \textbf{0.81} \\
TakeCover & 91.00 & 35788.00 & 864.73 & 3086.38 & \textbf{3203.42} \\
\midrule
Median ($\uparrow$) & 0.00 & 1.00 & 0.868 & 0.592 & \textbf{0.878} \\
IQM ($\uparrow$) & 0.00 & 1.00 & 0.664 & 0.619 & \textbf{0.804} \\
Mean ($\uparrow$) & 0.00 & 1.00 & 0.595 & 0.574 & \textbf{0.694} \\
Optimality Gap ($\downarrow$) & 0.00 & 1.00 & 0.405 & 0.426 & \textbf{0.306} \\
\textgreater $R_{\max}$ & - & - & 0 & 0 & 0 \\
\bottomrule
\label{tab:vizdoom}
    \end{tabular}
    \end{adjustbox}
}

\end{table}

\end{document}